\documentclass[10pt,twocolumn,letterpaper]{article}

\usepackage{preprint}

\usepackage[T1]{fontenc}
\usepackage{multirow}
\usepackage{tikz}
\usetikzlibrary{arrows.meta,positioning,calc,decorations.pathreplacing}
\usepackage{microtype}
\usepackage[normalem]{ulem}

\usepackage{amsthm}
\newtheorem{theorem}{Theorem}
\newtheorem{proposition}{Proposition}

\DeclareMathOperator*{\argmin}{arg\,min}

\newcommand{\R}{\mathbb{R}}

\newcommand{\TVthree}{\mathrm{TV}_3}
\newcommand{\Rcurv}{\mathcal R_{\rm curv}}
\newcommand{\Rtraj}{\mathcal R_{\rm traj}}
\newcommand{\Dconv}[1]{D^{#1}_t} %
\newcommand{\ff}{\phi^{\rm f}}
\newcommand{\fb}{\phi^{\rm b}}
\newcommand{\vn}{\boldsymbol{n}}  %

\usepackage{xspace}
\newcommand{\ours}{ARTIST\xspace}

\makeatletter
\renewcommand{\paragraph}{\@startsection{paragraph}{4}{\z@}%
  {1ex}%
  {-1em}%
  {\normalfont\normalsize\bfseries}}
\makeatother

\definecolor{linkblue}{rgb}{0.21,0.49,0.74}
\usepackage[pagebackref,breaklinks,colorlinks,allcolors=linkblue]{hyperref}

\title{ARTIST: Acceleration-Regularized Trajectories for Joint Motion Deblurring and One-Step Generative Space-Time Video Super-Resolution}

\author{%
Alessio Spagnoletti$^{1}$\quad
Yanhao Li$^{2}$\quad
Pablo Arias$^{3}$\\
Gabriele Facciolo$^{2,4}$\quad
Marcelo Pereyra$^{5}$\quad
Andr\'es Almansa$^{1}$\\[0.5em]
\parbox{\dimexpr\textwidth-2\tabcolsep\relax}{\centering\footnotesize
$^{1}$Laboratoire~MAP5, UMR~8145, Universit\'e~Paris~Cit\'e, CNRS, France\quad
$^{2}$Universit\'e~Paris-Saclay, ENS~Paris-Saclay, CNRS, Centre~Borelli, France\quad
$^{3}$Dept.~of~Engineering, Universitat~Pompeu~Fabra, Barcelona, Spain\quad
$^{4}$Institut Universitaire de France \quad 
$^{5}$Heriot-Watt~University, School~of~Mathematical~and~Computer~Sciences \&
Maxwell~Institute~for~Mathematical~Sciences, Edinburgh, UK}%
}

\begin{document}
\maketitle
\begin{abstract}
Videos recorded at a low frame rate with long exposures are often motion-blurred, temporally aliased and of poor spatial resolution. Recovering a sharp video from such observations is severely ill-posed: it requires jointly deblurring and super-resolving them to a higher frame rate and pixel resolution. We propose \ours, the first one-step generative model for joint motion deblurring and space-time video super-resolution. We first analyze the temporal problem with variational models. Total-variation regularization favors objects that jump or vanish between frames. Penalizing the curvature of space-time isosurfaces restores continuous motion, but only when objects move less than their own size between frames, a limit we trace to the discretization of the curvature. Regularizing the acceleration of explicit trajectories removes this limit. We parameterize these trajectories with forward and backward optical flows coupled by a consistency term, yielding a regularizer that needs no training beyond an off-the-shelf optical-flow estimator, outperforms all variational priors by a large margin, and adapts to any exposure and frame-rate factor. Building on this regularizer, \ours{} solves the temporal problem on the low-resolution grid, where the observations constrain the video most, and restores spatial detail with a one-step video diffusion transformer adapted to the task by LoRA fine-tuning. It sets the state of the art for joint $\times4$ and $\times8$ space-time super-resolution, generalizes to temporal factors unseen in training, and converts real blurry videos into sharp 4K footage at four times the original frame rate.
\end{abstract}

\begin{figure*}[t]
  \centering
  \includegraphics[width=\linewidth]{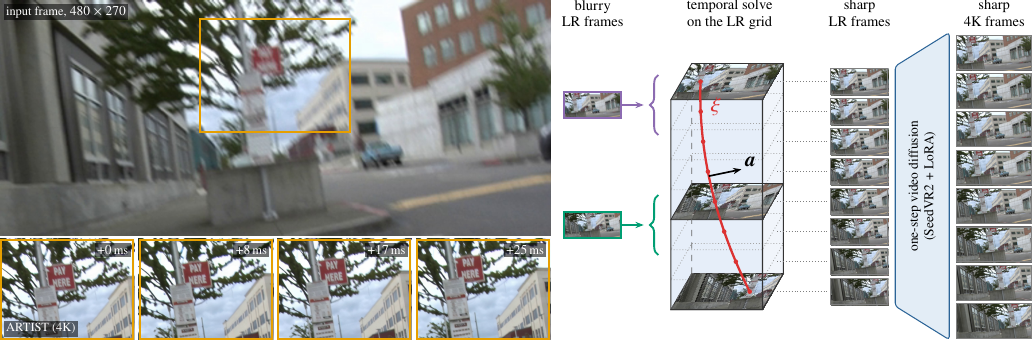}
  \caption{\textbf{\ours on a real video} (a video of the deblurring dataset of Su \etal~\cite{su2017deep}, resized
  to $480\times270$, at 30 frames per second). Every input frame is modelled as the average of 4 of every 8 frames of
  the sought video (exposure estimated as in \cref{sec:real}), downsampled by $8$; the output is a 4K video
  ($3840\times2160$) at 240 frames per second. Left: a crop of an input frame and four of the eight output frames of its
  frame period, the last two while the shutter is closed.
  Right: the pipeline. The input frames (braces: their exposures) are first super-resolved in time on the
  low-resolution grid, with a motion prior that penalises the acceleration $\boldsymbol a$ of the space--time
  trajectories $\xi$; a one-step video diffusion transformer then adds the spatial detail. For illustration, the right panel shows a crop that pans
  horizontally over time, so that the motion is visible. Every second output frame is shown.}
  \label{fig:teaser}
\end{figure*}

\section{Introduction}
\label{sec:intro}
\label{sec:related} %

Maintaining an adequate signal-to-noise ratio often forces video cameras to integrate light over long exposures, operate at low frame rates, and capture frames at low spatial resolution. The resulting footage suffers from motion blur within frames, missing information between frames, and lost fine detail. Recovering a sharp, high-temporal-resolution video with fine spatial detail from such data therefore requires solving a joint motion deblurring and space-time video super-resolution (MD+STVSR) problem~\cite{shechtman2005spacetime}. Formally, we seek to recover a high-resolution video $x$ from a noisy, blurred and under-resolved measurement
\begin{equation}
  y = S\,P\,x + \vn,
  \label{eq:forward}
\end{equation}
where $P$ averages the frames within each exposure window and retains one frame per exposure (temporal blur and frame-rate reduction), $S$ blurs and decimates each frame spatially, and $\vn$ denotes additive Gaussian noise. Inverting~\eqref{eq:forward} has stimulated significant research in both model-based and learning-based computational imaging methods.

\paragraph{Variational motion priors.}
Space--time total variation~\cite{rudin1992tv,chan2011augmented}, %
and its Shannon, infimal-convolution and directional variants~\cite{abergel2017shannon,holler2014infimal,parisotto2019tdv} penalise temporal change, and hence motion itself. Joint video--flow models instead estimate an optical flow~\cite{horn1981determining,brox2004high} together with the video, for inpainting~\cite{cocquerez2003simultaneous,lauze2004variational,lauze2004thesis}, super-resolution~\cite{keller2007video,keller2011videosr}, deblurring~\cite{kim2015generalized}, reconstruction~\cite{burger2018variational} and completion~\cite{huang2016temporally}. They regularise the flow only at fixed pixels through its partial time derivative~\cite{weickert2001spatiotemporal}, while related methods interpolate or edit along a precomputed flow~\cite{werlberger2011tvl1interp,facciolo2011temporally,sadek2013gbve}. Regularising the flow along its own trajectories improves optical-flow estimation~\cite{salgado2007temporal,volz2011temporal,sanchez2013consistent,iglesias2016convective,janai2017slow}, but has not been used to restore videos. Roxas \etal~\cite{roxas2014video} complete videos with a constant-velocity flow term, but propagate colour rather than estimating the video jointly. To our knowledge, no regularisation combines exposure integration, unknown intermediate frames, and a jointly estimated flow regularised by a trajectory-acceleration prior.

\paragraph{Deep learning.} Existing networks specialise in individual parts of the problem, each under a fixed degradation. Frame interpolation networks warp sharp frames along estimated flows~\cite{jiang2018superslomo,teed2020raft}. Joint deblurring and interpolation networks extract several sharp frames from each exposure~\cite{jin2019flawless,shen2020bin,zhong2023bit}; VIDUE~\cite{shang2023vidue} targets unknown exposures but must still see the exposure ratios during training. One-stage space-time super-resolution networks~\cite{xiang2020zooming,xu2021tmnet,chen2022videoinr} assume sharp inputs. DAVSR~\cite{cao2022davsr} and DSFN~\cite{choi2025dsfn} handle blur, low frame rate and low resolution together, but each is trained for a single degradation setting. All of these are regressors. Diffusion priors recover fine detail~\cite{zhou2024upscaleavideo,sun2025dloral,wang2026seedvr2}, even in a single step: SeedVR2~\cite{wang2026seedvr2} and DLoRAL~\cite{sun2025dloral} in space, OSDEnhancer~\cite{wei2026osdenhancer} and DiffST~\cite{chen2026diffst} in space and time. Except for SeedVR2, these one-step models are not genuinely generative: they start from the encoded input without noise and return a single estimate. OSDEnhancer and DiffST also simulate low frame rates by dropping sharp frames, ignoring exposure blur. No one-step method is both exposure-aware and a generative posterior sampler.

\paragraph{Physics-aware learning methods.}
Physics-aware methods exploit knowledge of the video acquisition process. Treated frame by frame, motion blur varies in space and is unknown, so blind methods must estimate it, either from the camera trajectory~\cite{carbajal2025blur2seq} or as per-pixel kernels~\cite{carbajal2023blind}. Treated in space--time, the blur is the average of latent frames over the exposure, so the operator in~\eqref{eq:forward} is known and the problem is no longer blind. Zero-shot diffusion solvers exploit such knowledge~\cite{kawar2022ddrm,chung2023dps}. Pang \etal~\cite{pangImageMotionBlur2025} deblur a single image into a short video with a video diffusion prior, and LVTINO~\cite{spagnoletti2025lvtino} and AVIS~\cite{kwon2026avis} restore videos with latent video models~\cite{yin2025causvid,wan2025}. A video prior alone, however, cannot ensure both fine detail and temporal consistency free of jerky motion or flicker: LVTINO adds an image prior for spatial detail and a total-variation term for temporal consistency. Such generative zero-shot solvers~\cite{kwon2026avis,rahimi2025improving} address only partial VSR problems, not the harder joint MD+STVSR problem.

\paragraph{Our approach.} $P$ acts on time and $S$ on space, so they commute: $y = P(Sx) + \vn$ is a temporal
super-resolution problem for the low-resolution video $Sx$, in which the measurements fix every pixel up to the
timing of the motion, a far less ill-posed problem than restoring the spatial detail. \ours (\cref{sec:method} and illustrated in \cref{fig:teaser})
solves this temporal super-resolution first,
 with a prior on the inertia of the motion. We estimate the forward and backward optical flows jointly with the video and penalise the acceleration of the trajectories they define, a prior used so far only for optical-flow estimation~\cite{salgado2007temporal,volz2011temporal}. We compute it as a centred difference of the two flows, as in gradient-based video editing~\cite{sadek2013gbve}, and couple the flows by forward--backward consistency~\cite{sundaram2010dense}. This model needs no training and adapts to any exposure. \ours then lifts the result to
the high-resolution grid consistently with the data, and restores the spatial detail with one step of
SeedVR2~\cite{wang2026seedvr2} (a video diffusion transformer~\cite{peebles2023dit}), used zero-shot or after a
LoRA~\cite{hu2022lora} finetuning with a distributional energy loss~\cite{gneiting2007strictly,shen2025engression} for posterior sampling. Our analysis (\cref{sec:temporal}) explains why conventional priors fail where trajectory models succeed: total
variation prefers objects that jump or vanish between observations, whereas penalising the curvature of the space--time
isosurfaces, which is the trajectory acceleration restricted to the normal flow, restores continuous motion only
while objects move by less than their size between frames, a limit set by its discretisation.

Our main contributions are as follows:
\begin{itemize}[leftmargin=1.2em, itemsep=1pt, topsep=2pt]
  \item a temporal oversampling and motion deblurring method that regularises the video by the acceleration of its optical-flow
  trajectories, estimated jointly from the video:
  {To our knowledge, this is the first use of this optical-flow prior~\cite{salgado2007temporal,volz2011temporal} for video restoration.}
  Its forward--backward
  discretisation, with centred accelerations and flow consistency, is the best training-free temporal
  super-resolution method in our experiments, for any exposure (\cref{sec:fbmodel});
  \item \ours is to our knowledge the first one-step generative model for joint motion deblurring and space-time video
  super-resolution, which combines the temporal method with a one-step video diffusion transformer for spatial SR, used zero-shot or after a
  light LoRA finetuning (\cref{sec:method});
  \item an analysis of intrinsic temporal regularisers, which explains the failure of total-variation and curvature priors
  on fast motion, and relates the curvature prior and Guichard's apparent acceleration~\cite{guichard1998morphological}
  to the trajectory model (\cref{sec:temporal});
  \item experiments on joint $\times4$ and $\times8$ problems, also with a temporal factor unseen in training, and on
  real blurry videos restored to 4K (\cref{sec:experiments}).
\end{itemize}

\section{\ours: spatio-temporal super-resolution}
\label{sec:method}

\begin{figure}[t]
  \centering
  \resizebox{\linewidth}{!}{%
  \begin{tikzpicture}[
      vid/.style={draw, rounded corners=2pt, minimum height=9mm, minimum width=17mm, align=center, font=\small,
                  fill=gray!8},
      op/.style={draw, rounded corners=2pt, minimum height=11mm, minimum width=24mm, align=center, font=\small,
                 fill=linkblue!14},
      arr/.style={-{Stealth[length=2mm]}, thick}]
    \node[vid] (y) at (0, 0) {$y$\\[-2pt]\scriptsize LR, low fps, blurry};
    \node[op] (lr) at (3.3, 0) {LR temporal\\solve~\eqref{eq:fb}};
    \node[vid] (v) at (6.6, 0) {$\hat u$\\[-2pt]\scriptsize LR, high fps};
    \node[op] (up) at (9.9, 0) {data-consistent\\upsampling~\eqref{eq:up}};
    \node[vid] (xi) at (9.9, -2.0) {$x_{\rm init}$\\[-2pt]\scriptsize HR, high fps};
    \node[op, minimum width=30mm] (dit) at (5.6, -2.0) {SeedVR2, one step\\+ LoRA $\theta$~\eqref{eq:dit}};
    \node[vid] (x) at (1.4, -2.0) {$\hat x$\\[-2pt]\scriptsize HR, high fps, sharp};
    \node[font=\small] (eps) at (5.6, -3.4) {$\varepsilon\sim\mathcal N(0,I)$};
    \draw[arr] (y) -- (lr); \draw[arr] (lr) -- (v); \draw[arr] (v) -- (up); \draw[arr] (up) -- (xi);
    \draw[arr] (xi) -- (dit); \draw[arr] (dit) -- (x); \draw[arr] (eps) -- (dit);
    \draw[arr, dashed, gray] (y.north) -- ++(0, 0.45) -| (up.north);
  \end{tikzpicture}}
  \caption{\textbf{\ours.} The temporal problem is solved on the low-resolution (LR) grid, its solution is lifted to
  the high-resolution (HR) grid consistently with the measurement $y$ (dashed), and a one-step video diffusion
  transformer adds the spatial detail.}
  \label{fig:pipeline}
\end{figure}
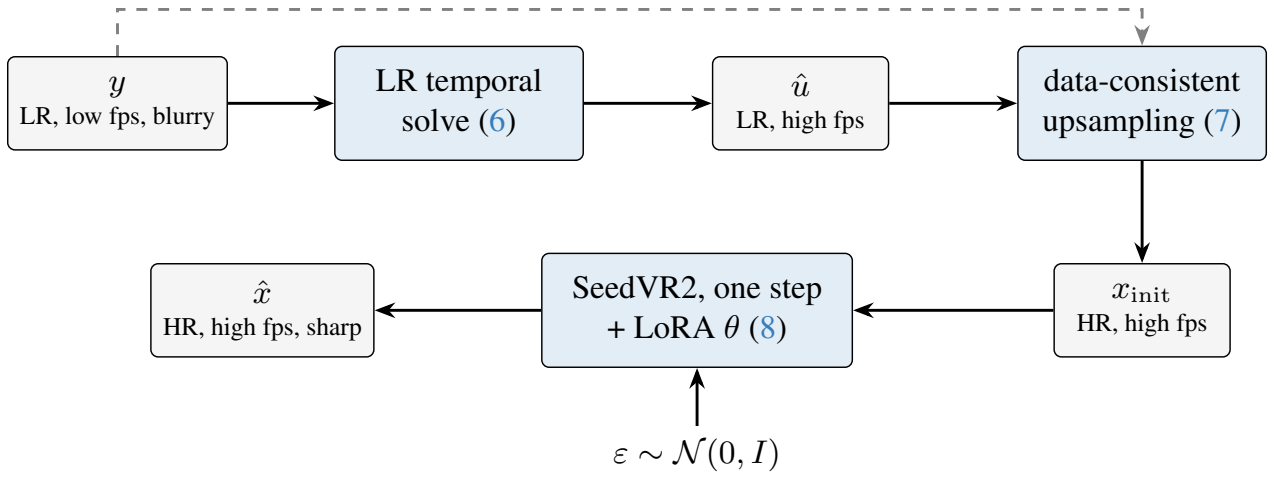

\ours exploits the structure of~\eqref{eq:forward}, dividing in two the spatio-temporal problem
(\cref{fig:pipeline}). $P$ acts on time and $S$ on space, so they
commute, and $y=P(Sx)+\vn$ is a temporal super-resolution problem for the low-resolution video $u=Sx$. Both
operators are low-pass filters followed by decimation, but the information they discard is of a different nature.
The temporal variations that $P$ removes correspond to the motion of content that is averaged in the measurement.
Unlike image detail, motion is smooth: a simple prior on the motion trajectories can be effective.
Above the low-resolution Nyquist frequency, $S$ discards everything, and a strong
generative prior is required to generate new details.
Solving the temporal problem first also makes the spatial stage
independent of the temporal degradation: whatever the exposure and the temporal factor, the spatial sampler receives
a sharp low-resolution video at the target frame rate, so a single finetuned sampler serves them all
(\cref{sec:finetune}).

\subsection{Temporal solve on the low-resolution grid}
\label{sec:fbmodel}
Let the video $x$ have $T$ frames of size $H\times W$. The low-resolution video $u=Sx$ then has $T$ frames of size
$h\times w$, and the measurement $y=Pu+\vn$ has $T/n$ frames of size $h\times w$ (colour channels omitted).
The degradation $P$ models motion blur by averaging the first $m$ frames out of every $n$,
\begin{equation}
  (Pu)_k = \frac1m\sum_{j=0}^{m-1}u_{kn+j},\qquad k=0,\dots,T/n-1.
  \label{eq:P}
\end{equation}
Thus $m=n$ is an open shutter (motion blur, frame rate divided by $n$) and $m=1$ is frame subsampling. We call $K=n$ the
temporal factor.

\paragraph{Penalising the acceleration of the trajectories.} $P$ only sees the average of each exposure: any
reordering of the frames inside an exposure is consistent with the measurement, and for $m<n$ the frames between
exposures are not constrained at all.
Thus we seek a prior that couples the frames temporally by imposing smoothness of motion trajectories.
Penalising the velocity of the motion, or the temporal change $u_t$,
favours unwanted static solutions.
Instead, we penalise acceleration, which allows fast motions as long as the motion change is slow.
To that aim, we introduce the optical flow $\phi$ as an additional variable
and optimise it jointly with the video,
\begin{equation}
  \min_{u,\phi}\ \tfrac12\|Pu-y\|^2+\Rtraj(u,\phi),
  \label{eq:tsr}
\end{equation}
where the first term enforces consistency with the observations $y$
and $\Rtraj$ is a joint video and optical flow regularisation that combines three terms:
\begin{equation}
	\Rtraj(u,\phi)=\mu\,\mathcal R_{\rm bc}(u,\phi)+\alpha\,\mathcal R_{\rm sm}(\phi)+\beta\,\mathcal R_{\rm acc}(\phi),
\end{equation}
where $\mathcal R_{\rm bc}(u,\phi)$ is a \emph{brightness constancy} coupling which ties
the video to the flow (as in joint video--flow
models~\cite{cocquerez2003simultaneous,lauze2004variational,lauze2004thesis});
$\mathcal R_{\rm sm}(\phi)$ imposes \emph{spatial smoothness} of $\phi$; and
$\mathcal R_{\rm acc}(\phi)$ penalises \emph{acceleration} of the
flow~\cite{salgado2007temporal,sanchez2013consistent}.

\paragraph{Two discretisations.} We consider two implementations of the
proposed regulariser: using only the forward flow $\ff$ and both the forward and backward flows $\ff, \fb$,
where $\ff_t(q)$ and $\fb_t(q)$ are the displacements of the point $q$ of frame $t$ in
frames $t+1$ and $t-1$ (the trajectory through $(q,t)$ visits $q+\fb_t(q)$, $q$ and $q+\ff_t(q)$).
In the following we denote by $\rho(r)=(\|r\|^2+\delta^2)^{1/2}-\delta$
the Charbonnier penalty.

In the \emph{forward implementation}, we consider only the forward flow $\Rtraj^{\rm f}(u,\ff)$
with coupling and acceleration terms
\begin{equation}
	\begin{aligned}
	\mathcal R^{\rm f}_{\rm bc}(u,\ff)&=\textstyle\sum_{t,q}\rho\big(u_{t+1}(q+\ff_t(q))-u_t(q)\big),\\
	\mathcal R^{\rm f}_{\rm acc}(\ff)&=\textstyle\sum_{t,q}\rho\big(\ff_{t+1}(q+\ff_t(q))-\ff_t(q)\big)
	\end{aligned}
  \label{eq:joint}
\end{equation}
and the spatial regularity $\mathcal R^{\rm f}_{\rm sm}=\sum_{t,q}\rho(\nabla\ff_t(q))$.
Both terms are differences along the trajectory through $(q,t)$: the coupling is the change of intensity between
consecutive points of the trajectory, zero under brightness constancy, and the acceleration is the change of
displacement, zero for uniform motion. It requires a nested warp. Following the
use of forward and backward flows in video editing~\cite{sadek2013gbve} and
optical flow computation~\cite{volz2011temporal}, the centred second difference
$\ff_t+\fb_t$ computes an acceleration on the pixel grid of frame $t$, without requiring a nested warp.

This motivates a \emph{forward--backward implementation}, with the backward flow as a
variable in $\Rtraj^{\rm fb}(u,\ff,\fb)$, defining
\begin{equation}
\begin{aligned}
 \mathcal R^{\rm fb}_{\rm bc}(u,\ff,\fb) &= \mathcal R^{\rm f}_{\rm bc}(u,\ff) +\mathcal R^{\rm b}_{\rm bc}(u,\fb),\\
 \mathcal R^{\rm fb}_{\rm sm}(\ff,\fb) &= \mathcal R^{\rm f}_{\rm sm}(\ff) +\mathcal R^{\rm b}_{\rm sm}(\fb), \\
 \mathcal R^{\rm fb}_{\rm acc}(\ff,\fb) &=\textstyle\sum_{t,q}\rho\big(\ff_t(q)+\fb_t(q)\big),
\end{aligned}
\label{eq:fb}
\end{equation}
where the backward coupling and spatial regularity terms $\mathcal R^{\rm b}_{\rm bc},\mathcal R^{\rm b}_{\rm sm}$
are analogous to the forward ones.
In addition we add a forward--backward consistency term with weight $\kappa$,
$\mathcal R_{\rm cons}^{\rm fb}(\ff,\fb)=\sum_{t,q}\rho\big(\ff_t(q)+\fb_{t+1}(q+\ff_t(q))\big)+\rho\big(\fb_{t}(q)+\ff_{t-1}(q+\fb_{t}(q))\big)$,
which asks the round trips $t\to t\pm 1\to t$ to return to their starting
points~\cite{sundaram2010dense}.

\paragraph{Initialisation and minimisation.} The model is non-convex in the
flows and therefore the minimiser found depends
on the initialisation for $u$ and $\phi$. We estimate a flow between
consecutive low framerate observations $y$ in each direction with RAFT~\cite{teed2020raft} or a
classical coarse-to-fine variational flow~\cite{brox2004high}, and spread it over the frames of the gap at constant
velocity (dividing the flows by the factor $K$). We initialise $u$ by blending
the two neighbouring observations warped along these flows, projected onto
$\{Pu=y\}$. We then alternate L-BFGS~\cite{liu1989lbfgs} steps on $u$ and on $(\ff,\fb)$, with bicubic warps (a
bilinear warp smooths the frames and biases the coupling towards blur).
Occlusions are not modelled explicitly. The Charbonnier penalty limits the weight of pixels without a correspondence.
In the forward--backward model, a pixel occluded in frame $t+1$ is usually visible in frame $t-1$, so the backward
coupling still ties it. Occlusion masks from a forward--backward check did not help (\cref{app:fbablation}), and
points warped out of the frame are ignored. The initialisation, the weights and the iteration counts are detailed
in \cref{app:impl}.

\subsection{Spatial super-resolution}
\label{sec:spatial}
The solution $\hat u$ of~\eqref{eq:tsr} with~\eqref{eq:fb} is {first} upsampled bicubically and projected towards the
measurement,
\begin{equation}
  x_{\rm init}=\argmin_x\ \tfrac12\|SPx-y\|^2+\tfrac{1}{2\gamma}\|x-\mathrm{up}(\hat u)\|^2,
  \label{eq:up}
\end{equation}
a proximal step solved by conjugate gradients, with $\gamma=200$, which nearly enforces $SPx=y${, good for initialization}.
SeedVR2~\cite{wang2026seedvr2} is a
3.4B-parameter diffusion transformer that restores a video in a single step from Gaussian noise, conditioned on the
latent code of the degraded video:
\begin{equation}
  \hat x=\mathcal S_\theta(x_{\rm init},\varepsilon)=\mathcal D\big(F_\theta(\varepsilon,\mathcal E(x_{\rm init}))\big),
  \qquad\varepsilon\sim\mathcal N(0,I),
  \label{eq:dit}
\end{equation}
with the encoder $\mathcal E$ and decoder $\mathcal D$ of its causal video autoencoder and the transformer $F_\theta$.
Used as released, it restores \emph{a} plausible video: it has not seen the residual artefacts of the temporal solve
and invents detail that the measurement contradicts (\cref{sec:experiments}). A final data-consistency step, the flow
model~\eqref{eq:fb} at high resolution from $\hat x$, partially corrects it.

\subsection{Finetuning}
\label{sec:finetune}
We adapt $F_\theta$ to its actual input with LoRA~\cite{hu2022lora} adapters of rank 16 on the query--key--value and
output projections of all attention layers ($7.9$M parameters, $0.23\%$ of the transformer); the autoencoder is
frozen. The temporal solve is run without gradients during finetuning.
Let $x$ be the ground truth and
$\hat x,\hat x'$ two outputs for the same measurement and independent noises $\varepsilon,\varepsilon'$. We minimise
\begin{equation}
\begin{aligned}
  \mathcal L=\ &\ell_{\rm C}(\hat x,x)+\lambda_{\rm p}\,\mathrm{LPIPS}(\hat x,x)\\
  &+\lambda_{\rm t}\,\big\|D_t\hat x-D_tx\big\|_1+w\,\ell_{\rm ES}(\hat x,\hat x';x),
\end{aligned}
  \label{eq:loss}
\end{equation}
with the Charbonnier distance $\ell_{\rm C}$, LPIPS~\cite{zhang2018lpips} on a few frames, the temporal differences
$D_t$ to prevent flicker, and the energy score~\cite{gneiting2007strictly}
\begin{equation}
  \ell_{\rm ES}(\hat x,\hat x';x)=\tfrac12\big(\|\hat x-x\|+\|\hat x'-x\|\big)-\tfrac12\|\hat x-\hat x'\|.
  \label{eq:es}
\end{equation}
The energy score is a strictly proper scoring rule: its expectation is minimal when the outputs are distributed as
the ground truth given the measurement~\cite{shen2025engression}. The first three terms alone are a regression loss,
whose minimiser averages the details that the measurement does not determine and lets the network ignore its noise;
the energy score keeps the network a conditional sampler, sharper and calibrated (\cref{app:energy}).
We compute the gradient of~\eqref{eq:es} exactly in constant
memory by recomputing each sample with its saved random state. For these experiments we do not consider any final data-consistency step, as it takes more than twice the time of the rest of the pipeline, and is not necessary after finetuning. %
To avoid memory issues, long and 4K videos can be processed with overlapping temporal windows and spatial tiles (see \cref{app:impl}).

\section{Intrinsic temporal regularisers}
\label{sec:temporal}

\begin{figure}[t]
  \centering
  \includegraphics[width=\linewidth]{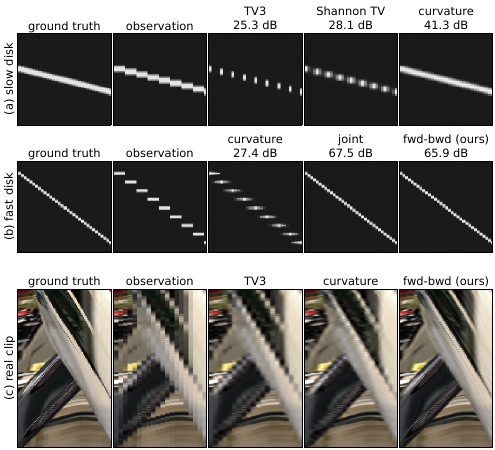}
  \caption{\textbf{Motion priors in space--time} ($y$--$t$ slices, time horizontal; each observed frame is held over
  its frame period; (a, b): PSNR of the whole video). (a) A
  slowly moving disk, one frame in four observed: TV3 and the Shannon TV make it vanish between the observations,
  the curvature prior recovers the trajectory. (b) The same disk six times faster: the curvature prior holds it near
  every observation, while explicit trajectories recover the motion. (c) A real clip with motion blur (averaging
  $\times4$): only the flow model deblurs the moving car.}
  \label{fig:part1}
\end{figure}

The trajectory model requires adding a flow $\phi$ as a variable, which in turn
needs an external initialisation. In contrast, intrinsic spatio-temporal
regularisers act
on the video alone, which would seem a more convenient alternative.
We analyze some repesentatve examples and the reasons why they do not beat minimizing $\Rtraj$ on the temporal problem~\eqref{eq:tsr} (\cref{fig:part1}). They are
defined in the continuous setting, in which we first write $\Rtraj$.

\subsection{Continuous setting}
\label{sec:continuous}
We model the video and flow as functions $u:\Omega\times[0,T]\to\R$, $\phi:\Omega\times[0,T]\to\R^2$.
Motion
trajectories are solutions of $\xi'(t)=\phi(\xi(t),t)$. The convective derivative $\Dconv\phi u=u_t+\phi\cdot\nabla u$ is the
rate of change of $u$ along the trajectories induced by $\phi$. Brightness constancy reads $\Dconv\phi u=0$, and the acceleration of the
trajectories (the optic acceleration~\cite{arnspang1988optic}) is $a=\Dconv\phi\phi=\xi''$. The
continuous trajectory regulariser is
\begin{equation}
  \Rtraj(u,\phi)=\iint\mu\,\rho\big(\Dconv\phi u\big)+\alpha\,\rho(\nabla\phi)+\beta\,\rho\big(\Dconv\phi\phi\big)\,dq\,dt,
  \label{eq:traj}
\end{equation}
of which~\eqref{eq:joint} and~\eqref{eq:fb} are consistent discretisations when the spatial and temporal sampling steps converge to 0
(\cref{app:continuous_traj}). The continuous acceleration term is the
convective optical flow regulariser of~\cite{iglesias2016convective}.

\subsection{Total variation}
\label{sec:tv}
The vectorial space--time total variation (TV) $\TVthree(u)=\iint\|Du\|\,dq\,dt$, with $Du=(\nabla u,u_t)$,
has been used as a flow-free video prior~\cite{chan2011augmented,holler2014infimal,parisotto2019tdv}. By
the coarea formula, it integrates the area of all isosurfaces of the space--time volume over the levels.
It treats time as a third spatial axis: a moving edge is a tilted isosurface, of larger area than a static one, so
$\TVthree$ penalises motion itself, and it degrades with large motion~\cite{lauze2004thesis,keller2005total}. With
frame subsampling ($m=1$), an object that moves by more than its size between two observations costs more than one
that vanishes in between, so $\TVthree$ prefers the jump (\cref{fig:part1}a).
The Shannon TV~\cite{abergel2017shannon} removes the bias of the finite differences, but not this preference
(\cref{app:tv}).

\subsection{Normal acceleration of the normal flow}
\label{sec:curv}

Given a video $u$, the brightness constancy assumption (that is, $u$ is constant
along motion trajectories) constrains the optical flows compatible with the
video.
Where $g=\|\nabla u\|>0$, let $\mathbf n=\nabla u/g$ and $\boldsymbol\tau=\mathbf n^\perp$
be the unit normal and tangent of the level line, and write $\phi=\phi_n\mathbf n+\phi_\tau\boldsymbol\tau$. Brightness
constancy implies $D^\phi_t u = u_t+g\,\phi_n=0$, which in turn fixes the
normal component $\phi_n=-u_t/g$ and leaves $\phi_\tau$ free, the component tangential to
the level line (the aperture problem). By setting
$\phi_\tau=0$, we obtain the \emph{normal flow} $\phi^\perp=\phi_n\mathbf n$,
which is therefore a function of $u$, and so is the normal component of
its acceleration, which can be expressed as $a_n=\mathbf
n\cdot\Dconv{\phi^\perp}\phi^\perp=\Dconv{\phi^\perp}\phi_n = -D^2u(V,V)/g$,
where $V=(\phi^\perp,1)$ and $D^2u$ is the space--time Hessian
(\cref{prop:accel_bc} in \cref{app:canonical_flows}). Penalising it,
weighted by
the contrast, gives an intrinsic acceleration regulariser,
\begin{equation}
  \Rcurv(u)=\iint g\,\rho(a_n)\,dq\,dt.
  \label{eq:racc}
\end{equation}
The expression of $a_n$, obtained by
differentiating brightness constancy twice along the trajectory~\cite{arnspang1988optic}, involves derivatives of
$u$ up to second order only; we discretise them by finite differences, with $g$ regularised as
$(g^2+\varepsilon^2)^{1/2}$ (\cref{app:curv}). Geometrically,
$a_n/(1+\phi_n^2)^{3/2}$ is the curvature of the section
of the isosurface
by the plane spanned by $\nabla u$ and the time axis~\cite{mikula2003anisotropic}
(\cref{app:curv}).

We can relate this regulariser to our continuous $\mathcal R_{\rm traj}$.
Let $\mathcal R_{{\rm traj},n}$ be~\eqref{eq:traj} with the acceleration term replaced by its normal component
weighted by the contrast, $\rho(\langle\nabla u,\Dconv\phi\phi\rangle)=\rho(g\,a_n)$. For $\rho=|\cdot|$
and $\alpha=0$, $\mathcal R_{{\rm traj},n}(u,\phi^\perp)=\beta\,\Rcurv(u)$ (\cref{thm:traj_n_racc} in \cref{app:traj_normal}).

\paragraph{A speed limit.}
On the slow disk
of \cref{fig:part1}a, $\Rcurv$ recovers the trajectory, but fails for the fast disk (\cref{fig:part1}b).
The finite-difference discretisation of $a_n$ follows the trajectory only while an edge moves by less
than its width per frame. Beyond that, a pixel that the edge passes over is flat in every frame, and
the discrete $a_n$
degenerates into a second time difference, which prefers a linear cross-fade of the observations
over the true motion (\cref{app:curv}).
This speed limit, as opposed to the one of $\TVthree$,
is an artefact of the discretisation, not of the continuous
energy.
The discretised prior
turns fast motion into blends (\cref{fig:part1}b), even when started from the right
motion: from a flow interpolation of the fast disk above $78$\,dB, it descends below $30$\,dB.

\paragraph{$\Rcurv$ sees spurious accelerations.} The normal
flow is the true flow only for motion normal to the level lines.
For a video moving with a constant velocity $\phi = \boldsymbol w$ (zero real acceleration),
the normal flow is given by $\phi^{\perp} = (\boldsymbol w\cdot \mathbf
n)\mathbf n$.
The curvature of the level line creates changes in $\mathbf n$ (thus
$\phi^{\perp}$) along trajectories of the normal flow,
resulting in a spurious normal acceleration $a_n=-\operatorname{curv}(u)\,(\boldsymbol w\cdot\boldsymbol\tau)^2$, with
$\operatorname{curv}(u)$ the curvature of the level line (\cref{app:canonical_motions}), which $\Rcurv$ penalises.

\paragraph{Guichard's apparent acceleration.}
Alvarez \etal~\cite{alvarez1993axioms} introduced the apparent acceleration $\operatorname{accel}(u)$, an
intrinsic operator that vanishes for every uniform translation, to derive the affine, morphological and Galilean
invariant scale space of movies. Guichard~\cite{guichard1998morphological} interpreted it as the normal acceleration
of a flow that selects $\phi_\tau$ to preserve the orientation of $\mathbf n$ along the trajectory, and discretised it.
It can be shown that $\min_\phi \mathcal R_{{\rm traj},n}(u,\phi)$ is closely
related to $\operatorname{accel}(u)$, both in the discrete~\cite[Prop.~4]{guichard1998morphological} and
continuous settings (\cref{thm:traj_n_accel} in \cref{app:traj_normal}).
We implemented the discrete $\mathcal R_{{\rm traj},n}$, \ie~\eqref{eq:fb} with the
acceleration term $\rho\big(\nabla u_t\cdot(\ff_t+\fb_t)\big)$, $\nabla u_t$
being the spatial gradient of frame $t$, and found it slightly worse
than~\eqref{eq:fb} with the same weights (\cref{app:fbablation}).

\begin{table*}[t]
  \centering
  \caption{\textbf{Spatio-temporal super-resolution}, 14 Adobe240 clips of 80 frames at $1280\times768$, means. Best value of each column in bold.}
  \label{tab:main}
  \small
  \setlength{\tabcolsep}{3pt}
  \resizebox{\linewidth}{!}{\begin{tabular}{@{}lcccccccccccc@{}}
\toprule
method & \multicolumn{4}{c}{4-frame/$\times4$} & \multicolumn{4}{c}{8-frame/$\times8$} & \multicolumn{4}{c}{4-frame/$\times8$} \\
\cmidrule(lr){2-5}\cmidrule(lr){6-9}\cmidrule(lr){10-13}
 & PSNR$\uparrow$ & SSIM$\uparrow$ & LPIPS$\downarrow$ & FVMD$\downarrow$ & PSNR$\uparrow$ & SSIM$\uparrow$ & LPIPS$\downarrow$ & FVMD$\downarrow$ & PSNR$\uparrow$ & SSIM$\uparrow$ & LPIPS$\downarrow$ & FVMD$\downarrow$ \\
\midrule
\multicolumn{13}{@{}l}{\emph{training-free}} \\
linear interpolation + bicubic & 25.51 & .806 & .301 & 243 & 21.96 & .689 & .472 & 675 & 23.02 & .701 & .447 & 192 \\
LVTINO~\cite{spagnoletti2025lvtino} & 24.05 & .795 & .314 & 728 & 23.12 & .705 & .433 & 339 & 23.60 & .703 & .424 & 145 \\
LVTINO + our flow step & 27.01 & .847 & .272 & 107 & 22.53 & .698 & .450 & 291 & 23.83 & .719 & .419 & 174 \\
AVIS~\cite{kwon2026avis} & 24.58 & .795 & .290 & 1044 & 21.63 & .679 & .453 & 4189 & 22.67 & .691 & .435 & 1147 \\
LR fwd-bwd solve + bicubic & 27.56 & .829 & .279 & \textbf{54} & 23.20 & .697 & .460 & 139 & 23.81 & .706 & .439 & \textbf{74} \\
\ours: zero-shot & 25.45 & .794 & .278 & 111 & 22.81 & .696 & .360 & 163 & 23.55 & .716 & .328 & 117 \\
\hline
\multicolumn{13}{@{}l}{\emph{trained}} \\
DAVSR~\cite{cao2022davsr} & 28.16 & \textbf{.896} & .211 & 69 & -- & -- & -- & -- & -- & -- & -- & -- \\
OSDEnhancer~\cite{wei2026osdenhancer} & 26.42 & .846 & .226 & 109 & 22.73 & .724 & .328 & 203 & 23.72 & .739 & .303 & 111 \\
VIDUE~\cite{shang2023vidue} + bicubic & 26.94 & .824 & .281 & 60 & 22.94 & .697 & .453 & 160 & 23.61 & .706 & .438 & 94 \\
VIDUE + SeedVR2~\cite{wang2026seedvr2} & 24.70 & .786 & .274 & 113 & 22.60 & .701 & .337 & 220 & 23.45 & .721 & .313 & 137 \\
\ours: finetuned & \textbf{29.39} & .890 & \textbf{.174} & 81 & \textbf{24.99} & \textbf{.776} & \textbf{.266} & \textbf{111} & \textbf{26.14} & \textbf{.800} & \textbf{.242} & 80 \\
\bottomrule
\end{tabular}
}
\end{table*}

\section{Experiments}
\label{sec:experiments}

\paragraph{Setting.}

We consider three spatiotemporal degradation settings,  the first two following LVTINO~\cite{spagnoletti2025lvtino}, plus a new one:
\begin{itemize}[leftmargin=1.2em, itemsep=1pt, topsep=2pt]
  \item \emph{4-frame/$\times4$}
  : averages 4 frames and downsamples by 4;
  \item \emph{8-frame/$\times8$}
  : averages 8 frames and downsamples by 8;
  \item \emph{4-frame/$\times8$}
  : averages 4 frames and downsamples by 8.
\end{itemize}
All spatial downsamplings are bicubic.

The comparison in \cref{tab:main} uses the 14 Adobe240 clips~\cite{su2017deep} (\cref{app:impl}), each with 80
frames at $1280\times768$. They range from low to very high motion and are held out from the finetuning of \ours. We report PSNR and SSIM~\cite{wang2004ssim} over the whole video, LPIPS-VGG~\cite{zhang2018lpips}
averaged over the frames, and the motion metric FVMD~\cite{liu2024fvmd}. %
The temporal solve uses the parameters of \cref{app:impl}{},
and all the variants of \ours use the same released SeedVR2-3B weights, finetuned for 5400 iterations on two H100 GPUs.%

For finetuning, we use GoPro~\cite{nah2017gopro} and REDS~\cite{nah2019reds} videos at 240 and 120\,fps, respectively. For each 24-frame window, we draw one of the three degradation settings above and simulate its measurement with noise $\sigma=10^{-3}$. The loss weights are $\lambda_{\rm p}=0.2$, $\lambda_{\rm t}=0.5$ and $w=4$ (\cref{eq:loss}); further training details are in \cref{app:impl}.

\paragraph{Baselines.} We compare \ours with the video restoration methods
LVTINO~\cite{spagnoletti2025lvtino} and AVIS~\cite{kwon2026avis}, the trained joint restoration method
DAVSR~\cite{cao2022davsr}, OSDEnhancer~\cite{wei2026osdenhancer}, and VIDUE~\cite{shang2023vidue} followed by bicubic upsampling or
SeedVR2~\cite{wang2026seedvr2}. We also report linear temporal interpolation followed by bicubic spatial upsampling.
LVTINO and AVIS  implementations are adapted to our measurement model. VIDUE + SeedVR2 combines the
released models through our data-consistent upsampling. DAVSR is trained for 5-frame averaging with \(\times4\) spatial downsampling, so we resample its output to
match our 4-frame/$\times4$ setting.
See implementation details in \cref{app:baselines}.

\begin{figure*}[t]
  \centering
  \includegraphics[width=\linewidth]{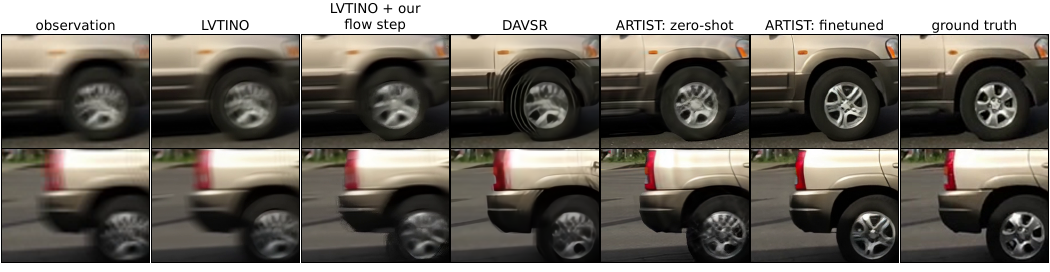}
  \caption{\textbf{the 4-frame/$\times4$ setting, a car passing in front of the camera} (crops of one output frame). The observation
  averages four frames. The video prior of LVTINO keeps the motion blur; our flow step removes part of it.
  DAVSR superimposes several positions of the rotating wheel. \ours zero-shot (with a final
  data-consistency step) recovers the motion but invents the rims; after finetuning, the wheel and the bodywork match
  the ground truth.}
  \label{fig:car}
\end{figure*}

\subsection{Comparison}
\label{sec:comparison}

\Cref{tab:main} shows that finetuned \ours achieves the best PSNR and
LPIPS across all three settings. Under the 4-frame/$\times4$ setting, it exceeds DAVSR, the
strongest baseline, by $1.2$\,dB on average, though DAVSR has slightly
higher SSIM and performs better on the slowest clips. Our method
remains %
ahead under DAVSR's five-frame exposure setting,
which was not used in our training, especially in terms of LPIPS (\cref{app:davsr}). {}

The temporal solve provides a strong starting point: with bicubic
upsampling, it outperforms linear interpolation and VIDUE on all
three problems. LVTINO and AVIS also fall behind and retain blur at
$\times8$. Adding our flow step improves LVTINO by $3.0$\,dB on
the 4-frame/$\times4$ setting, but has little effect at $\times8$. The released SeedVR2
sharpens our temporal result and improves LPIPS, but can invent detail
and reduce PSNR. Finetuning improves both metrics.

The motion metric FVMD gives a different ranking. LVTINO and AVIS show
flicker and have the largest distances, while our flow step reduces
LVTINO's FVMD from $728$ to $107$ on the 4-frame/$\times4$ setting. The temporal solve and
VIDUE have the lowest FVMD at $\times4$ in time; SeedVR2 raises the
distance, which decreases again after finetuning. Visual examples are
shown in \cref{fig:car,app:qual}.

\begin{figure*}[t]
  \centering
  \includegraphics[width=\linewidth]{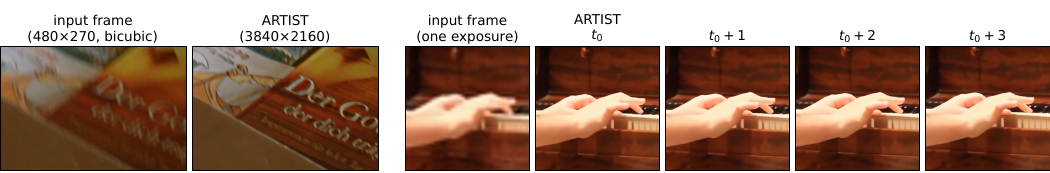}
  \caption{\textbf{Real videos}, the 4-frame/$\times8$ setting. Every input frame ($480\times270$) is modelled as the average of four
  consecutive frames of the sought video, downsampled by $8$; the output is a 4K video ($3840\times2160$) at four times
  the input frame rate. Left: an input frame and the output of \ours at the same instant. Right: from one input frame, the four
  output frames of \ours for its exposure.}
  \label{fig:real}
\end{figure*}

\subsection{Evaluation on Temporal SR}

\begin{table}[t]
  \centering
  \caption{\textbf{Temporal super-resolution with motion blur} on 14 Adobe240 clips ($640\times360$, 80 frames,
  averaging $K$ frames, no noise): mean PSNR and LPIPS, with mean time per clip at $K=4$. Flow models with RAFT
  initial flows unless stated.}
  \label{tab:temporal}
  \footnotesize
  \setlength{\tabcolsep}{2pt}
  \begin{tabular*}{\columnwidth}{@{\extracolsep{\fill}}lrrrrrrr@{}}
    \toprule
     & \multicolumn{2}{c}{$K=2$} & \multicolumn{2}{c}{$K=4$} & \multicolumn{2}{c}{$K=8$} & time \\
    \cmidrule(lr){2-3}\cmidrule(lr){4-5}\cmidrule(lr){6-7}
    method & PSNR & LPIPS & PSNR & LPIPS & PSNR & LPIPS & (s) \\
    \midrule
    linear in time & 33.86 & .067 & 28.80 & .151 & 24.79 & .254 & 0 \\
    TV3 & 35.35 & .034 & 29.85 & .106 & 25.40 & .215 & 6 \\
    curvature~\eqref{eq:racc} & 35.57 & .038 & 31.13 & .100 & 26.39 & .196 & 50 \\
    flow interpolation & 37.36 & .027 & 31.79 & .090 & 27.19 & .189 & 1 \\
    \quad + curvature & 35.85 & .037 & 31.43 & .097 & 26.90 & .191 & 49 \\
    fwd flow model~\eqref{eq:joint} & 39.65 & .017 & 34.15 & .045 & 29.01 & .126 & 13 \\
    VIDUE~\cite{shang2023vidue} & 36.24 & .022 & 32.42 & .043 & 28.42 & \textbf{.089} & 3 \\
    \midrule
    ours, variational flow & 39.75 & .016 & 33.84 & .050 & 28.43 & .142 & 125 \\
    ours~\eqref{eq:fb} & \textbf{40.35} & \textbf{.013} & \textbf{34.71} & \textbf{.039} & \textbf{29.45} & \textbf{.115} & 24 \\
    ours, $\alpha=0$ & 40.25 & .015 & 34.59 & .044 & 29.31 & .127 & 14 \\
    ours, $\beta=0$ & 40.20 & .013 & 34.51 & .041 & 29.25 & .120 & 16 \\
    \bottomrule
  \end{tabular*}
\end{table}

\begin{figure}[t]
  \centering
  \includegraphics[width=\linewidth]{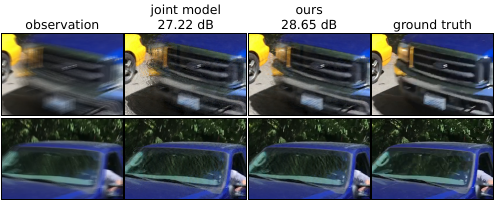}
  \caption{\textbf{Forward flow and forward--backward models on an Adobe240 clip} with very high motion (averaging $K=4$,
  $640\times360$, RAFT initial flows): crops of one frame, and the PSNR of the whole video. The forward flow model streaks
  the edges of the truck where it occludes the background; ours restores the grille and the windscreen pillar.}
  \label{fig:fb_adobe}
\end{figure}

We evaluate temporal super-resolution in isolation on the same 14 clips of Adobe240 at $640\times360$. Two exposure regimes are addressed: open shutter (full frame period) and varying exposure (sub-frame periods).

\paragraph{Open shutter.}\label{sec:temporal_results}

\Cref{tab:temporal} compares temporal super-resolution methods under
open shutter. Flow interpolation outperforms the regularisers in PSNR,
while adding the curvature prior reduces its advantage, as discussed in
\cref{sec:curv}. The forward flow model achieves higher PSNR by linking sharp
frames to the averaged observations, helping remove motion blur. Our
forward--backward model improves on the forward flow model %
in terms of PSNR and LPIPS, and on VIDUE~\cite{shang2023vidue}, %
except for LPIPS at $K=8$. As an example, on a clip with very high motion, the forward-flow model streaks the
edges of a passing truck, while ours restores its grille
(\cref{fig:fb_adobe}). %
{Using a classical variational flow instead of RAFT in our model still remains about $2$--$4$\,dB above the curvature prior.} Further analyses are provided in \cref{app:temporal,app:fbablation}.

\begin{table}[t]
  \centering
  \caption{\textbf{Varying exposure.} Temporal factor $n=8$ with exposures of $m$ frames~\eqref{eq:P} (same clips as
  \cref{tab:temporal}; PSNR). The released VIDUE model is trained with $m\in\{5,7\}$; our model is not trained.}
  \label{tab:exposure}
  \resizebox{0.8\linewidth}{!}{\begin{tabular}{@{}lccccc@{}}
\toprule
exposure $m/n$ & $1/8$ & $3/8$ & $5/8$ & $7/8$ & $8/8$ \\
\midrule
VIDUE~\cite{shang2023vidue} & 22.16 & 25.64 & \textbf{31.82} & \textbf{30.59} & 28.42 \\
fwd flow model~\eqref{eq:joint} & 31.20 & 31.25 & 30.45 & 29.49 & 29.01 \\
ours~\eqref{eq:fb} & \textbf{31.49} & \textbf{31.67} & 30.89 & 29.96 & \textbf{29.45} \\
\bottomrule
\end{tabular}
}
\end{table}

\paragraph{Varying exposure.}
We next compare our model with VIDUE~\cite{shang2023vidue} across
exposure ratios{~(\cref{tab:exposure}).} VIDUE performs best at the exposure ratios it
was trained for exceeding our model by $0.6$--$0.9$\,dB, {but it is worse elsewhere}. Our model handles these
changes without retraining: exposure enters only through the
observation operator $P$.

\begin{table*}[t]
  \centering
  \caption{\textbf{Ablations of the spatio-temporal super-resolution pipeline.} We use the same clips as in \cref{tab:main}. Top: comparison
  of temporal solves with the spatial prior and finetuning recipe fixed.
  LR reports the PSNR of the upsampled, data-consistent temporal
  solution; the remaining metrics evaluate the final output. Bottom:
  SeedVR2 is replaced with DLoRAL, using the same finetuning recipe.}
  \label{tab:ablation}
  \small
  \setlength{\tabcolsep}{3pt}
  \resizebox{\linewidth}{!}{\begin{tabular}{@{}lcccccccccccc@{}}
\toprule
LR solve & \multicolumn{4}{c}{4-frame/$\times4$} & \multicolumn{4}{c}{8-frame/$\times8$} & \multicolumn{4}{c}{4-frame/$\times8$} \\
\cmidrule(lr){2-5}\cmidrule(lr){6-9}\cmidrule(lr){10-13}
 & LR$\uparrow$ & PSNR$\uparrow$ & LPIPS$\downarrow$ & FVMD$\downarrow$ & LR$\uparrow$ & PSNR$\uparrow$ & LPIPS$\downarrow$ & FVMD$\downarrow$ & LR$\uparrow$ & PSNR$\uparrow$ & LPIPS$\downarrow$ & FVMD$\downarrow$ \\
\midrule
linear interpolation & 25.51 & 27.93 & .190 & 90 & 21.96 & 24.09 & .276 & 127 & 23.02 & 25.57 & .250 & 90 \\
VIDUE~\cite{shang2023vidue} & 26.94 & 28.58 & .177 & \textbf{79} & 22.94 & 24.35 & \textbf{.266} & \textbf{111} & 23.61 & 25.57 & .246 & 84 \\
fwd flow model~\eqref{eq:joint} & 27.37 & 29.11 & \textbf{.174} & 82 & 23.09 & 24.72 & .267 & 113 & 23.77 & 26.03 & \textbf{.242} & 83 \\
fwd-bwd model (ours) & \textbf{27.56} & \textbf{29.39} & \textbf{.174} & 81 & \textbf{23.20} & 24.99 & \textbf{.266} & \textbf{111} & \textbf{23.81} & \textbf{26.14} & \textbf{.242} & \textbf{80} \\
\midrule
DLoRAL~\cite{sun2025dloral} backbone & 27.56 & 26.68 & .233 & 92 & 23.20 & 22.52 & .343 & 200 & 23.81 & 23.42 & .326 & 134 \\
\bottomrule
\end{tabular}
}
\end{table*}

\subsection{Ablations on Spatio-Temporal SR}
\label{sec:ablations}

{To isolate the contribution of the temporal solve, we compare linear interpolation, VIDUE, the forward-flow model, and our forward--backward model, while fixing the spatial prior and finetuning (\cref{tab:ablation}). Linear interpolation and VIDUE leave motion blur and ghosting for the spatial prior to correct, and the forward-flow model remains behind ours.
}

To evaluate the spatial prior we replace SeedVR2 with DLoRAL~\cite{sun2025dloral} (a one-step image-diffusion VSR model) under the fwd-bwd temporal solve. DLoRAL yields worse PSNR, LPIPS, and FVMD on every problem (\cref{tab:ablation}). Its temporal warping error is also  larger (\cref{app:ablations}). These results suggest that SeedVR2's temporally coherent 3D-transformer prior is better suited to this pipeline.

\subsection{Real videos}
\label{sec:real}

We evaluate \ours on real blurry videos without ground truth from
Su \etal~\cite{su2017deep} and VideoLQ~\cite{chan2022videolq}. Each
input frame is resized to $480\times270$.

\paragraph{Assumed open shutter.}
We first restore the videos under the the 4-frame/$\times8$ setting assumption,
producing 4K videos at four times the input frame rate. The results
sharpen text, hands and wheels (\cref{fig:real,app:qual}), although
text too small to resolve in the input is rendered as plausible
characters.

\paragraph{Estimated camera exposure.}
The 4-frame/$\times8$ setting assumes an open shutter, but a real camera may expose each
frame for only an unknown fraction $\alpha=m/n$ of the frame
period~\eqref{eq:P}. Under constant velocity, $\alpha$ relates the
motion blur within a frame to the displacement between consecutive
frames~\cite{korcak2024shutter}.
{
In \cref{app:shutter}, we describe how to estimate these quantities using
blur kernel predictions~\cite{carbajal2023blind} and
RAFT flows between adjacent frames.}
The estimate requires about five pixels
of displacement per frame, a condition met by 19 among the selected videos.
We restore these videos at $n=8$ with $m=\mathrm{round}(8\hat\alpha)$
($m=4$ in \cref{fig:teaser}).

To compare the settings without high-frame-rate ground truth, we
average each output according to its exposure model, downsample it,
and measure PSNR against the camera frames. On a test clip with known
exposures, this comparison selects the same model as PSNR against the
ground truth (\cref{app:shutter}). The estimated model scores higher
than the 4-frame/$\times8$ setting on 18 of the 19 real videos, by up to $10.0$\,dB, and
scores $0.5$\,dB lower on the other one. Part of the gain comes
from the finer temporal grid. The estimated exposure can also reduce
uneven motion and ghosting caused by assuming an exposure that is too
long (\cref{fig:shutter}).

\paragraph{Cost.}
For 80 ($1280\! \times\! 768$) frames  on one H100 GPU, \ours takes $42$\,s on %
temporal solve, $25$\,s for SeedVR2 and $34$\,s on the 8-frame/$\times8$ setting. %
This is $4$ times less than the video prior of LVTINO alone %
and $8$ to $10$ times more than DAVSR. %
AVIS takes $27$\,s in its released variant, which {fits measurements only on the first block}, and $106$\,s in its full method implementation, with the same accuracy (\cref{app:baselines}).

\section{Conclusion}
\label{sec:conclusion}

Motion is the hard part of spatio-temporal super-resolution with motion blur, and it is best handled by explicit
trajectories. Total-variation and curvature priors cannot represent fast motion on a discrete grid, while a
forward--backward video/flow model with trajectory acceleration and flow consistency recovers it for any exposure,
without training. Solved on the low-resolution grid, where the measurements determine the video best, this model
gives a one-step video diffusion transformer an input from which a light finetuning suffices to restore faithful
detail, even for a temporal factor not seen in training and for real videos.

\paragraph{Limitations.} The temporal model relies on the initial flows, which it refines, and
fails where the initial flow between two observations is wrong, \eg when an object leaves the frame. The exposure of a
real camera is estimated from its motion blur only when the motion is large enough, and the temporal factor is a
choice: a finer grid renders fast motion better, at a higher cost. Without a final data-consistency step, the output fits the
measurement less tightly than the temporal solve{}.

\paragraph{Future work.} At inference, the restoration network sees the measurement operator only through its input.
Future work may explore operator-conditioning, as done for images in BAM~\cite{spagnoletti2026bam}, to build the
measurement physics into the architecture of video restoration models rather than relying solely on the input.

\section*{LLM Usage Statement}

This work used Claude code, Grok, and OpenAI Codex to assist with code development and experimentation, and Claude and Codex to assist with manuscript preparation. All technical decisions, experimental results, and scientific claims were reviewed and verified by the authors.

\section*{Acknowledgments}

MP gratefully acknowledges support from UKRI Engineering and Physical Sciences Research Council (EPSRC) (EP/Z534481/1).
AS and AA acknowledge support from the France 2030 research program on artificial intelligence via the PEPR PDE-AI
grant (ANR-23-PEIA-0004). PA acknowledges support from project PID2024-162897NA-I00 funded by
MICIU/AEI/10.13039/501100011033/FEDER, UE, and from Agència de Gestió d’Ajuts
Universitaris i de Recerca (AGAUR), Generalitat de Catalunya,
under grant number [2025 SGR 00613]. Centre Borelli is also with Universit\'e Paris Cit\'e, SSA and INSERM.
The authors heavily rely on the Nova HPC platform of UFR Math-Info and MAP5 lab at Universit\'e Paris Cit\'e. We are
grateful to Azedine Mani and to Arnaud Meunier from the IT support unit for their technical help in maintaining the
cluster nodes and assisting with software environment configuration. Additional HPC resources provided by GENCI-IDRIS Jean-Zay (Grants 2024-AD011014557R3 and 2026-AD011017639). We are
grateful to Jean-Zay's IT support team for their assistance.

{
    \small
    \bibliographystyle{ieeenat_fullname}
    \bibliography{main}

\begin{thebibliography}{82}
\providecommand{\natexlab}[1]{#1}
\providecommand{\url}[1]{\texttt{#1}}
\expandafter\ifx\csname urlstyle\endcsname\relax
  \providecommand{\doi}[1]{doi: #1}\else
  \providecommand{\doi}{doi: \begingroup \urlstyle{rm}\Url}\fi

\bibitem[Abergel and Moisan(2017)]{abergel2017shannon}
R{\'e}my Abergel and Lionel Moisan.
\newblock The {Shannon} total variation.
\newblock \emph{Journal of Mathematical Imaging and Vision}, 59\penalty0 (2):\penalty0 341--370, 2017.

\bibitem[Alvarez et~al.(1993)Alvarez, Guichard, Lions, and Morel]{alvarez1993axioms}
Luis Alvarez, Fr{\'e}d{\'e}ric Guichard, Pierre-Louis Lions, and Jean-Michel Morel.
\newblock Axioms and fundamental equations of image processing.
\newblock \emph{Archive for Rational Mechanics and Analysis}, 123\penalty0 (3):\penalty0 199--257, 1993.

\bibitem[Arnspang(1988)]{arnspang1988optic}
Jens Arnspang.
\newblock Optic acceleration.
\newblock In \emph{[1988 Proceedings] Second International Conference on Computer Vision}, pages 364--373. IEEE, 1988.

\bibitem[Brox et~al.(2004)Brox, Bruhn, Papenberg, and Weickert]{brox2004high}
Thomas Brox, Andr{\'e}s Bruhn, Nils Papenberg, and Joachim Weickert.
\newblock High accuracy optical flow estimation based on a theory for warping.
\newblock In \emph{European Conference on Computer Vision (ECCV)}, pages 25--36, 2004.

\bibitem[Burger et~al.(2018)Burger, Dirks, and Sch{\"o}nlieb]{burger2018variational}
Martin Burger, Hendrik Dirks, and Carola-Bibiane Sch{\"o}nlieb.
\newblock A variational model for joint motion estimation and image reconstruction.
\newblock \emph{SIAM Journal on Imaging Sciences}, 11\penalty0 (1):\penalty0 94--128, 2018.

\bibitem[Cao et~al.(2022)Cao, Liang, Zhang, Wang, Wang, Zhang, Tang, and Van~Gool]{cao2022davsr}
Jiezhang Cao, Jingyun Liang, Kai Zhang, Wenguan Wang, Qin Wang, Yulun Zhang, Hao Tang, and Luc Van~Gool.
\newblock Towards interpretable video super-resolution via alternating optimization.
\newblock In \emph{European Conference on Computer Vision (ECCV)}, 2022.

\bibitem[Carbajal et~al.(2023)Carbajal, Vitoria, Lezama, and Mus{\'e}]{carbajal2023blind}
Guillermo Carbajal, Patricia Vitoria, Jos{\'e} Lezama, and Pablo Mus{\'e}.
\newblock Blind motion deblurring with pixel-wise kernel estimation via kernel prediction networks.
\newblock \emph{IEEE Transactions on Computational Imaging}, 9:\penalty0 928--943, 2023.

\bibitem[Carbajal et~al.(2025)Carbajal, Almansa, and Mus{\'e}]{carbajal2025blur2seq}
Guillermo Carbajal, Andr{\'e}s Almansa, and Pablo Mus{\'e}.
\newblock {Blur2seq}: Blind deblurring and camera trajectory estimation from a single camera motion-blurred image.
\newblock \emph{arXiv preprint arXiv:2510.20539}, 2025.

\bibitem[Chambolle and Pock(2011)]{chambolle2011first}
Antonin Chambolle and Thomas Pock.
\newblock A first-order primal-dual algorithm for convex problems with applications to imaging.
\newblock \emph{Journal of Mathematical Imaging and Vision}, 40\penalty0 (1):\penalty0 120--145, 2011.

\bibitem[Chambolle et~al.(2010)Chambolle, Caselles, Cremers, Novaga, and Pock]{chambolle2010introduction}
Antonin Chambolle, Vicent Caselles, Daniel Cremers, Matteo Novaga, and Thomas Pock.
\newblock An introduction to total variation for image analysis.
\newblock In \emph{Theoretical Foundations and Numerical Methods for Sparse Recovery}, pages 263--340. De Gruyter, 2010.

\bibitem[Chan et~al.(2022)Chan, Zhou, Xu, and Loy]{chan2022videolq}
Kelvin C.~K. Chan, Shangchen Zhou, Xiangyu Xu, and Chen~Change Loy.
\newblock Investigating tradeoffs in real-world video super-resolution.
\newblock In \emph{IEEE/CVF Conference on Computer Vision and Pattern Recognition (CVPR)}, 2022.

\bibitem[Chan et~al.(2011)Chan, Khoshabeh, Gibson, Gill, and Nguyen]{chan2011augmented}
Stanley~H. Chan, Ramsin Khoshabeh, Kristofor~B. Gibson, Philip~E. Gill, and Truong~Q. Nguyen.
\newblock An augmented {L}agrangian method for total variation video restoration.
\newblock \emph{IEEE Transactions on Image Processing}, 20\penalty0 (11):\penalty0 3097--3111, 2011.

\bibitem[Chen et~al.(2022)Chen, Chen, Liu, Xu, Goel, Wang, Shi, and Wang]{chen2022videoinr}
Zeyuan Chen, Yinbo Chen, Jingwen Liu, Xingqian Xu, Vidit Goel, Zhangyang Wang, Humphrey Shi, and Xiaolong Wang.
\newblock {VideoINR}: Learning video implicit neural representation for continuous space-time super-resolution.
\newblock In \emph{IEEE/CVF Conference on Computer Vision and Pattern Recognition (CVPR)}, 2022.

\bibitem[Chen et~al.(2026)Chen, Yang, Han, Song, Zou, He, Guo, and Zhang]{chen2026diffst}
Zheng Chen, Ruofan Yang, Jin Han, Dehua Song, Zichen Zou, Chunming He, Yong Guo, and Yulun Zhang.
\newblock {DiffST}: Spatiotemporal-aware diffusion for real-world space-time video super-resolution.
\newblock \emph{arXiv preprint arXiv:2605.13182}, 2026.

\bibitem[Choi and Park(2025)]{choi2025dsfn}
Giyong Choi and HyunWook Park.
\newblock Joint video enhancement with deblurring, super-resolution, and frame interpolation network, 2025.

\bibitem[Chung et~al.(2023)Chung, Kim, Mccann, Klasky, and Ye]{chung2023dps}
Hyungjin Chung, Jeongsol Kim, Michael~T. Mccann, Marc~L. Klasky, and Jong~Chul Ye.
\newblock Diffusion posterior sampling for general noisy inverse problems.
\newblock In \emph{International Conference on Learning Representations (ICLR)}, 2023.

\bibitem[Cocquerez et~al.(2003)Cocquerez, Chanas, and Blanc-Talon]{cocquerez2003simultaneous}
Jean~Pierre Cocquerez, Laurent Chanas, and Jacques Blanc-Talon.
\newblock Simultaneous inpainting and motion estimation of highly degraded video-sequences.
\newblock In \emph{Image Analysis (SCIA 2003)}, pages 685--692. Springer, 2003.

\bibitem[Condat(2017)]{condat2017discrete}
Laurent Condat.
\newblock Discrete total variation: New definition and minimization.
\newblock \emph{SIAM Journal on Imaging Sciences}, 10\penalty0 (3):\penalty0 1258--1290, 2017.

\bibitem[Facciolo et~al.(2011)Facciolo, Sadek, Bugeau, and Caselles]{facciolo2011temporally}
Gabriele Facciolo, Rida Sadek, Aur{\'e}lie Bugeau, and Vicent Caselles.
\newblock Temporally consistent gradient domain video editing.
\newblock In \emph{Energy Minimization Methods in Computer Vision and Pattern Recognition (EMMCVPR)}, pages 59--73. Springer, 2011.
\newblock HAL inria-00601455.

\bibitem[Gneiting and Raftery(2007)]{gneiting2007strictly}
Tilmann Gneiting and Adrian~E. Raftery.
\newblock Strictly proper scoring rules, prediction, and estimation.
\newblock \emph{Journal of the American Statistical Association}, 102\penalty0 (477):\penalty0 359--378, 2007.

\bibitem[Guichard(1998)]{guichard1998morphological}
Fr{\'e}d{\'e}ric Guichard.
\newblock A morphological, affine, and {G}alilean invariant scale-space for movies.
\newblock \emph{IEEE Transactions on Image Processing}, 7\penalty0 (3):\penalty0 444--456, 1998.

\bibitem[Guichard and Morel(2000)]{guichard2000image}
Fr{\'e}d{\'e}ric Guichard and Jean-Michel Morel.
\newblock Image analysis and {PDE}'s.
\newblock Lecture notes, working version dated July 15, 2000, 2000.

\bibitem[Guichard et~al.(2004)Guichard, Morel, and Ryan]{guichard2004contrast}
Fr{\'e}d{\'e}ric Guichard, Jean-Michel Morel, and Robert Ryan.
\newblock Contrast invariant image analysis and {PDE}'s.
\newblock Unpublished manuscript, 2004.

\bibitem[H{\'e}naff et~al.(2019)H{\'e}naff, Goris, and Simoncelli]{henaff2019perceptual}
Olivier~J. H{\'e}naff, Robbe L.~T. Goris, and Eero~P. Simoncelli.
\newblock Perceptual straightening of natural videos.
\newblock \emph{Nature Neuroscience}, 22\penalty0 (6):\penalty0 984--991, 2019.

\bibitem[Holler and Kunisch(2014)]{holler2014infimal}
Martin Holler and Karl Kunisch.
\newblock On infimal convolution of {TV}-type functionals and applications to video and image reconstruction.
\newblock \emph{SIAM Journal on Imaging Sciences}, 7\penalty0 (4):\penalty0 2258--2300, 2014.

\bibitem[Horn and Schunck(1981)]{horn1981determining}
Berthold K.~P. Horn and Brian~G. Schunck.
\newblock Determining optical flow.
\newblock \emph{Artificial Intelligence}, 17\penalty0 (1--3):\penalty0 185--203, 1981.

\bibitem[Hu et~al.(2022)Hu, Shen, Wallis, Allen-Zhu, Li, Wang, Wang, and Chen]{hu2022lora}
Edward~J. Hu, Yelong Shen, Phillip Wallis, Zeyuan Allen-Zhu, Yuanzhi Li, Shean Wang, Lu Wang, and Weizhu Chen.
\newblock {LoRA}: Low-rank adaptation of large language models.
\newblock In \emph{International Conference on Learning Representations (ICLR)}, 2022.

\bibitem[Huang et~al.(2016)Huang, Kang, Ahuja, and Kopf]{huang2016temporally}
Jia-Bin Huang, Sing~Bing Kang, Narendra Ahuja, and Johannes Kopf.
\newblock Temporally coherent completion of dynamic video.
\newblock \emph{ACM Transactions on Graphics (Proc. SIGGRAPH Asia)}, 35\penalty0 (6), 2016.

\bibitem[Huang et~al.(2025)Huang, Li, He, Zhou, and Shechtman]{huang2025selfforcing}
Xun Huang, Zhengqi Li, Guande He, Mingyuan Zhou, and Eli Shechtman.
\newblock Self forcing: Bridging the train-test gap in autoregressive video diffusion.
\newblock In \emph{Advances in Neural Information Processing Systems (NeurIPS)}, 2025.

\bibitem[Iglesias and Kirisits(2016)]{iglesias2016convective}
Jos{\'e}~A. Iglesias and Clemens Kirisits.
\newblock Convective regularization for optical flow.
\newblock In \emph{Variational Methods: In Imaging and Geometric Control}, pages 184--201. De Gruyter, Berlin, Boston, 2016.
\newblock arXiv:1505.04938.

\bibitem[Janai et~al.(2017)Janai, G{\"u}ney, Wulff, Black, and Geiger]{janai2017slow}
Joel Janai, Fatma G{\"u}ney, Jonas Wulff, Michael~J. Black, and Andreas Geiger.
\newblock Slow flow: Exploiting high-speed cameras for accurate and diverse optical flow reference data.
\newblock In \emph{IEEE Conference on Computer Vision and Pattern Recognition (CVPR)}, pages 1406--1416, 2017.

\bibitem[Jiang et~al.(2018)Jiang, Sun, Jampani, Yang, Learned-Miller, and Kautz]{jiang2018superslomo}
Huaizu Jiang, Deqing Sun, Varun Jampani, Ming-Hsuan Yang, Erik Learned-Miller, and Jan Kautz.
\newblock Super {SloMo}: High quality estimation of multiple intermediate frames for video interpolation.
\newblock In \emph{IEEE Conference on Computer Vision and Pattern Recognition (CVPR)}, 2018.

\bibitem[Jiang et~al.(2021)Jiang, Campbell, Lu, Li, and Hartley]{jiang2021gma}
Shihao Jiang, Dylan Campbell, Yao Lu, Hongdong Li, and Richard Hartley.
\newblock Learning to estimate hidden motions with global motion aggregation.
\newblock In \emph{IEEE/CVF International Conference on Computer Vision (ICCV)}, 2021.

\bibitem[Jin et~al.(2019)Jin, Hu, and Favaro]{jin2019flawless}
Meiguang Jin, Zhe Hu, and Paolo Favaro.
\newblock Learning to extract flawless slow motion from blurry videos.
\newblock In \emph{IEEE/CVF Conference on Computer Vision and Pattern Recognition (CVPR)}, 2019.

\bibitem[Kawar et~al.(2022)Kawar, Elad, Ermon, and Song]{kawar2022ddrm}
Bahjat Kawar, Michael Elad, Stefano Ermon, and Jiaming Song.
\newblock Denoising diffusion restoration models.
\newblock In \emph{Advances in Neural Information Processing Systems (NeurIPS)}, 2022.

\bibitem[Keller(2007)]{keller2007video}
Sune~H{\o}gild Keller.
\newblock \emph{Video Upscaling Using Variational Methods}.
\newblock PhD thesis, DIKU, University of Copenhagen, 2007.
\newblock DIKU Technical Report 07-03.

\bibitem[Keller et~al.(2005)Keller, Lauze, and Nielsen]{keller2005total}
Sune~H{\o}gild Keller, Fran{\c{c}}ois Lauze, and Mads Nielsen.
\newblock A total variation motion adaptive deinterlacing scheme.
\newblock In \emph{Scale Space and PDE Methods in Computer Vision (Scale-Space)}, pages 408--418. Springer, 2005.

\bibitem[Keller et~al.(2011)Keller, Lauze, and Nielsen]{keller2011videosr}
Sune~H{\o}gild Keller, Fran{\c{c}}ois Lauze, and Mads Nielsen.
\newblock Video super-resolution using simultaneous motion and intensity calculations.
\newblock \emph{IEEE Transactions on Image Processing}, 20\penalty0 (7):\penalty0 1870--1884, 2011.

\bibitem[Kim and Lee(2015)]{kim2015generalized}
Tae~Hyun Kim and Kyoung~Mu Lee.
\newblock Generalized video deblurring for dynamic scenes.
\newblock In \emph{IEEE Conference on Computer Vision and Pattern Recognition (CVPR)}, pages 5426--5434, 2015.

\bibitem[Korcak and Matas(2024)]{korcak2024shutter}
David Korcak and Jiri Matas.
\newblock Video shutter angle estimation using optical flow and linear blur.
\newblock In \emph{Computer Vision Winter Workshop (CVWW)}, pages 57--65, 2024.

\bibitem[Kwon et~al.(2026)Kwon, Park, Chung, and Ye]{kwon2026avis}
Taesung Kwon, Jonghyun Park, Hyungjin Chung, and Jong~Chul Ye.
\newblock Accelerating video inverse problem solvers with autoregressive diffusion models.
\newblock In \emph{Advances in Neural Information Processing Systems (NeurIPS)}, 2026.

\bibitem[Lauze(2004)]{lauze2004thesis}
Fran{\c{c}}ois Lauze.
\newblock \emph{Computational Methods for Motion Recovery, Motion Compensated Inpainting and Applications}.
\newblock PhD thesis, IT University of Copenhagen, Copenhagen, Denmark, 2004.

\bibitem[Lauze and Nielsen(2004)]{lauze2004variational}
Fran{\c{c}}ois Lauze and Mads Nielsen.
\newblock A variational algorithm for motion compensated inpainting.
\newblock In \emph{Proceedings of the British Machine Vision Conference (BMVC)}, pages 80.1--80.11, 2004.

\bibitem[Liu and Nocedal(1989)]{liu1989lbfgs}
Dong~C. Liu and Jorge Nocedal.
\newblock On the limited memory {BFGS} method for large scale optimization.
\newblock \emph{Mathematical Programming}, 45:\penalty0 503--528, 1989.

\bibitem[Liu et~al.(2024)Liu, Qu, Yan, Zeng, Wang, and Liao]{liu2024fvmd}
Jiahe Liu, Youran Qu, Qi Yan, Xiaohui Zeng, Lele Wang, and Renjie Liao.
\newblock Fr{\'e}chet video motion distance: A metric for evaluating motion consistency in videos, 2024.

\bibitem[Loshchilov and Hutter(2019)]{loshchilov2019adamw}
Ilya Loshchilov and Frank Hutter.
\newblock Decoupled weight decay regularization.
\newblock In \emph{International Conference on Learning Representations (ICLR)}, 2019.

\bibitem[Mikula et~al.(2003)Mikula, Preu{\ss}er, Rumpf, and Sgallari]{mikula2003anisotropic}
Karol Mikula, Tobias Preu{\ss}er, Martin Rumpf, and Fiorella Sgallari.
\newblock On anisotropic geometric diffusion in {3D} image processing and image sequence analysis.
\newblock In \emph{Trends in Nonlinear Analysis}, pages 307--321. Springer, 2003.

\bibitem[Nah et~al.(2017)Nah, Kim, and Lee]{nah2017gopro}
Seungjun Nah, Tae~Hyun Kim, and Kyoung~Mu Lee.
\newblock Deep multi-scale convolutional neural network for dynamic scene deblurring.
\newblock In \emph{IEEE Conference on Computer Vision and Pattern Recognition (CVPR)}, 2017.

\bibitem[Nah et~al.(2019)Nah, Baik, Hong, Moon, Son, Timofte, and Lee]{nah2019reds}
Seungjun Nah, Sungyong Baik, Seokil Hong, Gyeongsik Moon, Sanghyun Son, Radu Timofte, and Kyoung~Mu Lee.
\newblock {NTIRE} 2019 challenge on video deblurring and super-resolution: Dataset and study.
\newblock In \emph{IEEE Conference on Computer Vision and Pattern Recognition Workshops (CVPRW)}, 2019.

\bibitem[Palomares et~al.(2014)Palomares, Haro, and Ballester]{palomares2014rotation}
Roberto~P. Palomares, Gloria Haro, and Coloma Ballester.
\newblock A rotation-invariant regularization term for optical flow related problems.
\newblock In \emph{Asian Conference on Computer Vision (ACCV)}, pages 304--319, 2014.

\bibitem[Pang et~al.(2025)Pang, Zhan, Zhu, and Bai]{pangImageMotionBlur2025}
Wang Pang, Zhihao Zhan, Xiang Zhu, and Yechao Bai.
\newblock Image motion blur removal in the temporal dimension with video diffusion models.
\newblock In \emph{IEEE International Conference on Image Processing (ICIP)}, 2025.

\bibitem[Parisotto and Sch{\"o}nlieb(2019)]{parisotto2019tdv}
Simone Parisotto and Carola-Bibiane Sch{\"o}nlieb.
\newblock Total directional variation for video denoising.
\newblock In \emph{Scale Space and Variational Methods in Computer Vision (SSVM)}, pages 522--534. Springer, 2019.

\bibitem[Peebles and Xie(2023)]{peebles2023dit}
William Peebles and Saining Xie.
\newblock Scalable diffusion models with transformers.
\newblock In \emph{IEEE/CVF International Conference on Computer Vision (ICCV)}, 2023.

\bibitem[Rahimi and Tekalp(2025)]{rahimi2025improving}
Nasrin Rahimi and A.~Murat Tekalp.
\newblock Improving temporal consistency and fidelity at inference-time in perceptual video restoration by zero-shot image-based diffusion models.
\newblock \emph{arXiv preprint arXiv:2510.25420}, 2025.

\bibitem[Roxas et~al.(2014)Roxas, Shiratori, and Ikeuchi]{roxas2014video}
Menandro Roxas, Takaaki Shiratori, and Katsushi Ikeuchi.
\newblock Video completion via spatio-temporally consistent motion inpainting.
\newblock \emph{IPSJ Transactions on Computer Vision and Applications}, 6:\penalty0 98--102, 2014.

\bibitem[Rudin et~al.(1992)Rudin, Osher, and Fatemi]{rudin1992tv}
Leonid~I. Rudin, Stanley Osher, and Emad Fatemi.
\newblock Nonlinear total variation based noise removal algorithms.
\newblock \emph{Physica D: Nonlinear Phenomena}, 60\penalty0 (1--4):\penalty0 259--268, 1992.

\bibitem[Sadek et~al.(2013)Sadek, Facciolo, Arias, and Caselles]{sadek2013gbve}
Rida Sadek, Gabriele Facciolo, Pablo Arias, and Vicent Caselles.
\newblock A variational model for gradient-based video editing.
\newblock \emph{International Journal of Computer Vision}, 103\penalty0 (1):\penalty0 127--162, 2013.

\bibitem[Salgado and S{\'a}nchez(2007)]{salgado2007temporal}
Agust{\'i}n Salgado and Javier S{\'a}nchez.
\newblock Temporal constraints in large optical flow estimation.
\newblock In \emph{Computer Aided Systems Theory -- {EUROCAST} 2007}, pages 709--716. Springer, 2007.

\bibitem[S{\'a}nchez et~al.(2013)S{\'a}nchez, Salgado, and Monz{\'o}n]{sanchez2013consistent}
Javier S{\'a}nchez, Agust{\'i}n Salgado, and Nelson Monz{\'o}n.
\newblock Optical flow estimation with consistent spatio-temporal coherence models.
\newblock In \emph{Proc. International Conference on Computer Vision Theory and Applications (VISAPP)}, pages 366--369. SciTePress, 2013.

\bibitem[Shang et~al.(2023)Shang, Ren, Yang, Zhang, Ma, and Zuo]{shang2023vidue}
Wei Shang, Dongwei Ren, Yi Yang, Hongzhi Zhang, Kede Ma, and Wangmeng Zuo.
\newblock Joint video multi-frame interpolation and deblurring under unknown exposure time.
\newblock In \emph{IEEE/CVF Conference on Computer Vision and Pattern Recognition (CVPR)}, pages 13935--13944, 2023.

\bibitem[Shechtman et~al.(2005)Shechtman, Caspi, and Irani]{shechtman2005spacetime}
Eli Shechtman, Yaron Caspi, and Michal Irani.
\newblock Space-time super-resolution.
\newblock \emph{IEEE Transactions on Pattern Analysis and Machine Intelligence}, 27\penalty0 (4):\penalty0 531--545, 2005.

\bibitem[Shen et~al.(2020)Shen, Bao, Zhai, Chen, Min, and Gao]{shen2020bin}
Wang Shen, Wenbo Bao, Guangtao Zhai, Li Chen, Xiongkuo Min, and Zhiyong Gao.
\newblock Blurry video frame interpolation.
\newblock In \emph{IEEE/CVF Conference on Computer Vision and Pattern Recognition (CVPR)}, 2020.

\bibitem[Shen and Meinshausen(2025)]{shen2025engression}
Xinwei Shen and Nicolai Meinshausen.
\newblock Engression: Extrapolation through the lens of distributional regression.
\newblock \emph{Journal of the Royal Statistical Society Series B: Statistical Methodology}, 87\penalty0 (3):\penalty0 653--677, 2025.

\bibitem[Spagnoletti et~al.(2025)Spagnoletti, Almansa, and Pereyra]{spagnoletti2025lvtino}
Alessio Spagnoletti, Andr{\'e}s Almansa, and Marcelo Pereyra.
\newblock {LVTINO}: {LAtent} video consis{T}ency {IN}verse s{O}lver for high definition video restoration.
\newblock \emph{arXiv preprint arXiv:2510.01339}, 2025.

\bibitem[Spagnoletti et~al.(2026)Spagnoletti, Kemajou~Mbakam, Spence, Almansa, and Pereyra]{spagnoletti2026bam}
Alessio Spagnoletti, Charlesquin Kemajou~Mbakam, Jonathan Spence, Andr{\'e}s Almansa, and Marcelo Pereyra.
\newblock {BAM!} {Bayesian} {Anything} {Model}: a foundation model for generative computational imaging.
\newblock \emph{arXiv preprint arXiv:2609.39660}, 2026.

\bibitem[Su et~al.(2017)Su, Delbracio, Wang, Sapiro, Heidrich, and Wang]{su2017deep}
Shuochen Su, Mauricio Delbracio, Jue Wang, Guillermo Sapiro, Wolfgang Heidrich, and Oliver Wang.
\newblock Deep video deblurring for hand-held cameras.
\newblock In \emph{IEEE/CVF Conference on Computer Vision and Pattern Recognition (CVPR)}, 2017.

\bibitem[Sun et~al.(2025)Sun, Sun, Liu, Wu, Zhang, and Zhang]{sun2025dloral}
Yujing Sun, Lingchen Sun, Shuaizheng Liu, Rongyuan Wu, Zhengqiang Zhang, and Lei Zhang.
\newblock One-step diffusion for detail-rich and temporally consistent video super-resolution.
\newblock In \emph{Advances in Neural Information Processing Systems (NeurIPS)}, 2025.

\bibitem[Sundaram et~al.(2010)Sundaram, Brox, and Keutzer]{sundaram2010dense}
Narayanan Sundaram, Thomas Brox, and Kurt Keutzer.
\newblock Dense point trajectories by {GPU}-accelerated large displacement optical flow.
\newblock In \emph{European Conference on Computer Vision (ECCV)}, pages 438--451, 2010.

\bibitem[Teed and Deng(2020)]{teed2020raft}
Zachary Teed and Jia Deng.
\newblock {RAFT}: Recurrent all-pairs field transforms for optical flow.
\newblock In \emph{European Conference on Computer Vision (ECCV)}, pages 402--419, 2020.

\bibitem[Volz et~al.(2011)Volz, Bruhn, Valgaerts, and Zimmer]{volz2011temporal}
Sebastian Volz, Andr{\'e}s Bruhn, Levi Valgaerts, and Henning Zimmer.
\newblock Modeling temporal coherence for optical flow.
\newblock In \emph{IEEE International Conference on Computer Vision (ICCV)}, 2011.

\bibitem[{Wan Team}(2025)]{wan2025}
{Wan Team}.
\newblock Wan: Open and advanced large-scale video generative models, 2025.

\bibitem[Wang et~al.(2026)Wang, Lin, Lin, Ren, Wei, Yue, Zhou, Chen, Zhao, Yang, Xiao, Loy, and Jiang]{wang2026seedvr2}
Jianyi Wang, Shanchuan Lin, Zhijie Lin, Yuxi Ren, Meng Wei, Zongsheng Yue, Shangchen Zhou, Hao Chen, Yang Zhao, Ceyuan Yang, Xuefeng Xiao, Chen~Change Loy, and Lu Jiang.
\newblock {SeedVR2}: One-step video restoration via diffusion adversarial post-training.
\newblock In \emph{International Conference on Learning Representations (ICLR)}, 2026.

\bibitem[Wang et~al.(2004)Wang, Bovik, Sheikh, and Simoncelli]{wang2004ssim}
Zhou Wang, Alan~C. Bovik, Hamid~R. Sheikh, and Eero~P. Simoncelli.
\newblock Image quality assessment: From error visibility to structural similarity.
\newblock \emph{IEEE Transactions on Image Processing}, 13\penalty0 (4):\penalty0 600--612, 2004.

\bibitem[Wei et~al.(2026)Wei, Li, Zhou, Cong, Zhao, and Bai]{wei2026osdenhancer}
Shuoyan Wei, Feng Li, Chen Zhou, Runmin Cong, Yao Zhao, and Huihui Bai.
\newblock Taming real-world space-time video super-resolution with one-step diffusion.
\newblock \emph{arXiv preprint arXiv:2601.20308}, 2026.

\bibitem[Weickert and Schn{\"o}rr(2001)]{weickert2001spatiotemporal}
Joachim Weickert and Christoph Schn{\"o}rr.
\newblock Variational optic flow computation with a spatio-temporal smoothness constraint.
\newblock \emph{Journal of Mathematical Imaging and Vision}, 14\penalty0 (3):\penalty0 245--255, 2001.

\bibitem[Werlberger et~al.(2011)Werlberger, Pock, Unger, and Bischof]{werlberger2011tvl1interp}
Manuel Werlberger, Thomas Pock, Markus Unger, and Horst Bischof.
\newblock Optical flow guided {TV-L1} video interpolation and restoration.
\newblock In \emph{Energy Minimization Methods in Computer Vision and Pattern Recognition (EMMCVPR)}, pages 273--286, 2011.

\bibitem[Xiang et~al.(2020)Xiang, Tian, Zhang, Fu, Allebach, and Xu]{xiang2020zooming}
Xiaoyu Xiang, Yapeng Tian, Yulun Zhang, Yun Fu, Jan~P. Allebach, and Chenliang Xu.
\newblock Zooming slow-mo: Fast and accurate one-stage space-time video super-resolution.
\newblock In \emph{IEEE/CVF Conference on Computer Vision and Pattern Recognition (CVPR)}, 2020.

\bibitem[Xu et~al.(2021)Xu, Xu, Li, Wang, Sun, and Cheng]{xu2021tmnet}
Gang Xu, Jun Xu, Zhen Li, Liang Wang, Xing Sun, and Ming-Ming Cheng.
\newblock Temporal modulation network for controllable space-time video super-resolution.
\newblock In \emph{IEEE/CVF Conference on Computer Vision and Pattern Recognition (CVPR)}, 2021.

\bibitem[Yin et~al.(2025)Yin, Zhang, Zhang, Freeman, Durand, Shechtman, and Huang]{yin2025causvid}
Tianwei Yin, Qiang Zhang, Richard Zhang, William~T. Freeman, Fr{\'e}do Durand, Eli Shechtman, and Xun Huang.
\newblock From slow bidirectional to fast autoregressive video diffusion models.
\newblock In \emph{IEEE/CVF Conference on Computer Vision and Pattern Recognition (CVPR)}, 2025.

\bibitem[Zhang et~al.(2018)Zhang, Isola, Efros, Shechtman, and Wang]{zhang2018lpips}
Richard Zhang, Phillip Isola, Alexei~A. Efros, Eli Shechtman, and Oliver Wang.
\newblock The unreasonable effectiveness of deep features as a perceptual metric.
\newblock In \emph{IEEE/CVF Conference on Computer Vision and Pattern Recognition (CVPR)}, 2018.

\bibitem[Zhong et~al.(2023)Zhong, Cao, Ji, Zheng, and Sato]{zhong2023bit}
Zhihang Zhong, Mingdeng Cao, Xiang Ji, Yinqiang Zheng, and Imari Sato.
\newblock Blur interpolation transformer for real-world motion from blur.
\newblock In \emph{IEEE/CVF Conference on Computer Vision and Pattern Recognition (CVPR)}, 2023.

\bibitem[Zhou et~al.(2024)Zhou, Yang, Wang, Luo, and Loy]{zhou2024upscaleavideo}
Shangchen Zhou, Peiqing Yang, Jianyi Wang, Yihang Luo, and Chen~Change Loy.
\newblock {Upscale-A-Video}: Temporal-consistent diffusion model for real-world video super-resolution.
\newblock In \emph{IEEE/CVF Conference on Computer Vision and Pattern Recognition (CVPR)}, 2024.

\end{thebibliography}
}

\clearpage
\setcounter{page}{1}
\maketitlesupplementary
\appendix

\section{Variational priors for temporal super-resolution}
\label{app:variational}

This appendix asks one question of the intrinsic priors of \cref{sec:tv,sec:curv}: which video do they prefer to the
true motion of an object observed every $K$ frames? $\TVthree$ prefers a \emph{strobe} or a \emph{held blur} once the
object moves by more than about its size between two observations. This is a property of the continuous total
variation: the finite differences lower the thresholds, and the Shannon total variation, which removes their bias,
keeps the preference (\cref{app:tv}). The acceleration priors, in contrast, give the true motion zero cost at every
speed in the continuum. The finite-difference discretisation of $\Rcurv$, which has no flow to follow, loses this once
an edge moves by more than its width per frame, and then prefers a cross-fade (\cref{app:curv}); following the edge
across such displacements is what the warps of the trajectory models do (\cref{app:other_considerations}).
\Cref{tab:priors_scorecard} sums up. \Cref{app:costs} gives the derivations and the stencils, and
\cref{app:acc_penalty} a remark on the penalty of the trajectory models.

\newcounter{savedtable}
\newcounter{savedfigure}
\setcounter{savedtable}{\value{table}}
\setcounter{table}{0}
\begingroup
\renewcommand{\thetable}{A.\arabic{table}}
\renewcommand{\theHtable}{A.\arabic{table}}
\begin{table*}[t]
  \centering
  \small
  \caption{\textbf{Which video each prior prefers} to the true motion of an object of width $w$ moving by $v$ pixels
  per frame, observed every $K$ frames (one space dimension, \cref{fig:tv3_candidates}; costs per {observation period of $K$ frames, one frame} counted as one pixel).}
  \label{tab:priors_scorecard}
  \begin{tabular}{@{}llll@{}}
    \toprule
    Prior & Cost of the true motion & Preferred for a thin, fast object & See \\
    \midrule
    $\TVthree$, continuous & $2K\sqrt{1+v^2}$, growing with $Kv$ & strobe ($m=1$), held blur ($m=K$) & A.1, A.3 \\
    $\TVthree$, finite differences & larger, up to $2K(1+v)$ & the same, from a lower speed & \cref{fig:jump},
    \cref{fig:tv3_candidates}d \\
    Shannon total variation & close to the continuous one & the same (the small disk of \cref{fig:part1}a vanishes) &
    A.1 \\
    $\Rcurv$, continuous & $0$ for straight edges ($>0$ for curved ones) & -- & A.2, B.5 \\
    $\Rcurv$, finite differences & grows with the speed (\cref{fig:energy}) & cross-fade, beyond an edge width per
    frame & A.2 \\
    $\Rtraj$, continuous & $0$ & the true motion, as the only minimiser & A.2 \\
    \bottomrule
  \end{tabular}
\end{table*}
\endgroup
\setcounter{table}{\value{savedtable}}

\subsection{Total variation: the motion costs more than a strobe or a held blur}
\label{app:tv}
With forward differences $D_x,D_y,D_t$ and Neumann boundaries, the vectorial space--time total variation is
\begin{equation}
  \TVthree(u)=\sum_{t,i,j}\Big(\sum_{c}(D_xu_c)^2+(D_yu_c)^2+(D_tu_c)^2\Big)^{1/2},
  \label{eq:tv3_discrete}
\end{equation}
minimised under the data term by Chambolle--Pock iterations~\cite{chambolle2011first}.

{}

\paragraph{{Spurious solutions.}} As the area of the isosurfaces (\cref{sec:tv}), $\TVthree$
charges a moving object for the side area of its trajectory, which grows with the distance travelled.
\Cref{fig:tv3_candidates} compares the true motion with two videos that give the same observations {as the ground truth, each for a different temporal degradation operator}. The
\emph{strobe} {gives the same observation as the ground truth for frame subsampling ($m=1$). It} shows each exposure average during its exposure and nothing in between. The object vanishes between observations, resulting in the jump of \cref{fig:part1}a. With an open shutter ($m=K$) there is no
gap. In this case, the \emph{held blur} gives the same observation as the ground truth: each exposure average is held over its period (\cref{fig:part1}c). {The three videos repeat in every observation period of $K$ frames, up to a shift, so we compare their costs over one period, which the cost of a clip multiplies by the number of periods. One frame is counted as one pixel: $\TVthree$ adds lengths in time and in space, and is not invariant to how they are scaled against each other (\cref{app:costs}). }For an object of width $w$ moving by $v$ pixels per frame, the motion costs
$2K\sqrt{1+v^2}$ per period, and both candidates cost at most $2w(1+1/v)$, whatever $K$ (\cref{app:costs}).

\setcounter{savedfigure}{\value{figure}}
\setcounter{figure}{0}
\begingroup
\renewcommand{\thefigure}{A.\arabic{figure}}
\renewcommand{\theHfigure}{A.\arabic{figure}}
\begin{figure*}[t]
  \centering
  \includegraphics[width=0.9\textwidth]{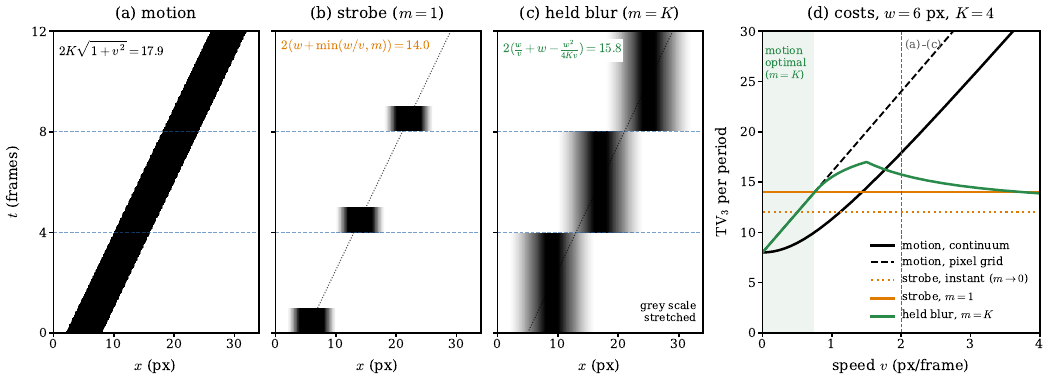}
  \caption{\textbf{{Spurious solutions, and their total variation}} ($x$--$t$ plane, one space
  dimension; an object of width $w=6$ pixels and contrast $1$ moving by $v=2$ pixels per frame, observed every $K=4$
  frames; continuous $\TVthree$, {one frame} counted as one pixel). (a) True motion. (b) Strobe, for one-frame
  exposures ($m=1$): each exposure average is shown during its exposure only. (c) Held blur, for an open shutter
  ($m=K$): each exposure average is held over its period (grey scale stretched). (d) $\TVthree$ per {observation }period against
  the speed: the strobe costs less than the motion from $v\approx1.1$ (instants) or $1.4$ (one-frame exposures), the
  held blur from $v\approx1.8$; in the shaded band, $Kv\le w/2$, the motion is a minimiser for an open shutter.
  Dashed: the motion counted on the pixel grid, $2K(1+v)$ (the count of \cref{fig:jump}a, an upper bound for the
  finite differences), which lowers every threshold, here to $v\approx0.5$--$0.8$. Dotted in (a)--(c): the true
  trajectory; dashed: period boundaries.}
  \label{fig:tv3_candidates}
\end{figure*}
\endgroup
\setcounter{figure}{\value{savedfigure}}

\noindent{}
With one-frame exposures, the strobe is cheaper than the true motion as soon as
$w+\min(w/v,1)<K\sqrt{1+v^2}$: in particular once the object moves by more than its size between two observations,
$Kv\ge w+1$, and even for a static object thinner than the gap, $w+1<K$. With an open shutter, the held blur is
cheaper once $Kv>\sqrt2\,w$: $\TVthree$ keeps the motion blur of thin, fast objects, which is why only the flow model
deblurs the car of \cref{fig:part1}c. The true motion is a minimiser only for slow, wide objects with an open shutter,
$Kv\le w/2$; in between, the minimiser is neither candidate. These are costs of the continuous total variation, which
every consistent discretisation inherits.

\begin{figure}[h]
  \centering
  \resizebox{\linewidth}{!}{%
  \begin{tikzpicture}[scale=0.30]
    \foreach \ox/\lab in {0/{(a) true motion: $16$}, 9/{(b) {strobe}: $12$}, 18/{(c) held average: $8$}} {
      \draw[step=1, gray!35, very thin] (\ox-0.5, -0.5) grid (\ox+5.5, 4.5);
      \draw[->, gray] (\ox-0.5, -0.5) -- (\ox+5.8, -0.5) node[right, black] {\scriptsize $x$};
      \draw[->, gray] (\ox-0.5, -0.5) -- (\ox-0.5, 4.8) node[above, black] {\scriptsize $t$};
      \node[below] at (\ox+2.5, -0.8) {\scriptsize \lab};
    }
    \foreach \k in {0,1,2,3} { \fill[linkblue!70] (\k, \k) rectangle (\k+1, \k+1); }
    \draw[dashed, black!70] (0, 0) -- (4, 4);
    \fill[orange!80] (9, 0) rectangle (11, 1);
    \fill[orange!80] (11, 2) rectangle (13, 3);
    \fill[linkblue!35] (18, 0) rectangle (20, 2);
    \fill[linkblue!35] (20, 2) rectangle (22, 4);
    \draw[dashed, black!70] (18, 0) -- (22, 4);
  \end{tikzpicture}}
  \caption{{\textbf{The same comparison on the pixel grid} ($x$--$t$ plane; four
  frames observed as two pair averages, $K=m=2$). (a) True motion: a one-pixel object moving by one pixel per frame.
  (b) Strobe: each pair average concentrated in one frame, as a two-pixel bar at twice its grey level. (c) Held blur:
  each pair average, of grey level $\frac12$, held over its two frames. The three videos have the same observations.
  Counted in pixel sides, their total variations are $16$, $12$ and $8$. In the continuum, (b) and (c) keep these
  values, but (a) costs only $2+8\sqrt2\approx13.3$, since its edges are diagonal lines rather than staircases. With
  the isotropic differences of~\eqref{eq:tv3_discrete}, the costs are $13.7$, $10.8$ and $7.4$. In every case the held
  blur is the cheapest.}}
  \label{fig:jump}
\end{figure}
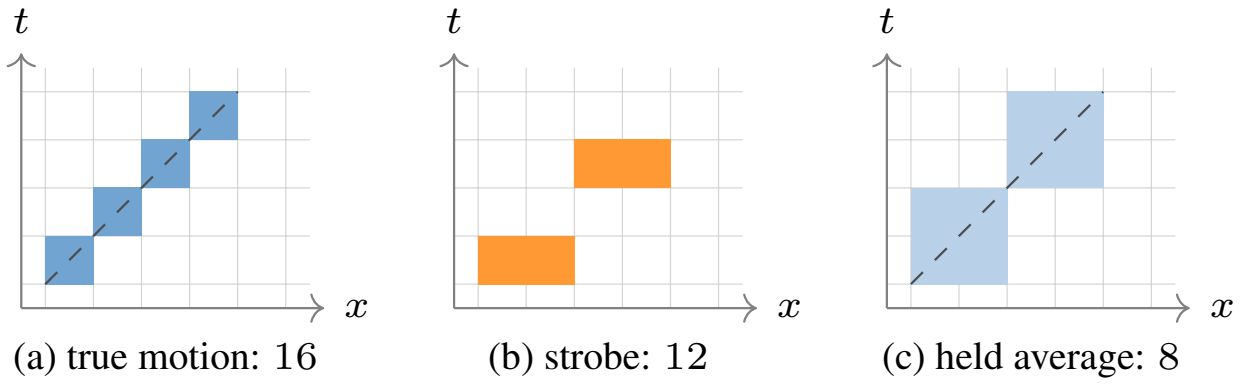

\paragraph{Is it the discretisation? Only in part.} {On the pixel grid, the finite
differences measure an edge in the $x$--$t$ plane by the pixel sides along it. This is exact for the strobe and the held
blur, whose edges are horizontal or vertical. A moving object has slanted edges, which the grid draws as staircases:
each costs up to $K(1+v)$ per period instead of $K\sqrt{1+v^2}$. The discretisation therefore overcharges the true
motion, and the spurious solutions become cheaper at a lower speed (dashed curve in \cref{fig:tv3_candidates}d). It
does not change which video is the cheapest. \Cref{fig:jump} shows a small example, where the held blur wins both on
the grid and in the continuum.}

\paragraph{Shannon total variation.} The Shannon total variation~\cite{abergel2017shannon} is a refinement of the discretisation of the
total-variation zooming of Malgouyres and Guichard\footnote{\label{fn:mg}F.~Malgouyres and F.~Guichard, Edge direction
preserving image zooming: a mathematical and numerical analysis, \emph{SIAM J. Numer. Anal.} 39(1):1--37, 2001,
\href{https://doi.org/10.1137/S0036142999362286}{doi:10.1137/S0036142999362286}.}: the total variation of a
trigonometric polynomial, computed as a Riemann sum of its exact gradient on a finer grid, minimised among the images
that reproduce the data. This is a very good approximation of the TV in the continuous case. It keeps the direction of straight edges once the grid is fine enough (their Prop.~3.9 and
Cor.~3.10), but pixels that the data constrain too weakly still collapse to lower the total variation (their Fig.~11),
a spatial counterpart of the preference above. We extend it to space--time: the exact gradient of the trigonometric
interpolate $U$ of $u$ is sampled on an $r$-times finer grid, $\mathrm{STV}_r(u)=r^{-3}\sum\|\nabla U\|$, with a
three-dimensional DFT mirrored in time, evaluated with zero-padded FFTs and minimised with the same primal--dual
iterations. It removes the staircase of \cref{fig:jump}a and is excellent on smooth, band-limited edges ($63.2$
against $50.5$\,dB for $\TVthree$ on a translating edge subsampled by 4), at about 30 times the cost. Since the
preference for vanishing or blur belongs to the total variation itself, it still makes the small disk of
\cref{fig:part1}a vanish: it raises the PSNR from $25.3$ to $28.1$\,dB, below holding the observed frames ($29.6$\,dB)
and far below the curvature prior ($45.0$\,dB). This is why we regularise trajectories rather than refine the
discretisation of the total variation.

\subsection{The curvature prior: discretisation speed limit}
\label{app:curv}

We recall the notation of \cref{sec:curv}: where $g=\|\nabla u\|>0$, $\mathbf n=\nabla u/g$ is the normal of the level line, $\phi_n=-u_t/g$ its normal speed, and $a_n$ the normal acceleration of the normal flow $\phi^\perp=\phi_n\mathbf n$, so that $\Rcurv(u)=\iint g\,\rho(a_n)\,dq\,dt$.

\paragraph{In the continuum, the true motion costs nothing.} Consider a translation $u(q,t)=u_0(q-\boldsymbol v t)$ in which the
level lines of $u_0$ are straight, as in the one-dimensional videos of \cref{app:tv}. Its normal speed is the same
everywhere and does not change in time, so $a_n=0$ and $\Rcurv(u)=0$, whatever the speed. The true flow $\boldsymbol v$
is constant and conserves brightness, so $\Rtraj(u,\boldsymbol v)=0$ as well. $\TVthree$, by contrast, charges
$2K\sqrt{1+v^2}$ per period. If the level lines are curved, $\Rcurv(u)>0$, while $\Rtraj(u,\boldsymbol v)$ stays zero
(\cref{app:canonical_motions}).

Moreover, for $\Rtraj$, the true motion is the only zero-cost video. Assume $\mu,\alpha,\beta>0$, and that $\rho$
vanishes only at $0$. Let $\tilde u$ be a video that has the observations of \cref{fig:tv3_candidates} and, with some
flow $\phi$, zero cost. Then $\nabla\phi=0$ and $\Dconv\phi\phi=0$, hence a constant flow $\phi\equiv c$, and
$\Dconv\phi\tilde u=0$, hence $\tilde u(q,t)=f(q-ct)$ for some frame $f$. The exposure averages of $\tilde u$ are
translates of one profile by $cK$ from one observation to the next, and those of the data by $vK$. Since the object
has finite extent, $c=v$. The exposure average is then $f$ blurred by a box of width $vm$, which determines $f$ because
$f$ has compact support. Hence $f=u_0$, that is, $\tilde u=u$, for every speed $v$, width $w$ and exposure $m$. We
make no such claim for $\Rcurv$: it is defined through derivatives of $u$, and whether it excludes the strobe, which is
discontinuous in time, depends on how it is extended to sharp edges.

\begin{figure}[h]
  \centering
  \includegraphics[width=\linewidth]{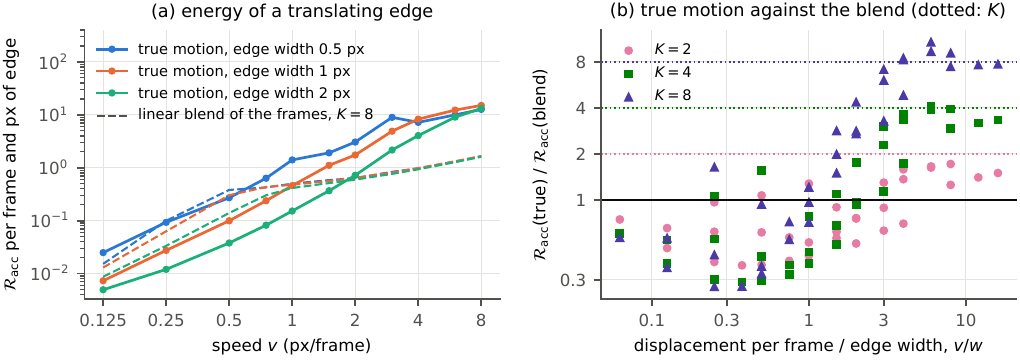}
  \caption{\textbf{Curvature energy of a translating edge.} (a) $\Rcurv$ per frame and per pixel of edge length for
  the true motion (solid) and the linear blend of its frames subsampled by $K=8$ (dashed). (b) Ratio of the two
  against the displacement per frame relative to the edge width: below $1$ for slow motion, close to $K$ (dotted) for
  fast motion.}
  \label{fig:energy}
\end{figure}

\paragraph{A speed limit of the finite differences.} The derivatives in $a_n$ are finite differences, with $g$
regularised as $g_\varepsilon=(g^2+\varepsilon^2)^{1/2}$. Where $g\ll\varepsilon$, the density of $\Rcurv$ reduces to
$|u_{tt}|$, a second difference at a fixed pixel rather than an acceleration along a trajectory. An edge of contrast
$c$ that moves by much more than its width per frame is seen by every pixel it sweeps as a step in time, of cost $2c$;
a cross-fade of the observations replaces it by a ramp over the $K$ frames of the gap, of cost $2c/K$.
\Cref{fig:energy} measures this on a translating edge: the true motion is preferred for slow motion, and the ratio
approaches $K$ once the edge moves by more than a few times its width. On the car of \cref{fig:part1}c (about 5\,px
per frame), the true video has $7.5$ times the energy of the linear interpolation at $K=8$, and the curvature model
started from the flow interpolation reaches an energy $17$ times lower than that of the ground truth. With averaging,
blends are no longer cheaper than the motion, but the sharp video costs about $K/2$ times the blurred one: the
curvature prior cannot deblur. Following the edge across such displacements requires a flow, which is what the warps
of the trajectory models provide (\cref{app:other_considerations}).

\paragraph{Geometry.} At a voxel where $g>0$, the plane spanned by $\mathbf n$ and the time axis cuts the isosurface
along a curve $s(t)$, the position of the level line along its normal. Differentiating $u$ twice along this curve
gives $s'=\phi_n$ and $s''=a_n=-D^2u(V^\perp,V^\perp)/g$ (\cref{app:costs}; \cref{prop:accel_bc} gives the same
expression): the section moves with the normal flow and accelerates with the $a_n$ of~\eqref{eq:racc}, and its
curvature is $a_n/(1+\phi_n^2)^{3/2}$~\cite{mikula2003anisotropic}. We penalise $a_n$, the numerator of this curvature,
because the penalty of the curvature on a given acceleration decays like $(1+v^2)^{-3/2}$ with the speed $v$.

\paragraph{Discretisation.} The stencils and constants are in \cref{app:costs}. The model
$\min_u\frac12\|Pu-y\|^2+\eta\Rcurv(u)$ ($\eta=10^{-3}$, $\varepsilon=3\cdot10^{-2}$) is minimised by L-BFGS on a
two-level spatial pyramid, which makes moderate motions sub-pixel at the coarse level.

\subsection{Cost comparisons and discretisation details}
\label{app:costs}

\paragraph{Frame subsampling.} In one space dimension, with one grey level and a frame period counted as one pixel,
$\TVthree$ of a binary video is the perimeter of the object in the $x$--$t$ plane. An object of width $w$ that moves by
$v$ pixels per frame costs $2K\sqrt{1+v^2}$ per observation period of $K$ frames (two slanted edges). Shown only at the
observed frame (the strobe), it costs $2(w+1)$ on the frame grid, and $2w$ in continuous time, where the flash can be made
arbitrarily brief but not cheaper, since each vertical line through it crosses its boundary twice. Vanishing is therefore
cheaper when $w+1<K\sqrt{1+v^2}$ ($w<K\sqrt{1+v^2}$ in continuous time): in particular when $Kv\ge w+1$, and even for
a static object when $K>w+1$. The thresholds depend on how a frame period is scaled against a pixel, to which
$\TVthree$ is not invariant.

\paragraph{Open shutter.} With $m=K$, holding each exposure average $\bar y$ over its period reproduces the data at a
cost of at most $K\,\mathrm{TV}(\bar y)+2\|\bar y\|_1\le2(w/v+w)$ per period, below the cost of the motion,
$2K\sqrt{1+v^2}\ge\sqrt2\,K(1+v)$, whenever $Kv>\sqrt2\,w$. The exact cost of the held average,
$2K\big(\min(\varrho,1)+v\varrho-v\varrho^2/4\big)$ with $\varrho=w/(Kv)\ge\frac12$, equals that of the motion at
$\varrho=\varrho^*(v)$, which grows from about $0.8$ for $v\le1$ to $2$ as $v\to\infty$. Conversely, the true motion is
a minimiser when $Kv\le w/2$: for every video consistent with the data, the spatial and the temporal variations are at
least $A=\sum_kK\,\mathrm{TV}(\bar y_k)$ and $B=\sum_k\|\bar y_{k+1}-\bar y_k\|_1$, so $\TVthree(u)\ge(A^2+B^2)^{1/2}$,
a bound that the motion attains when $Kv\le w/2$. Between the two regimes neither candidate is the minimiser: numerically,
the object moves slowly within each exposure and jumps at its end.

\paragraph{The curvature prior.} With the notation of \cref{app:continuous_setting}, differentiating
$u(p+s(t)\,\mathbf n,t)=u(p)$ once and twice at the voxel $p$ gives $g\,s'+u_t=0$ and $g\,s''+u_{tt}+2s'\,\partial_nu_t
+s'^2u_{nn}=0$, hence, as in the expression~\eqref{eq:an_perp} of \cref{prop:accel_bc}, $s''=-D^2u(V^\perp,V^\perp)/g=-N/g^5$ with
\begin{equation}
  N=g^4u_{tt}-2g^2u_t\,\nabla u\cdot\nabla u_t+u_t^2\,\nabla u^\top\nabla^2u\,\nabla u.
  \label{eq:N}
\end{equation}
The derivatives in~\eqref{eq:N} are centred differences on the video grid, a frame period counting as one pixel,
with replicated borders: $(u_+-u_-)/2$ for $u_t$ and $\nabla u$, $u_+-2u+u_-$ for $u_{tt}$ and the diagonal of
$\nabla^2u$, and $(u_{++}-u_{+-}-u_{-+}+u_{--})/4$ for $\nabla u_t$ and $u_{xy}$. The penalty is the Charbonnier
function $\rho(a)=(a^2+\delta^2)^{1/2}-\delta$ with $\delta=10^{-2}$, and $\varepsilon=3\cdot10^{-2}$, for
intensities in $[0,1]$; colour channels are summed. The gradient norm $g$ is replaced by $g_\varepsilon$ in~\eqref{eq:N}, in the
denominator and in the weight, so that where $g\ll\varepsilon$, $N\approx\varepsilon^4u_{tt}$ and the density is
$|u_{tt}|$ (\cref{app:curv}). This is the behaviour of any penalty of order two on the profile of an edge, which grows
like $C^{\mathrm{ord}-1}$ when the edge is compressed by a factor $C$, while the total variation is indifferent to the
profile (Malgouyres and Guichard\footref{fn:mg}, Sec.~3.3.2).

\subsection{Penalty on the trajectory acceleration}
\label{app:acc_penalty}
The trajectory models penalise the acceleration with the Charbonnier penalty $\rho$, which is quadratic below
$\delta$ and close to $\|a\|$ above it. We explain here why we do not use a squared penalty instead.

Consider a trajectory between two observations, $K$ frames apart, whose velocity changes by $\Delta v$ over the gap. Its
accelerations $a_1,\dots,a_K$ at the $K$ frames add up to $\Delta v$, and the two penalties distribute this change
differently.

With the $\ell^1$ penalty, the triangle inequality gives $\sum_t\|a_t\|\ge\|\Delta v\|$, with equality whenever all the
accelerations point in the same direction, in particular when the trajectory turns once, at the observation. Straight
segments between the observed positions (the chords of a constant-velocity interpolation) are therefore optimal. A
smooth curve such as an arc of a circle, whose accelerations change direction, costs more.

With a squared penalty, the Cauchy--Schwarz inequality gives $\sum_t\|a_t\|^2\ge\|\Delta v\|^2/K$, with equality when all
the accelerations are equal. A single turn costs $\|\Delta v\|^2$, which is $K$ times more, so the squared penalty
spreads the turn over the gap and bends the chords into a smooth curve.

The squared penalty therefore recovers curved trajectories better: $+1.6$\,dB on a disk moving on a circle, subsampled
by 4. On real videos, however, most trajectories are nearly straight, and the gain is marginal and concentrated on
rotating wheels, so we keep the Charbonnier penalty. For accelerations below $\delta$, the Charbonnier penalty is
quadratic and behaves like the squared one.

\section{Analysis of curvature-based regularisers}
\label{app:motion_priors}

This appendix supports five statements of \cref{sec:temporal}, all in the continuous setting of
\cref{sec:continuous}:
\begin{enumerate}
  \item the discretisations~\eqref{eq:joint} and~\eqref{eq:fb} are consistent with the continuous
  regulariser~\eqref{eq:traj} (\cref{app:continuous_traj});
  \item the normal acceleration of the normal flow is $a_n=-D^2u(V,V)/g$ (\cref{prop:accel_bc});
  \item the curvature prior~\eqref{eq:racc} is the trajectory regulariser with normal acceleration, evaluated at the
  normal flow (\cref{thm:traj_n_racc});
  \item $\Rcurv$ penalises the uniform translation of curved edges, whereas $\operatorname{accel}(u)$ and $\Rtraj$ do
  not (\cref{app:canonical_motions});
  \item minimising that regulariser over the flows that satisfy brightness constancy gives the apparent acceleration
  $\operatorname{accel}(u)$ of Alvarez \etal~\cite{alvarez1993axioms} (\cref{thm:traj_n_accel}).
\end{enumerate}
\Cref{app:continuous_setting} tells the story of statements 2--5 with two pictures and no proofs.
\Cref{app:continuous_traj,app:canonical_flows,app:traj_normal,app:canonical_motions} state and prove them,
\cref{app:other_considerations} gathers remarks that the main text does not need, and \cref{app:proofs} holds the
longer proofs.

\subsection{Overview: brightness-constant flows and their acceleration}
\label{app:continuous_setting}

\paragraph{Notation.} We use the notation of \cref{sec:continuous,sec:curv}. The video $u$ and the velocity field
$\phi$ are defined on $\Omega\times[0,T]$, and $\phi$ is the continuous counterpart of the forward flow $\ff_t$ per
unit time. Trajectories solve $\xi'(t)=\phi(\xi(t),t)$, $\Dconv\phi f=\partial_tf+(\phi\cdot\nabla)f$ is the rate of
change of a field $f$ along them, and $a=\Dconv\phi\phi=\xi''$ is their acceleration. Where $g=\|\nabla u\|>0$,
$\mathbf n=\nabla u/g$, $\boldsymbol\tau=\mathbf n^\perp$ (rotated by $+90^\circ$), $\phi=\phi_n\mathbf
n+\phi_\tau\boldsymbol\tau$ and $a=a_n\mathbf n+a_\tau\boldsymbol\tau$. We write $\partial_n=\mathbf n\cdot\nabla$,
$\partial_\tau=\boldsymbol\tau\cdot\nabla$, $u_{nn}=\mathbf n^\top\nabla^2u\,\mathbf n$, $u_{n\tau}=\mathbf
n^\top\nabla^2u\,\boldsymbol\tau$, $u_{\tau\tau}=\boldsymbol\tau^\top\nabla^2u\,\boldsymbol\tau$, and
$\operatorname{curv}(u)=u_{\tau\tau}/g$ for the curvature of the level line of $u(\cdot,t)$. They satisfy
\begin{equation}
  \begin{gathered}
  \partial_\tau\mathbf n=\operatorname{curv}(u)\,\boldsymbol\tau,\\
  \partial_tg=\partial_nu_t,\qquad \partial_ng=u_{nn},\qquad \partial_\tau g=u_{n\tau}.
  \end{gathered}
  \label{eq:frame_identities}
\end{equation}
In space--time, $Du=(\nabla u,u_t)$ and $D^2u$ are the gradient and the Hessian of $u$, and $V=(\phi,1)$, so that
brightness constancy reads $Du\cdot V=\Dconv\phi u=0$. We write $a_n^\perp$ for the normal acceleration of the normal
flow $\phi^\perp=\phi_n\mathbf n$, the $a_n$ of~\eqref{eq:racc}, and keep $a_n$ for that of a general flow.

\paragraph{The aperture line.} Brightness constancy, $u_t+g\,\phi_n=0$, fixes the normal component
$\phi_n=-u_t/g$ and leaves the tangential component $\phi_\tau$ free. At a point $q$, the values of all the
brightness-constant flows therefore lie on one line parallel to $\boldsymbol\tau$ (\cref{fig:b_geometry}a). Three of
them matter here: the normal flow $\phi^\perp$ ($\phi_\tau=0$), which $\Rcurv$ uses; the flow $\phi^{\rm G}$ along
whose trajectories $\mathbf n$ keeps its direction, which Guichard~\cite{guichard1998morphological,guichard2000image,guichard2004contrast} uses to interpret
the apparent acceleration $\operatorname{accel}(u)$; and the true flow, which the trajectory model estimates from the
data.

\paragraph{Why the normal flow accelerates.} On a curved level line, $\mathbf n$ changes along the line, so the
trajectories of $\phi^\perp$ turn with it (\cref{fig:b_geometry}b). Even for a uniform translation at velocity
$\boldsymbol w$, whose trajectories are straight, the normal flow has the normal acceleration
$a_n^\perp=-\operatorname{curv}(u)\,(\boldsymbol w\cdot\boldsymbol\tau)^2$, which $\Rcurv$ penalises
(\cref{app:canonical_motions}). For this motion, $\phi^{\rm G}=\boldsymbol w$: it is the true flow, and its
trajectories are straight.

\paragraph{A parabola in the tangential speed.} The normal acceleration of a brightness-constant flow depends on
$\phi_\tau$ only through its value at the point, and quadratically (\cref{prop:accel_bc}): where
$\operatorname{curv}(u)\ne0$,
\[
  a_n=-\operatorname{accel}(u)-\operatorname{curv}(u)\,\big(\phi_\tau-\phi^{\rm G}_\tau\big)^2,\qquad
  \phi^{\rm G}_\tau=\frac{\partial_\tau\phi_n}{\operatorname{curv}(u)}.
\]
This is the parabola of Guichard's proof of his Lemma~2~\cite{guichard1998morphological}; Alvarez
\etal~\cite{alvarez1993axioms} obtain $\operatorname{accel}(u)$ by the same completion of the square. Each statement
below is a reading of one point of it (\cref{fig:b_parabola}):
\begin{itemize}
  \item at $\phi_\tau=0$, the normal flow, its value is $a_n^\perp$, so $\Rcurv$ is the trajectory regulariser with
  normal acceleration evaluated at the normal flow (\cref{thm:traj_n_racc});
  \item at the vertex, $\phi^{\rm G}$, its value is $-\operatorname{accel}(u)$;
  \item the smallest $|a_n|$ is $|\operatorname{accel}(u)|$ when the parabola does not cross zero and $0$ when it
  does, which is \cref{thm:traj_n_accel};
  \item for a uniform translation, the vertex is the true flow at height $0$, so $\operatorname{accel}(u)=0$, while
  $\Rcurv$ penalises the value at $\phi_\tau=0$.
\end{itemize}
The trajectory model does not pick a point of this parabola: it penalises the whole acceleration of a flow that the
data select, which for a uniform translation is the true flow, with zero cost (\cref{app:canonical_motions}).

\setcounter{savedfigure}{\value{figure}}
\setcounter{figure}{0}
\begingroup
\renewcommand{\thefigure}{B.\arabic{figure}}
\renewcommand{\theHfigure}{B.\arabic{figure}}
\begin{figure*}[t]
  \centering
  \includegraphics[width=\linewidth]{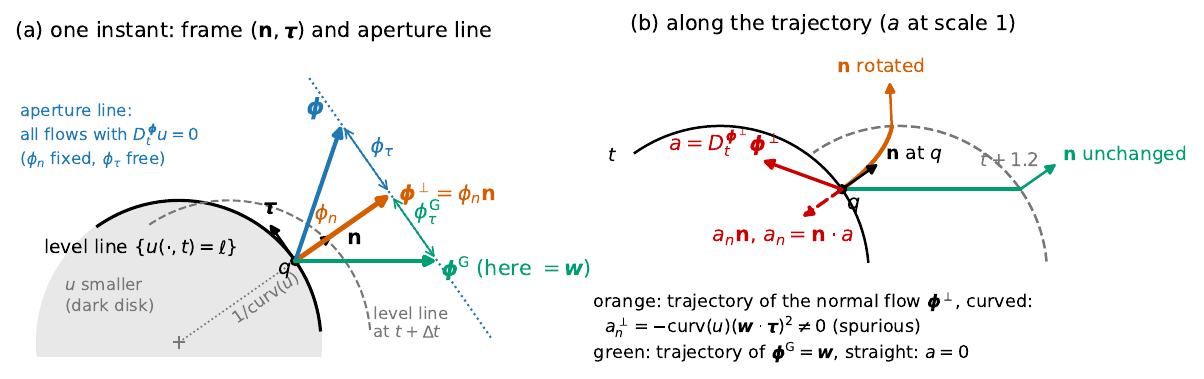}
  \caption{\textbf{Brightness-constant flows at a point of a translating edge} (schematic: a dark disk of radius $R=1$
  translating at $\boldsymbol w$, $|\boldsymbol w|=1$, so that $\operatorname{curv}(u)=1/R$; point $q$ at
  $35^\circ$). In Figs.~B.1--B.2, the flows $\phi$, $\phi^\perp$, $\phi^{\rm G}$ are drawn in bold
  ($\boldsymbol\phi$, $\boldsymbol\phi^\perp$, $\boldsymbol\phi^{\rm G}$) to set them apart from their components
  $\phi_n$, $\phi_\tau$, $\phi^{\rm G}_\tau$. (a) All the flows that satisfy brightness constancy share the normal component $\phi_n$; their values
  lie on the aperture line, and differ by the tangential speed $\phi_\tau$. (b) Trajectories from $q$ over $1.2$ time
  units: along the normal flow $\phi^\perp$, $\mathbf n$ rotates and the path bends, with
  $a_n^\perp=-\operatorname{curv}(u)(\boldsymbol w\cdot\boldsymbol\tau)^2\approx-0.33$ at $q$; along
  $\phi^{\rm G}=\boldsymbol w$, $\mathbf n$ keeps its direction and the path is straight.}
  \label{fig:b_geometry}
\end{figure*}
\begin{figure*}[t]
  \centering
  \includegraphics[width=\linewidth]{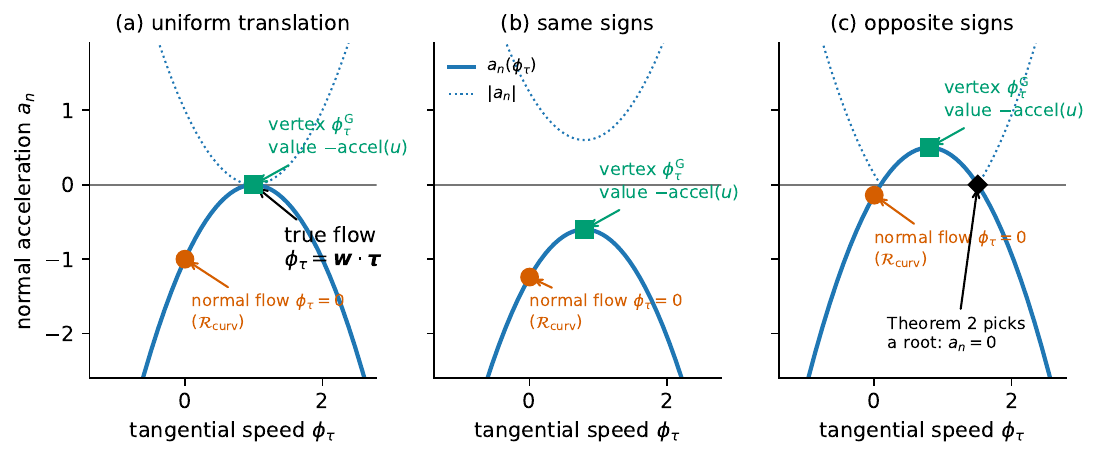}
  \caption{\textbf{The normal acceleration of brightness-constant flows is a parabola in the tangential speed}
  (\cref{prop:accel_bc}; schematic, $\operatorname{curv}(u)>0$). (a) Uniform translation: the vertex is the true
  flow, at height $\operatorname{accel}(u)=0$; the normal flow sits at
  $-\operatorname{curv}(u)(\boldsymbol w\cdot\boldsymbol\tau)^2$. (b) $\operatorname{accel}(u)$ and
  $\operatorname{curv}(u)$ of the same sign: the smallest $|a_n|$ is $|\operatorname{accel}(u)|$, at the vertex.
  (c) Opposite signs: the parabola crosses zero, and the smallest $|a_n|$ is $0$ (\cref{thm:traj_n_accel}).}
  \label{fig:b_parabola}
\end{figure*}
\endgroup
\setcounter{figure}{\value{savedfigure}}

\subsection{Continuous limit of the trajectory model}
\label{app:continuous_traj}

\Cref{sec:continuous} calls~\eqref{eq:joint} and~\eqref{eq:fb} consistent discretisations of~\eqref{eq:traj}. With a
time step $\Delta t$ and a pixel spacing $\Delta q$ (displacements in units of length, $\nabla$ a finite difference
divided by $\Delta q$), this means: along smooth trajectories, each discrete term divided by its order in $\Delta t$
converges to the integrand of the corresponding term of~\eqref{eq:traj}, and the sums become integrals,
$\sum_{t,q}\approx(\Delta q^2\Delta t)^{-1}\iint dq\,dt$. The coupling and smoothness terms are of order $\Delta t$ and
the acceleration term of order $\Delta t^2$ (expansions below), so the limit holds once the weights and the Charbonnier
parameters are rescaled term by term. The identity
\begin{equation}
  \begin{gathered}
  \rho_\delta(\Delta t\,r)=\Delta t\,\rho_{\delta/\Delta t}(r),\\
  \rho_\delta(r)=(\|r\|^2+\delta^2)^{1/2}-\delta,
  \end{gathered}
  \label{eq:rho_scaling}
\end{equation}
makes this explicit: a term of order $\Delta t^k$ converges when its $\delta$ scales as $\Delta t^k$ and its weight as
$\Delta q^2\Delta t^{1-k}$; in particular $\beta/\mu$ scales as $1/\Delta t$. The limit is formal (it assumes $u$ and
$\phi$ smooth); it serves to compare the integrands with those of the intrinsic priors, which do not depend on these
constants.

\paragraph{Expansions.} The forward displacement is the increment along the trajectory through $(q,t)$,
$\ff_t(q)=\xi(t+\Delta t)-\xi(t)=\Delta t\,\phi(q,t)+\mathcal O(\Delta t^2)$, and by uniqueness of the trajectories the
nested warp follows the same curve, $\xi(t+2\Delta t)=\xi(t+\Delta t)+\ff_{t+1}(\xi(t+\Delta t))$. Hence
\begin{equation}
  \begin{aligned}
  u_{t+1}(q+\ff_t(q))-u_t(q)&=\Delta t\,\Dconv\phi u+\mathcal O(\Delta t^2),\\
  \nabla\ff_t(q)&=\Delta t\,\nabla\phi+\mathcal O(\Delta t^2)+\mathcal O(\Delta t\,\Delta q),\\
  \ff_{t+1}(q+\ff_t(q))-\ff_t(q)&=\xi(t+2\Delta t)-2\xi(t+\Delta t)+\xi(t)\\
  &=\Delta t^2\,\xi''+\Delta t^3\,\xi'''+\mathcal O(\Delta t^4),
  \end{aligned}
\end{equation}
all at $(q,t)$, with $\xi''=\Dconv\phi\phi$. The nested warp is a forward second difference along the trajectory, with
relative error $\mathcal O(\Delta t)$. In the forward--backward model~\eqref{eq:fb}, $\fb_t(q)=\xi(t-\Delta t)-\xi(t)$,
so the acceleration term is a centred second difference, $\ff_t+\fb_t=\Delta t^2\,\xi''+\frac{\Delta
t^4}{12}\,\xi''''+\mathcal O(\Delta t^6)$, with relative error $\mathcal O(\Delta t^2)$. Since the forward difference at
$t$ is the centred one at $t+\Delta t$, the gain concerns only where the acceleration is evaluated, and both lead to the
same integral. The backward coupling gives $-\Delta t\,\Dconv\phi u$ ($\rho$ is even), and the consistency term vanishes
on exact trajectories: in the limit it only ties $\fb$ to the backward flow of $\ff$, so that both describe one
velocity field. Hence~\eqref{eq:fb} also leads to~\eqref{eq:traj}, up to constant factors on the weights.

\paragraph{What the limit does not see.} The expansions require $\Delta t\,\|\phi\|$ to be small with respect to the
spatial scale of $u$, not with respect to $\Delta q$, so the two limits are independent. $\Delta q$ enters only through
the interpolation of $u_{t+1}$ and $\ff_{t+1}$ at off-grid positions and through the finite differences of
$\nabla\ff_t$; for non-smooth functions, the limit of a discrete total variation depends on its
discretisation~\cite{chambolle2010introduction,condat2017discrete}. Conversely, the warps of~\eqref{eq:joint}
and~\eqref{eq:fb} compare values at the displaced positions whatever the displacement, which the continuous limit does
not capture: unlike the finite-difference curvature prior (\cref{app:curv}), they are not limited to displacements
smaller than an edge width.

\subsection{Acceleration of brightness-constant flows}
\label{app:canonical_flows}

In this section $\phi$ satisfies brightness constancy, $\Dconv\phi u=u_t+g\,\phi_n=0$, on an open set where $g>0$:
$\phi_n=-u_t/g$ is fixed by the video and $\phi_\tau$ is free. The following proposition expresses the acceleration of
$\phi$ through the derivatives of $u$ and the tangential speed; its proof is in \cref{app:proofs}.

\begin{proposition}[Acceleration under brightness constancy]
\label{prop:accel_bc}
Let $\phi$ be a smooth flow that satisfies brightness constancy on an open set where $g>0$, and $V=(\phi,1)$. Then
\begin{align}
  g\,a_n&=-D^2u(V,V),\label{eq:an_hessian}\\
  a_n&=a_n^\perp+2\phi_\tau\,\partial_\tau\phi_n-\operatorname{curv}(u)\,\phi_\tau^2,\label{eq:gen_an}\\
  a_\tau&=\Dconv\phi\phi_\tau+\frac{\phi_n}{g}\big(\partial_\tau u_t+\phi_nu_{n\tau}+\phi_\tau u_{\tau\tau}\big),
  \label{eq:gen_atau}
\end{align}
where the normal acceleration of the normal flow is
\begin{equation}
  \begin{aligned}
  a_n^\perp&=\mathbf n\cdot\Dconv{\phi^\perp}\phi^\perp=\Dconv{\phi^\perp}\phi_n\\
  &=-\frac{u_{tt}+2\phi_n\,\partial_nu_t+\phi_n^2u_{nn}}{g}=-\frac{D^2u(V^\perp,V^\perp)}{g},
  \end{aligned}
  \label{eq:an_perp}
\end{equation}
with $V^\perp=(\phi^\perp,1)$.
\end{proposition}

\Cref{eq:an_hessian} is the second derivative of brightness constancy along the trajectory~\cite{arnspang1988optic}. It
holds for every flow that satisfies brightness constancy, and for the normal flow it is the expression used in
\cref{sec:curv}. The normal acceleration depends on the tangential speed only through its value, whereas the tangential
acceleration~\eqref{eq:gen_atau} depends on how $\phi_\tau$ changes along the trajectory, which the image derivatives do
not determine.

\paragraph{A parabola in the tangential speed.} By~\eqref{eq:gen_an}, $a_n$ is at each point a quadratic function of
$\phi_\tau$, the only freedom that brightness constancy leaves. Where $\operatorname{curv}(u)\ne0$, completing the square
gives
\begin{equation}
  a_n=-\operatorname{accel}(u)-\operatorname{curv}(u)\,\big(\phi_\tau-\phi^{\rm G}_\tau\big)^2,\qquad
  \phi^{\rm G}_\tau=\frac{\partial_\tau\phi_n}{\operatorname{curv}(u)},
  \label{eq:parabola}
\end{equation}
where $-\operatorname{accel}(u)=a_n^\perp+(\partial_\tau\phi_n)^2/\operatorname{curv}(u)$ is the value at the vertex. This
is the parabola of Guichard's proof of his Lemma~2~\cite{guichard1998morphological}; Alvarez \etal obtain
$\operatorname{accel}(u)$ by the same completion of the square~\cite{alvarez1993axioms}. For the normal flow
($\phi_\tau=0$), the tangential acceleration is $a_\tau^\perp=-\phi_n\,\partial_\tau\phi_n$.

\paragraph{Galilean-invariant flow.} Along a brightness-constant flow, the normal rotates as
\begin{equation}
  \Dconv\phi\mathbf n=-\big(\partial_\tau\phi_n-\operatorname{curv}(u)\,\phi_\tau\big)\,\boldsymbol\tau
  \label{eq:frame_rotation}
\end{equation}
(\cref{app:proofs}). The Galilean-invariant flow is $\phi^{\rm G}=\phi_n\mathbf n+\phi^{\rm G}_\tau\boldsymbol\tau$,
Guichard's interpretation~\cite{guichard1998morphological,guichard2000image} of the
apparent acceleration $\operatorname{accel}(u)$ of Alvarez \etal~\cite{alvarez1993axioms}. By~\eqref{eq:an_hessian},
$\operatorname{accel}(u)=-a_n^{\rm G}=D^2u(V^{\rm G},V^{\rm G})/g$ with $V^{\rm G}=(\phi^{\rm G},1)$, the sign convention
of~\cite{guichard1998morphological}, and the tangential acceleration is $a_\tau^{\rm G}=\Dconv{\phi^{\rm G}}\phi^{\rm
G}_\tau$. On straight edges ($\operatorname{curv}(u)=0$), the parabola degenerates into a line and $\phi^{\rm G}_\tau$ is
not defined: the tangential velocity cannot be observed. For a uniform translation, $\phi^{\rm G}$ is the true flow and
$\operatorname{accel}(u)=0$ (\cref{app:canonical_motions}).

\subsection{Trajectory regulariser with normal acceleration}
\label{app:traj_normal}

The regulariser $\mathcal R_{{\rm traj},n}$ of \cref{sec:curv} is~\eqref{eq:traj} with the acceleration term replaced by
its normal component weighted by the contrast. Since $\langle\nabla u,\Dconv\phi\phi\rangle=g\,a_n$,
\begin{equation}
  \mathcal R_{{\rm traj},n}(u,\phi)=\iint\mu\,\rho(\Dconv\phi u)+\alpha\,\rho(\nabla\phi)+\beta\,\rho(g\,a_n)\,dq\,dt,
  \label{eq:traj_n}
\end{equation}
and for a flow that satisfies brightness constancy $g\,a_n=-D^2u(V,V)$ by~\eqref{eq:an_hessian}.

\paragraph{Hypotheses, and why $\rho=|\cdot|$.} $\mathcal R_{{\rm traj},n}$ penalises $\rho(g\,a_n)$ and $\Rcurv$
penalises $g\,\rho(a_n)$; they coincide for a positively homogeneous penalty. For the Charbonnier penalty,
\eqref{eq:rho_scaling} gives $\rho_\delta(g\,a_n)=g\,\rho_{\delta/g}(a_n)$: at the normal flow, $\mathcal R_{{\rm
traj},n}$ is the curvature prior with a contrast-dependent parameter $\delta/g$. The two theorems use $\rho=|\cdot|$ in
both. They hold on a bounded open set $U$ whose closure $\bar U$ lies where $u$ is smooth and $g>0$ (and, in
\cref{thm:traj_n_accel}, $\operatorname{curv}(u)\ne0$), the integrals of~\eqref{eq:racc} and~\eqref{eq:traj_n} being
taken over $U$: natural videos meet these conditions only away from flat regions and from the inflection points of the
level lines.

\begin{theorem}[Curvature prior as a trajectory regulariser]
Let $\rho=|\cdot|$, $\alpha=0$ and $\mu\ge0$. Then $\mathcal R_{{\rm traj},n}(u,\phi^\perp)=\beta\,\Rcurv(u)$.
\label{thm:traj_n_racc}
\end{theorem}

\begin{proof}
The normal flow satisfies brightness constancy, $u_t+g\,\phi_n=0$, so the first term of~\eqref{eq:traj_n} vanishes for
every $\mu$, and the second vanishes since $\alpha=0$. Its normal acceleration is $a_n^\perp$, so the third term is
$\beta\iint g\,|a_n^\perp|\,dq\,dt=\beta\,\Rcurv(u)$.
\end{proof}

The condition $\alpha=0$ is needed, since $\nabla\phi^\perp\ne0$ in general.

\paragraph{Why minimise over brightness-constant flows.} Without a constraint on the flow and with $\mu=0$, the
minimum of $\mathcal R_{{\rm traj},n}$ is trivial: $\phi=0$ gives $\mathcal R_{{\rm traj},n}(u,0)=0$ for every $u$.
\Cref{thm:traj_n_accel} therefore takes the infimum over the set $\mathcal F$ of smooth flows on $\bar U$ that satisfy
brightness constancy, on which the coupling term vanishes: it treats the coupling as a hard constraint, the formal
limit of a large weight $\mu$. This is the sense of the minimum over $\phi$ in \cref{sec:curv}. For every $\mu$, the
unconstrained infimum is at most the constrained one, and it does not decrease as $\mu$ grows. Guichard's discrete
counterpart (below) enforces brightness constancy in the same way.

\begin{theorem}[Minimising over the flow; cf.~{\cite[Lemma~2]{guichard1998morphological}}]
\label{thm:traj_n_accel}
Let $\rho=|\cdot|$ and $\alpha=0$, assume $\operatorname{curv}(u)\ne0$ on $\bar U$, and let $\mathcal F$ be the set of
smooth flows on $\bar U$ that satisfy brightness constancy. Then
\begin{equation}
  \begin{aligned}
  \inf_{\phi\in\mathcal F}\mathcal R_{{\rm traj},n}(u,\phi)
  &=\beta\iint_U g\,\big(\operatorname{sgn}(\operatorname{curv}(u))\,\operatorname{accel}(u)\big)^+\,dq\,dt\\
  &\le\beta\,\Rcurv(u),
  \end{aligned}
  \label{eq:traj_n_accel}
\end{equation}
where $r^+=\max(r,0)$. The integrand is $g\,|\operatorname{accel}(u)|$ where $\operatorname{accel}(u)$ and
$\operatorname{curv}(u)$ have the same sign, and zero elsewhere.
\end{theorem}

\begin{proof}
For $\phi\in\mathcal F$ the first term of~\eqref{eq:traj_n} vanishes and $\phi=\phi_n\mathbf n+\phi_\tau\boldsymbol\tau$
with $\phi_\tau$ an arbitrary smooth function. By~\eqref{eq:parabola}, $a_n$ depends on $\phi$ only through the value of
$\phi_\tau$. If $\operatorname{accel}(u)\operatorname{curv}(u)\ge0$, the two terms of~\eqref{eq:parabola} have the same
sign, so $|a_n|\ge|\operatorname{accel}(u)|$, with equality at the vertex. Otherwise the parabola crosses zero, at
$\phi_\tau=\phi^{\rm G}_\tau\pm(-\operatorname{accel}(u)/\operatorname{curv}(u))^{1/2}$. In both cases
$|a_n|\ge\big(\operatorname{sgn}(\operatorname{curv}(u))\operatorname{accel}(u)\big)^+$ at every point, with equality for
\begin{equation}
  \phi^*_\tau=\phi^{\rm G}_\tau+\Big(\big(-\operatorname{accel}(u)/\operatorname{curv}(u)\big)^+\Big)^{1/2},
\end{equation}
which is continuous on $\bar U$ but not smooth where $\operatorname{accel}(u)$ changes sign. Smooth approximations of
$\phi^*_\tau$ reach the bound in the limit (\cref{app:proofs}), which gives the equality. The inequality follows from
the choice $\phi_\tau=0$ and \cref{thm:traj_n_racc}.
\end{proof}

The inequality is strict in general. For a curved edge translating at velocity $\boldsymbol w$,
$\operatorname{accel}(u)=0$ (\cref{app:canonical_motions}), so the infimum is zero, whereas
$\Rcurv(u)=\iint g\,|\operatorname{curv}(u)|\,(\boldsymbol w\cdot\boldsymbol\tau)^2\,dq\,dt>0$.

\paragraph{Relation to Guichard's Lemma~2.} Lemma~2 of~\cite{guichard1998morphological} states that, where $\nabla
u\ne0$ and $\operatorname{curv}(u)\ne0$,
$g\,(\operatorname{sgn}(\operatorname{curv}(u))\operatorname{accel}(u))^+=\min_V|D^2u(V,V)|$ over the space--time
velocities $V=(\phi,1)$ that satisfy brightness constancy. By~\eqref{eq:an_hessian}, $|D^2u(V,V)|=g\,|a_n|$, so the
pointwise part of the proof above is his lemma, and his proof, written in the frame of the level line.
\Cref{thm:traj_n_accel} adds the reading of this density as the smallest acceleration term of $\mathcal R_{{\rm
traj},n}$, the passage from a pointwise minimum to an infimum over smooth flows, and the comparison with $\Rcurv$.

\paragraph{Discrete counterparts.} Guichard discretises $\operatorname{accel}(u)$ by matching grey levels at displaced
pixels rather than by finite differences. With a time step $\Delta\theta$,
$g\,(\operatorname{sgn}(\operatorname{curv}(u))\operatorname{accel}(u))^+$ is, up to $o(1)$, the minimum over a backward
and a forward velocity of the two brightness-constancy residuals with the previous and the next frame, plus
$\Delta\theta$ times the change of velocity projected on $\nabla u$, all divided by $\Delta\theta^2$ (Lemma~3 and
Proposition~4 of~\cite{guichard1998morphological}, eq.~(35)). This is an $\ell^1$, pointwise ($\alpha=0$) analogue of
the forward--backward $\mathcal R_{{\rm traj},n}$, in which the residuals, of order $\Delta\theta$, outweigh the
acceleration term, of order $\Delta\theta^2$: brightness constancy becomes a hard constraint as $\Delta\theta\to0$, as in
\cref{thm:traj_n_accel}. We implemented the discrete $\mathcal R_{{\rm traj},n}$ as~\eqref{eq:fb} with the acceleration
term $\rho\big(\nabla u_t\cdot(\ff_t+\fb_t)\big)$: with the same weights it lowers the PSNR by $0.04$, $0.13$ and
$0.15$\,dB at $K=2,4,8$ on the Adobe240 clips of \cref{app:fbablation}.

\subsection{Uniform translation}
\label{app:canonical_motions}

Let $u(q,t)=u_0(q-\boldsymbol wt)$ translate at a constant velocity $\boldsymbol w$. The true flow $\phi=\boldsymbol w$
satisfies brightness constancy, $u_t=-\boldsymbol w\cdot\nabla u$, and has zero acceleration. Its components are
$\phi_n=\boldsymbol w\cdot\mathbf n$ and $\phi_\tau=\boldsymbol w\cdot\boldsymbol\tau$, and
by~\eqref{eq:frame_identities} the normal speed varies along the level lines as $\partial_\tau\phi_n=\boldsymbol
w\cdot\partial_\tau\mathbf n=\operatorname{curv}(u)\,(\boldsymbol w\cdot\boldsymbol\tau)$. The three regularisers see
this motion differently.

\paragraph{Curvature prior.} Setting $a_n=0$ and $\phi_\tau=\boldsymbol w\cdot\boldsymbol\tau$ in~\eqref{eq:gen_an}
gives $0=a_n^\perp+2\operatorname{curv}(u)(\boldsymbol w\cdot\boldsymbol\tau)^2-\operatorname{curv}(u)(\boldsymbol
w\cdot\boldsymbol\tau)^2$, so that
\begin{equation}
  \begin{gathered}
  a_n^\perp=-\operatorname{curv}(u)\,(\boldsymbol w\cdot\boldsymbol\tau)^2,\\
  a_\tau^\perp=-\operatorname{curv}(u)\,(\boldsymbol w\cdot\mathbf n)(\boldsymbol w\cdot\boldsymbol\tau).
  \end{gathered}
\end{equation}
The normal flow has spurious accelerations on curved level lines, quadratic in the speed, and $\Rcurv$ penalises the
normal one.

\paragraph{Apparent acceleration.} $\phi^{\rm G}_\tau=\partial_\tau\phi_n/\operatorname{curv}(u)=\boldsymbol
w\cdot\boldsymbol\tau$: the Galilean-invariant flow is the true flow, and $\operatorname{accel}(u)=-a_n=0$.

\paragraph{Trajectory regulariser.} Along the true flow, $\nabla\boldsymbol w=0$, $\Dconv{\boldsymbol w}\boldsymbol
w=0$ and $\Dconv{\boldsymbol w}u=0$, so $\Rtraj(u,\boldsymbol w)=0$ and the true flow minimises $\Rtraj(u,\cdot)$. If
$\mu,\alpha>0$, it is the only minimiser unless the gradients of $u_0$ are all parallel: since $\rho(r)>0$ for $r\ne0$, a
flow with $\Rtraj(u,\phi)=0$ has $\nabla\phi=0$ and $\Dconv\phi\phi=0$, hence is a constant $c$, and $\Dconv\phi u=0$
then reads $(c-\boldsymbol w)\cdot\nabla u=0$ everywhere, so $c=\boldsymbol w$.

\paragraph{Galilean invariance.} The last two results are instances of one property. Under the change of frame
$q'=q-\boldsymbol wt$, with $u'(q',t)=u(q'+\boldsymbol wt,t)$ and $\phi'(q',t)=\phi(q'+\boldsymbol wt,t)-\boldsymbol w$,
the convective derivatives are unchanged, $\Dconv{\phi'}u'=\Dconv\phi u$ and $\Dconv{\phi'}\phi'=\Dconv\phi\phi$, and
$\nabla\phi'=\nabla\phi$: each term of $\Rtraj$ is Galilean invariant, as $\operatorname{accel}(u)$ is by
construction~\cite{alvarez1993axioms}. $\Rcurv$ is not, because the normal flow of the translated video is not the
translated normal flow.

\subsection{Further remarks}
\label{app:other_considerations}

\paragraph{The contrast weight.} By the coarea formula in each frame,
\begin{equation}
  \Rcurv(u)=\int_0^T\!\!\int_\R\int_{\{u(\cdot,t)=\ell\}}\rho(a_n^\perp)\,d\mathcal H^1\,d\ell\,dt:
\end{equation}
the curvature prior sums the penalties on the normal accelerations of all the level lines, which is the geometric
meaning of its name. The weight $g$ removes the regions that are flat in space and time, where $a_n^\perp$ is not defined, but not the
spurious penalty of a translating curved edge (\cref{app:canonical_motions}), which grows with the contrast. Where $u$
is flat in space but changes in time it does not help: near a spatial extremum with $u_t\ne0$, $\phi_n=-u_t/g$ is
unbounded, and $g\,|a_n^\perp|=|D^2u(V,V)|$ grows like $1/g^2$, which is not integrable in two dimensions. With $g$ regularised
as in \cref{app:curv}, flat regions come back through the second time difference $|u_{tt}|$, the source of the speed
limit.

\paragraph{Non-translational motions.} For rotations, scalings and other accelerated motions, the three regularisers
penalise the acceleration, and so bias the restored video towards less accelerated motion. For $\Rtraj$, the true flow
is moreover not the minimiser even for a fixed video. Every $\phi_{\rm true}+c\,\boldsymbol\tau$, with $c$ a scalar
field, satisfies brightness constancy, since $\boldsymbol\tau\cdot\nabla u=0$. For a rotation or a scaling,
$\nabla\phi_{\rm true}$ is constant, so for a compactly supported $c$ the first variation of $\iint\rho(\nabla\phi)$ in
the direction $c\,\boldsymbol\tau$ is the integral of a gradient and vanishes, whereas the acceleration term changes at
first order in general: a small tangential slide can lower $\Rtraj(u,\cdot)$ below its value at the true flow. Texture
limits this bias without removing it: $\nabla(c\,\boldsymbol\tau)$ contains $c\,\nabla\boldsymbol\tau$, which is large
where the direction of the level lines varies quickly, so the second-order cost of a slide is large in textured
regions.

\paragraph{Discretisation and the speed limit.} We use $\Rcurv$ rather than $\operatorname{accel}(u)$ as the intrinsic
baseline because its finite-difference implementation is simpler (\cref{app:curv}). Like any finite-difference
discretisation of $\operatorname{accel}(u)$, it fails when the displacement between frames exceeds the edge width.
Guichard observed this failure for $\operatorname{accel}(u)$ and replaced the finite differences by a matching of grey
levels at displaced pixels~\cite{guichard1998morphological} (\cref{app:traj_normal}), the principle that the warps
of~\eqref{eq:joint} and~\eqref{eq:fb} extend to dense, sub-pixel flows estimated jointly with the video.

\subsection{Proofs}
\label{app:proofs}

\begin{proof}[Proof of \cref{prop:accel_bc}]
Along a trajectory, $\frac{d}{dt}Du=D^2u\,V$ and $\frac{d}{dt}V=(\Dconv\phi\phi,0)$. Differentiating brightness constancy
$Du\cdot V=0$ therefore gives $D^2u(V,V)+\nabla u\cdot\Dconv\phi\phi=0$, which is~\eqref{eq:an_hessian}.

For~\eqref{eq:gen_an} and~\eqref{eq:gen_atau} we follow the frame $(\mathbf n,\boldsymbol\tau)$ along the trajectory.
Since $\mathbf n$ and $\boldsymbol\tau$ are unit vectors, $\Dconv\phi\mathbf n\perp\mathbf n$, $\Dconv\phi\boldsymbol\tau
\perp\boldsymbol\tau$, and $\mathbf n\cdot\Dconv\phi\boldsymbol\tau=-\boldsymbol\tau\cdot\Dconv\phi\mathbf n$.
Differentiating $\phi=\phi_n\mathbf n+\phi_\tau\boldsymbol\tau$ and projecting,
\begin{equation}
  \begin{aligned}
  a_n&=\Dconv\phi\phi_n-\phi_\tau\,\boldsymbol\tau\cdot\Dconv\phi\mathbf n,\\
  a_\tau&=\Dconv\phi\phi_\tau+\phi_n\,\boldsymbol\tau\cdot\Dconv\phi\mathbf n.
  \end{aligned}
  \label{eq:accel_frame}
\end{equation}
For the rotation of the frame, $\Dconv\phi\mathbf n=g^{-1}(\boldsymbol\tau\cdot\Dconv\phi\nabla u)\,\boldsymbol\tau$,
since $\mathbf n=\nabla u/g$ and $\Dconv\phi\mathbf n\perp\mathbf n$. The spatial gradient of brightness constancy is
$\Dconv\phi\nabla u+(\nabla\phi)^\top\nabla u=0$, with $\nabla\phi$ the Jacobian of the flow, so that
\begin{equation}
  \boldsymbol\tau\cdot\Dconv\phi\nabla u=-g\,\mathbf n\cdot\partial_\tau\phi
  =-g\big(\partial_\tau\phi_n-\operatorname{curv}(u)\,\phi_\tau\big),
\end{equation}
using $\mathbf n\cdot\partial_\tau\phi=\partial_\tau\phi_n-\phi\cdot\partial_\tau\mathbf n$
and~\eqref{eq:frame_identities}. This proves~\eqref{eq:frame_rotation}, and~\eqref{eq:accel_frame} becomes
\begin{equation}
  \begin{aligned}
  a_n&=\Dconv\phi\phi_n+\phi_\tau\big(\partial_\tau\phi_n-\operatorname{curv}(u)\,\phi_\tau\big),\\
  a_\tau&=\Dconv\phi\phi_\tau-\phi_n\big(\partial_\tau\phi_n-\operatorname{curv}(u)\,\phi_\tau\big).
  \end{aligned}
\end{equation}
Splitting $\Dconv\phi\phi_n=(\partial_t\phi_n+\phi_n\partial_n\phi_n)+\phi_\tau\partial_\tau\phi_n$, where the bracket is
$\Dconv{\phi^\perp}\phi_n$, gives~\eqref{eq:gen_an}. From $\phi_n=-u_t/g$ and~\eqref{eq:frame_identities},
\begin{equation}
  \begin{aligned}
  \partial_t\phi_n&=-(u_{tt}+\phi_n\,\partial_nu_t)/g,\\
  \partial_n\phi_n&=-(\partial_nu_t+\phi_nu_{nn})/g,\\
  \partial_\tau\phi_n&=-(\partial_\tau u_t+\phi_nu_{n\tau})/g.
  \end{aligned}
\end{equation}
The first two give the middle expression of $a_n^\perp$ in~\eqref{eq:an_perp}; the third, with
$\operatorname{curv}(u)=u_{\tau\tau}/g$, gives~\eqref{eq:gen_atau}. Finally, $\mathbf n\cdot\Dconv{\phi^\perp}\phi^\perp
=\Dconv{\phi^\perp}\phi_n$ because $\mathbf n\cdot\Dconv{\phi^\perp}\mathbf n=0$, and~\eqref{eq:an_hessian} applied to
$\phi^\perp$ gives the last expression in~\eqref{eq:an_perp}.
\end{proof}

\paragraph{The equality in \cref{thm:traj_n_accel}.} $\phi^{\rm G}_\tau$, $\operatorname{accel}(u)$ and
$\operatorname{curv}(u)$ are continuous on the compact set $\bar U$, where $\operatorname{curv}(u)\ne0$, so $\phi^*_\tau$
is continuous and bounded on $\bar U$. Let $\phi^k_\tau$ be smooth functions that converge to $\phi^*_\tau$ uniformly on
$\bar U$ (mollifications of a continuous extension), and $\phi^k=\phi_n\mathbf n+\phi^k_\tau\boldsymbol\tau\in\mathcal F$.
By~\eqref{eq:parabola}, $a_n$ is a polynomial in $\phi_\tau$ with coefficients bounded on $\bar U$, so the normal
accelerations $a_n^k$ of $\phi^k$ converge uniformly to that of $\phi^*$, whose modulus is
$(\operatorname{sgn}(\operatorname{curv}(u))\operatorname{accel}(u))^+$, and $\mathcal R_{{\rm traj},n}(u,\phi^k)=\beta
\iint_Ug\,|a_n^k|$ converges to the bound. The infimum is in general not attained by a smooth flow. The hypothesis that
$\operatorname{curv}(u)\ne0$ on $\bar U$ is needed: $\phi^{\rm G}_\tau$ is unbounded near the inflection points of the
level lines.

\section{Implementation details}
\label{app:impl}

\paragraph{Adobe240 test clips.} The test set comprises 14 clips grouped by motion:
\begin{center}
\small
\setlength{\tabcolsep}{4pt}
\renewcommand{\arraystretch}{1.15}
\begin{tabular}{@{}ll@{}}
\toprule
Motion & Clips \\
\midrule
Low &
\shortstack[l]{
  \texttt{IMG\_0042.mov}, \texttt{IMG\_0039.mov},\\
  \texttt{GOPR9638.mp4}, \texttt{GOPR9641.mp4}}
\\
Medium &
\shortstack[l]{
  \texttt{IMG\_0012.mov}, \texttt{IMG\_0157.m4v},\\
  \texttt{IMG\_0003.mov}, \texttt{IMG\_0024.mov}}
\\
High &
\shortstack[l]{
  \texttt{GOPR9654b.mp4}, \texttt{720p\_240fps\_6.mov},\\
  \texttt{IMG\_0016.mov}, \texttt{IMG\_0178.m4v}}
\\
Very high &
\shortstack[l]{\texttt{IMG\_0009.mov}, \texttt{IMG\_0002.mov}}
\\
\bottomrule
\end{tabular}
\end{center}

\paragraph{Temporal models.} The weights of~\eqref{eq:joint} and~\eqref{eq:fb} are $\mu=10^{-3}$,
$\alpha=2\cdot10^{-5}$, $\beta=\kappa=2\cdot10^{-4}$, with $\delta=10^{-3}$ for intensities in $[0,1]$ and $10^{-2}$
for displacements in pixels; both models add a proximity term $\frac{\zeta}{2}\|u-u_0\|^2$ to the initialisation $u_0$
($\zeta=5\cdot10^{-4}$). We run four alternations of 40 L-BFGS iterations (memory 10, strong Wolfe line search) on
$u$ and 40 on the flows. Warps are backward bicubic warps; points sent out of the frame are ignored in every term. The
initial flows are RAFT-large~\cite{teed2020raft} (20 iterations) between consecutive observations, or a coarse-to-fine
variational flow (non-linear brightness constancy and Charbonnier TV on five dyadic levels~\cite{brox2004high}). A
frame at fraction $a$ of the gap between observations $n$ and $n+1$ is initialised as the blend, with weights
$(1-a,a)$, of observation $n$ warped along $-aF_n$ and observation $n+1$ warped along $(1-a)F_n$, and the result is
projected onto $\{Pu=y\}$ in closed form ($P$ acts on time only).

\paragraph{Temporal solve of \ours.} On the low-resolution grid, the forward--backward model is applied as two proximal
iterations $u_{k+1}=\argmin_u E(u)+\frac{1}{2\gamma}\|u-u_k\|^2$ ($\gamma=2000$), where $E$ is the energy
of~\eqref{eq:tsr} with the forward--backward terms~\eqref{eq:fb} and the consistency term, starting from the flow
interpolation $u_0$; the flows of each iteration are initialised by RAFT on $u_k$ in both directions. It uses brightness constancy only and no occlusion mask (\cref{tab:zs}). The data-consistent
upsampling~\eqref{eq:up} uses $\gamma=200$ and conjugate gradients. SeedVR2-3B is used in its official one-step
setting (released text embeddings, no guidance) on all the frames of a window at once.

\paragraph{Zero-shot final step.} For \ours zero-shot in \cref{fig:car}, the output of the released SeedVR2 is
followed by one proximal iteration of the flow model at full resolution ($\gamma=3539$), minimised like the temporal
models above by alternating L-BFGS steps on the video and on the flows, with flows initialised by RAFT on the output,
which restores data consistency and temporal coherence.

\begin{table}[t]
  \centering
  \caption{Finetuning recipe of \ours.}
  \label{tab:recipe}
  \footnotesize
  \begin{tabular}{@{}p{0.22\linewidth}p{0.72\linewidth}@{}}
    \toprule
    data & GoPro~\cite{nah2017gopro} (22 training sequences, 240\,fps) and REDS~\cite{nah2019reds} (60 sequences,
    120\,fps), resized to $1280\times768$; the test clips are not used \\
    samples & windows of 24 frames, random $384\times384$ crops, horizontal flips and time reversal \\
    degradation & the 4-frame/$\times4$, 8-frame/$\times8$ or 4-frame/$\times8$ setting drawn uniformly at every iteration; $\sigma=10^{-3}$ \\
    graph & temporal solve (no gradient) $\to$ upsampling~\eqref{eq:up} $\to$ SeedVR2-3B with LoRA, one step, two
    samples \\
    trained & LoRA rank 16, scaling 16, on the query--key--value and output projections of the 64 attention layers
    ($7.86$M parameters) \\
    loss & \eqref{eq:loss}: $\lambda_{\rm p}=0.2$ (LPIPS-VGG on 6 frames), $\lambda_{\rm t}=0.5$, $w=4$ \\
    optimiser & AdamW~\cite{loshchilov2019adamw}, learning rate $10^{-4}$, weight decay $10^{-4}$, 200 warm-up
    iterations then cosine decay, gradient clipping at 1 \\
    schedule & one window per GPU, two H100 GPUs, 5400 iterations ($10.9$\,s per iteration, 16\,h) \\
    memory & bfloat16 transformer, gradient checkpointing of the transformer blocks and of the decoder, 47\,GB per GPU \\
    \bottomrule
  \end{tabular}
\end{table}

\paragraph{Finetuning.} \Cref{tab:recipe} lists the recipe. The gradient of the energy score~\eqref{eq:es} is computed
exactly in constant memory: the second sample is first computed without gradient, the first one is computed and
back-propagated with the second fixed, then the second is recomputed with the same random state and back-propagated
with the first fixed. At inference the adapters are merged into the weights, so that the finetuned network costs the
same as the released one.

\paragraph{Long and large videos.} Longer videos are processed by temporal windows of 80 frames overlapping by 16:
every stage is applied window by window and the overlapping frames are cross-faded with linear ramps before the next
stage, with the windows of the flow stages shifted by half a period with respect to those of SeedVR2. On a 552-frame
clip, hard cuts between independent windows cause PSNR drops of $2.4$--$8.1$\,dB at the cuts, which the overlaps
remove. At 4K, SeedVR2 runs on 20 overlapping tiles of $1024\times640$ pixels blended with linear ramps.

\section{Additional results of the temporal models}
\label{app:temporal}

\begin{table}[t]
  \centering
  \caption{\textbf{Subsampling} (one frame in $K$ observed), same clips as \cref{tab:temporal}: PSNR and LPIPS.}
  \label{tab:sub}
  \small
  \setlength{\tabcolsep}{3.5pt}
  \resizebox{\linewidth}{!}{%
  \begin{tabular}{@{}lcccccc@{}}
    \toprule
     & \multicolumn{2}{c}{$K=2$} & \multicolumn{2}{c}{$K=4$} & \multicolumn{2}{c}{$K=8$} \\
    \cmidrule(lr){2-3}\cmidrule(lr){4-5}\cmidrule(lr){6-7}
    method & PSNR & LPIPS & PSNR & LPIPS & PSNR & LPIPS \\
    \midrule
    linear in time & 34.01 & .031 & 28.25 & .057 & 23.99 & .090 \\
    TV3 & 32.41 & .049 & 27.53 & .098 & 24.02 & .142 \\
    curvature & 34.80 & .031 & 29.27 & .059 & 24.61 & .096 \\
    flow interpolation & 39.87 & .009 & 35.86 & \textbf{.017} & 31.37 & \textbf{.031} \\
    fwd flow model & 39.46 & .011 & 35.47 & .020 & 31.20 & .038 \\
    ours, variational flow & 38.57 & .011 & 33.40 & .029 & 28.39 & .068 \\
    ours & \textbf{40.11} & \textbf{.008} & \textbf{36.04} & \textbf{.017} & \textbf{31.49} & .037 \\
    \bottomrule
  \end{tabular}}
\end{table}

\begin{table}[t]
  \centering
  \caption{\textbf{Motion classes}, averaging: mean PSNR over the four clips of low, medium and high motion each and the
  two clips of very high motion (\cref{app:impl}).}
  \label{tab:classes}
  \small
  \setlength{\tabcolsep}{3.5pt}
  \resizebox{\linewidth}{!}{%
  \begin{tabular}{@{}lcccccccc@{}}
    \toprule
     & \multicolumn{2}{c}{low} & \multicolumn{2}{c}{medium} & \multicolumn{2}{c}{high} & \multicolumn{2}{c}{very high} \\
    \cmidrule(lr){2-3}\cmidrule(lr){4-5}\cmidrule(lr){6-7}\cmidrule(lr){8-9}
    method & $K=4$ & $K=8$ & $K=4$ & $K=8$ & $K=4$ & $K=8$ & $K=4$ & $K=8$ \\
    \midrule
    linear in time & 35.61 & 29.74 & 28.62 & 24.76 & 25.86 & 22.77 & 21.41 & 18.99 \\
    curvature & 39.30 & 32.41 & 31.32 & 26.56 & 27.22 & 23.65 & 22.22 & 19.49 \\
    fwd flow model & 40.09 & 34.31 & 35.49 & 30.30 & 29.99 & 25.73 & 27.93 & 22.39 \\
    ours, variational flow & 40.47 & 34.04 & 35.08 & 29.99 & 29.94 & 25.27 & 25.92 & 20.38 \\
    ours & \textbf{40.56} & \textbf{34.57} & \textbf{35.84} & \textbf{30.77} & \textbf{30.41} & \textbf{26.10} & \textbf{29.35} & \textbf{23.30} \\
    \bottomrule
  \end{tabular}}
\end{table}

\paragraph{Subsampling and motion classes.} Without motion blur (\cref{tab:sub}), the flow interpolation of the
observations is already within $0.3$\,dB of the best result and has the best LPIPS at $K=8$; the forward flow model
stays slightly below it, while the forward--backward model improves on it at every factor. For temporal averaging, the gains of the explicit
flows over the curvature prior are largest for medium and very high motion (\cref{tab:classes}); with a classical
variational flow they shrink most for very high motion, whose large displacements of small structures are lost at the
coarse levels.%

\subsection{Variants of the forward--backward model}
\label{app:fbablation}

\begin{figure*}[t]
  \centering
  \includegraphics[width=\linewidth]{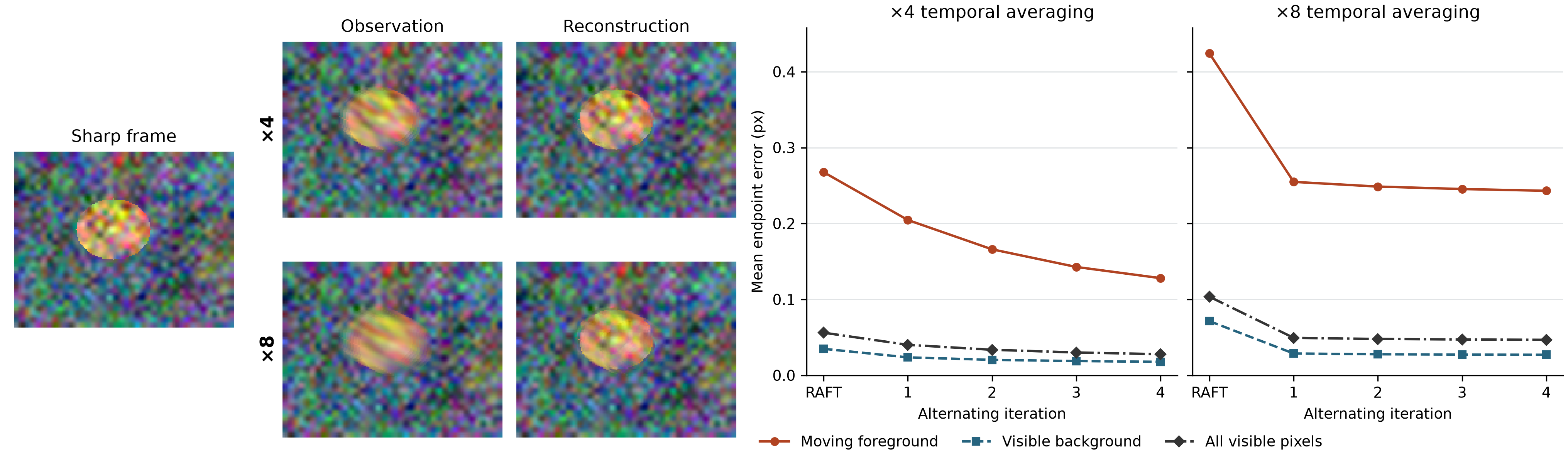}
  \caption{\textbf{Flow refinement on a translating foreground.} Left, a sharp frame, the corresponding
  observations at $K=4$ and $K=8$, and the frames reconstructed at the same instant. The curves show mean forward and
  backward EPE pooled over the 23 adjacent frame pairs, separately for all valid pixels, the moving foreground and the
  visible background. Iteration zero is the RAFT initialisation.}
  \label{fig:synthetic_flow_epe}
\end{figure*}

\begin{table}[t]
  \centering
  \caption{\textbf{Variants of the forward--backward model}, averaging, same clips as \cref{tab:temporal}: PSNR,
  LPIPS and mean time per clip. Masks exclude the pixels that fail the forward--backward check of the flows (computed
  on the current flows, or once on the initial video).}
  \label{tab:fbablation}
  \small
  \setlength{\tabcolsep}{3pt}
  \resizebox{\linewidth}{!}{%
  \begin{tabular}{@{}lccccc@{}}
    \toprule
     & \multicolumn{2}{c}{$K=4$} & \multicolumn{2}{c}{$K=8$} & time \\
    \cmidrule(lr){2-3}\cmidrule(lr){4-5}
    variant & PSNR & LPIPS & PSNR & LPIPS & (s) \\
    \midrule
    fwd flow model~\eqref{eq:joint} & 34.15 & .045 & 29.01 & .126 & 13 \\
    \quad 66+66 iterations (time of ours) & 34.23 & -- & 29.21 & -- & 26 \\
    fwd-bwd, no consistency ($\kappa=0$) & 34.69 & \textbf{.039} & 29.31 & .120 & 24 \\
    \quad 24+24 iterations (time of fwd flow) & 34.21 & -- & 28.76 & -- & 15 \\
    \quad + masks & 34.59 & .041 & 29.22 & .123 & 23 \\
    fwd-bwd + consistency (ours) & \textbf{34.71} & \textbf{.039} & \textbf{29.45} & \textbf{.115} & 24 \\
    \quad + masks & 34.63 & .040 & 29.38 & .119 & 26 \\
    \quad + masks from the initial video & 34.32 & .044 & 29.12 & .126 & 28 \\
    \quad + masks + gradient constancy & 33.92 & .051 & 28.58 & .163 & 47 \\
    \quad gradient-projected acceleration & 34.58 & .040 & 29.30 & .119 & 17 \\
    \midrule
    fwd-bwd + V1 accel. & 34.89 & .038 & 29.85 & .104 & 92 \\
    \bottomrule
  \end{tabular}}
\end{table}

\Cref{tab:fbablation} isolates the terms of the forward--backward model. The backward flows and the centred
acceleration bring most of the gain; the consistency term adds $0.08$\,dB on average and $0.14$\,dB at $K=8$, and
improves 20 of the 28 pairs of clip and setting. Occlusion masks remove few pixels (about $4\%$) and lower the PSNR
slightly; masks computed once on the initial interpolation hit the moving objects, whose blurred copies fail the
check. A gradient constancy term~\cite{brox2004high} in the coupling costs $0.8$\,dB and doubles the time. Projecting
the centred acceleration on the spatial gradient, $\rho\big(\nabla u_t\cdot(\ff_t+\fb_t)\big)$ (the discrete
$\mathcal R_{{\rm traj},n}$ of \cref{app:traj_normal}), with the same weights lowers the PSNR by $0.04$, $0.13$ and
$0.15$\,dB at $K=2,4,8$, on 11 to 12 of the 14 clips at each factor. The gain of
the model is not a matter of time: the forward flow model given the time of ours gains only $0.1$--$0.2$\,dB, and the
forward--backward model without consistency, stopped at the time of the forward flow model, matches it at $K=4$ and is
$0.25$\,dB below at $K=8$; the forward--backward model converges more slowly to a better optimum. Replacing RAFT with GMA~\cite{jiang2021gma} as the initial flow changes the forward flow model by $-0.02$\,dB on average ($K=4$), so using a more expensive flow-prediction model does not pay off here.
Adding the V1 acceleration~\eqref{eq:v1wanR} to the video update (\cref{app:v1})
improves PSNR and LPIPS on this temporal problem, but increases the time at $K=4$ from $24$ to
$92$\,s. The same variant is worse in the full pipeline (\cref{tab:v1ablation}): the finetuned
PSNR changes only marginally, while FVMD rises from $81$, $111$ and $80$ to $139$, $195$ and $138$.
\nocite{palomares2014rotation}

\subsection{Synthetic flow validation}
\label{app:synthetic_flow}

We render 24 frames of size $160\times128$ with a textured elliptical foreground translating two pixels to the
right and one pixel down per frame over a static textured background. The ground-truth forward flow is this
displacement on the foreground and zero on the background. The backward flow is defined on the next frame with
the opposite displacement. We score foreground correspondences and background pixels visible in both frames.

\begin{figure}[t]
  \centering
  \includegraphics[width=\linewidth]{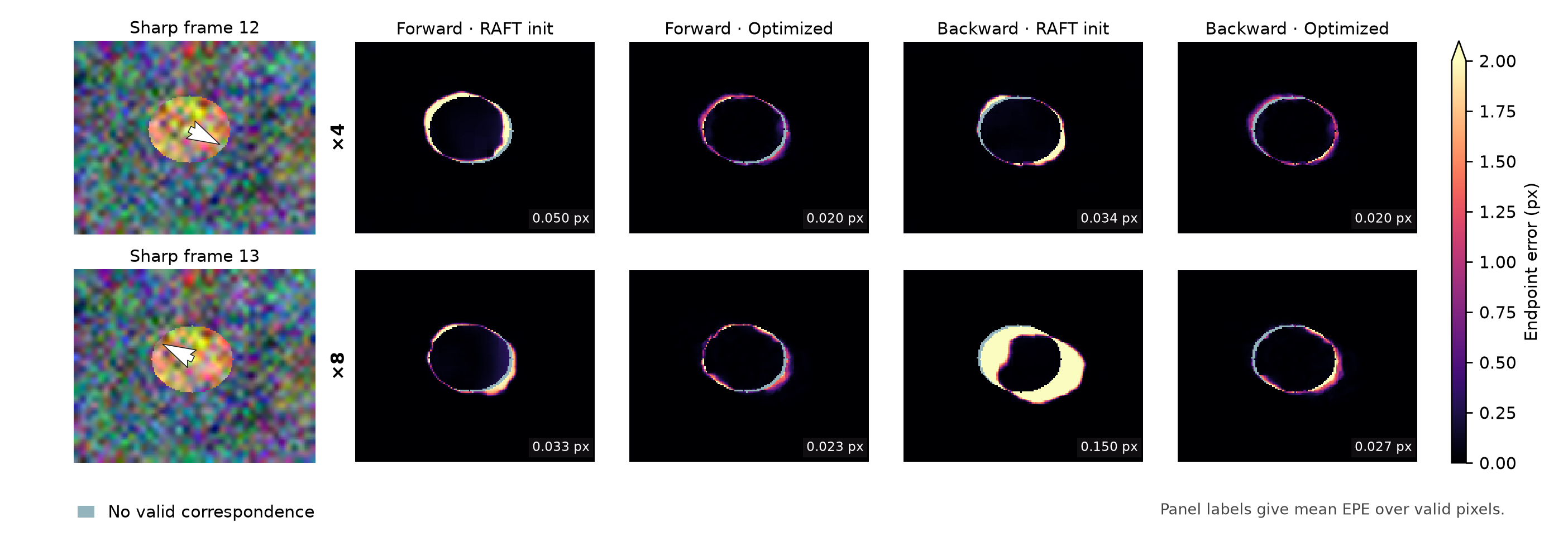}
  \caption{\textbf{Spatial distribution of flow errors.} Initial and final forward and backward EPE for
  sharp frames 12 and 13 (zero-based), at $K=4$ and $K=8$. Arrows show the ground-truth foreground displacements
  at $10\times$ scale. Blue-grey marks pixels without a valid correspondence. All maps share a colour scale
  capped at two pixels, and panel labels give mean EPE over valid pixels.}
  \label{fig:synthetic_flow_maps}
\end{figure}

We average groups of $K=4$ or $K=8$ frames without noise and solve~\eqref{eq:fb} with the settings of
\cref{app:impl}. We measure endpoint error (EPE) against the analytical flow at the RAFT initialisation and
after each of four alternating updates. At $K=4$, the budget is 40 L-BFGS iterations for each video and flow block;
at $K=8$, we use 320 iterations per block and set $\alpha=4\cdot10^{-5}$ and $\kappa=5\cdot10^{-5}$.
In \cref{fig:synthetic_flow_epe}, the mean EPE over valid pixels and both directions falls from $0.056$ to
$0.028$ pixels at $K=4$ and from $0.104$ to $0.047$ pixels at $K=8$. On the moving foreground it falls from
$0.268$ to $0.128$ pixels and from $0.424$ to $0.243$ pixels, respectively.
The reconstructed frames in \cref{fig:synthetic_flow_epe} follow the same trend. In this setting, where a textured object moves over a textured background, the model recovers the foreground
texture and outline at both $K=4$ and $K=8$. Some smoothing remains at $K=8$, particularly along the foreground
boundary, where the residual flow error is concentrated (\cref{fig:synthetic_flow_maps}).
For the pair displayed in \cref{fig:synthetic_flow_maps}, optimisation reduces the mean forward EPE
from $0.033$ to $0.023$ pixels at $K=8$, and the backward EPE from $0.150$ to $0.027$ pixels.

\section{Additional results of \ours}
\label{app:ablations}

\subsection{Why the temporal problem is solved first}
\label{app:order}
We solve the temporal problem on the low-resolution grid for three reasons. First, the measurement carries no
information above the low-resolution Nyquist frequency. On the high-resolution grid, \eqref{eq:joint}
and~\eqref{eq:fb} would have $s^2$ times more unknowns in the video and in the flows, but the same constraints, so only the proximity term would determine the
additional frequencies. Second, on the low-resolution grid, displacements in pixels are $s$ times smaller and fine
textures are absent. Warping-based energies are easiest to minimise in this regime, as at the coarse level of a
coarse-to-fine scheme. Third, the learned spatial stage comes last and is fine-tuned on the actual output of
(\cref{sec:finetune}), so it corrects part of the residual errors. In \cref{tab:ablation}, it improves linear
interpolation by $2.1$--$2.6$\,dB and our solution by $1.8$--$2.3$\,dB. The gap between the two shrinks from
$0.8$--$2.1$\,dB on $x_{\rm init}$ to $0.6$--$1.5$\,dB on the final output. Conversely, placing a variational step
after the network reintroduces the artefacts of the variational solution (a final L-BFGS step raises the FVMD
\cref{tab:loss}).

\subsection{Temporal solver variants and zero-shot SeedVR2.}

\begin{table*}[t]
  \centering
  \caption{\textbf{Temporal solver variants and zero-shot SeedVR2} (same clips as \cref{tab:main}). Top: the
  data-consistent upsampling $x_{\rm init}$ of each solver variant. Bottom: the released SeedVR2 applied to
  $x_{\rm init}$.}
  \label{tab:zs}
  \resizebox{\linewidth}{!}{\begin{tabular}{@{}lcccccccccccc@{}}
\toprule
LR solve & \multicolumn{4}{c}{4-frame/$\times4$} & \multicolumn{4}{c}{8-frame/$\times8$} & \multicolumn{4}{c}{4-frame/$\times8$} \\
\cmidrule(lr){2-5}\cmidrule(lr){6-9}\cmidrule(lr){10-13}
 & PSNR$\uparrow$ & SSIM$\uparrow$ & LPIPS$\downarrow$ & FVMD$\downarrow$ & PSNR$\uparrow$ & SSIM$\uparrow$ & LPIPS$\downarrow$ & FVMD$\downarrow$ & PSNR$\uparrow$ & SSIM$\uparrow$ & LPIPS$\downarrow$ & FVMD$\downarrow$ \\
\midrule
\multicolumn{13}{@{}l}{\emph{LR solve (bicubic upsampling and projection)}} \\
fwd flow model & 27.37 & .826 & .281 & 57 & 23.09 & .696 & .461 & 141 & 23.77 & \textbf{.706} & .440 & 75 \\
fwd-bwd, brightness + gradient, occlusion mask & 27.34 & .826 & .283 & 56 & 23.02 & .696 & .463 & \textbf{137} & 23.75 & .705 & .442 & 75 \\
fwd-bwd, brightness + gradient & 27.35 & .826 & .283 & 56 & 23.01 & .696 & .463 & 138 & 23.75 & .705 & .442 & 75 \\
fwd-bwd, brightness (ours) & \textbf{27.56} & \textbf{.829} & \textbf{.279} & \textbf{54} & \textbf{23.20} & \textbf{.697} & \textbf{.460} & 139 & \textbf{23.81} & \textbf{.706} & \textbf{.439} & \textbf{74} \\
linear interpolation & 25.51 & .806 & .301 & 243 & 21.96 & .689 & .472 & 675 & 23.02 & .701 & .447 & 192 \\
\midrule
\multicolumn{13}{@{}l}{\emph{released SeedVR2 on the LR solve}} \\
fwd flow model & 25.40 & \textbf{.795} & .275 & 111 & 22.65 & .694 & \textbf{.359} & 171 & 23.49 & .714 & \textbf{.328} & 119 \\
fwd-bwd, brightness + gradient, occlusion mask & 25.36 & \textbf{.795} & \textbf{.274} & \textbf{109} & 22.62 & \textbf{.698} & .362 & 170 & 23.46 & .715 & .330 & 120 \\
fwd-bwd, brightness + gradient & 25.36 & \textbf{.795} & \textbf{.274} & \textbf{109} & 22.62 & \textbf{.698} & .362 & 172 & 23.46 & .715 & .330 & 121 \\
fwd-bwd, brightness (ours) & \textbf{25.45} & .794 & .278 & 111 & \textbf{22.81} & .696 & .360 & \textbf{163} & \textbf{23.55} & \textbf{.716} & \textbf{.328} & \textbf{117} \\
linear interpolation & 23.78 & .768 & .300 & 351 & 21.56 & .684 & .369 & 897 & 22.70 & .708 & .341 & 276 \\
\bottomrule
\end{tabular}
}
\end{table*}

\Cref{tab:zs} compares the variants of the temporal solver, alone and followed by the released SeedVR2.
The forward--backward model with brightness constancy only is the best variant in all three settings.
The released SeedVR2 lowers PSNR for every variant but improves LPIPS, mostly in the 8-frame/$\times8$ and
4-frame/$\times8$ settings.

\subsection{Training loss and final refinement step}
\begin{table*}[t]
  \centering
\caption{\textbf{Training loss and final refinement step.} Basic loss: \eqref{eq:loss} with $w=0$, plus the
  Charbonnier distance of the network output. Energy score: $w=1$. $4\times$: $w=4$, without the Charbonnier term.
  L-BFGS: the final step of \cref{app:impl}. Learned: 8 unrolled gradient steps on the same energy, with fixed RAFT
  flows and learned step sizes trained jointly with the LoRA. HF: high-frequency energy relative to the ground
  truth.}
  \label{tab:loss}
  \small
  \setlength{\tabcolsep}{4pt}
  \begin{tabular}{@{}ll*{5}{c}@{\hspace{10pt}}*{5}{c}c@{}}
    \toprule
     & & \multicolumn{5}{c}{the 4-frame/$\times4$ setting} & \multicolumn{5}{c}{the 8-frame/$\times8$ setting} & time \\
    \cmidrule(lr){3-7}\cmidrule(lr){8-12}
    training loss & final step & PSNR & SSIM & LPIPS & FVMD & HF & PSNR & SSIM & LPIPS & FVMD & HF & (s) \\
    \midrule
    basic & L-BFGS & \textbf{31.53} & \textbf{.916} & .179 & 104 & .72 & 25.94 & \textbf{.801} & .280 & 247 & .35 & 152 \\
    basic & learned & 31.08 & .909 & \textbf{.153} & 53 & .80 & \textbf{25.98} & .797 & \textbf{.250} & 98 & .38 & 54 \\
    energy score & L-BFGS & 31.39 & .915 & .179 & 97 & .75 & 25.71 & .796 & .278 & 231 & .39 & 152 \\
    energy score & learned & 30.85 & .906 & .154 & \textbf{52} & .84 & 25.67 & .791 & .253 & \textbf{94} & .45 & 54 \\
    $4\times$ energy score & L-BFGS & 30.88 & .910 & .181 & 98 & .79 & 25.23 & .790 & .282 & 226 & .47 & 152 \\
    $4\times$ energy score & learned & 30.22 & .900 & .160 & 53 & \textbf{.90} & 25.14 & .782 & .262 & 97 & \textbf{.55} & 54 \\
    $4\times$ energy score & none & 29.41 & .892 & .168 & 82 & .89 & 24.97 & .778 & .264 & 117 & .50 & 42 \\
    \bottomrule
  \end{tabular}
\end{table*}

\Cref{tab:loss} ablates the loss and the final step. The energy score trades PSNR for sharpness at fixed LPIPS and
improves sample variability (\cref{app:energy}). Both final steps start from the network output. The L-BFGS step is
the proximal iteration of the flow model at full resolution (\cref{app:impl}). The learned step replaces it with 8
gradient steps on the video, keeping fixed the RAFT flows of the network output. It uses separate learned step sizes
for the data term and for the other terms, trained jointly with the LoRA. Without a final step, the network runs
$3.6$ times faster than with the L-BFGS step, its LPIPS lies between those of the two final steps, and its output is
almost as sharp as the ground truth on 4-frame/$\times4$. The L-BFGS step adds $1.5$\,dB on 4-frame/$\times4$ but only
$0.3$\,dB on 8-frame/$\times8$. The learned step is nine times faster than the L-BFGS step and mostly enforces the data
term: its step sizes on the data grow to nearly twice their initial value. The two steps act in opposite directions on
the motion. Relative to the network alone, the L-BFGS step raises the FVMD (from $82$ to $97$--$104$ on
4-frame/$\times4$, from $117$ to $226$--$247$ on 8-frame/$\times8$), whereas the learned step lowers it (to $52$--$53$
and $94$--$98$). We therefore use no final step (\cref{sec:finetune}). This speeds up the algorithm and preserves the
temporal consistency of the network output. %

\subsection{Sample diversity and calibration}\label{app:energy}

\begin{figure}[t]
  \centering
  \includegraphics[width=\linewidth]{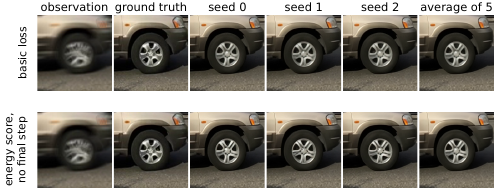}\\[4pt]
  \includegraphics[width=\linewidth]{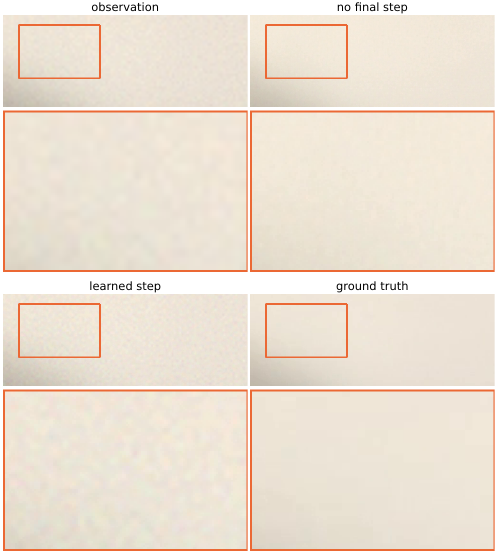}
  \caption{\textbf{Samples and measurement noise}, the 4-frame/$\times4$ setting. Top, a rotating wheel: the
  observation, three samples of the network and their average. The phase of the rotation inside the exposure is not determined by the measurement: the regression loss always draws the same spokes, the energy score draws different ones, and their average blurs them. Bottom, a flat wall with measurement noise $\sigma=10^{-2}$, ten times the training level. The learned step, whose step sizes on the data were tuned for $\sigma=10^{-3}$, brings the observation noise back.}
  \label{fig:seeds}
\end{figure}

After regression finetuning, five seeds of SeedVR2 return almost the same video for a given measurement. The standard
deviation across seeds is $6.3\cdot10^{-3}$ (4-frame/$\times4$) and $7.7\cdot10^{-3}$ (8-frame/$\times8$), and averaging
five samples gains only $0.17$ and $0.09$\,dB. With the energy score, the spread is $2.5$ and $3.2$ times larger. It
concentrates where the measurement is ambiguous: rotating wheels, foliage and the edges of moving objects
(\cref{fig:seeds}, top). The samples are also better calibrated: their continuous ranked probability score (CRPS) is
lower on all twelve clip--setting pairs ($14.4$ against $16.2\cdot10^{-3}$ on 4-frame/$\times4$, $24.3$ against
$26.5\cdot10^{-3}$ on 8-frame/$\times8$). A single sample is sharper than the regression output and $0.6$--$0.7$\,dB
less accurate. The average of five samples matches the average of five regression samples on 4-frame/$\times4$
($30.17$ against $30.18$\,dB) and is within $0.14$\,dB on 8-frame/$\times8$ ($25.64$ against $25.78$\,dB). It also
has a better LPIPS than a single regression output ($0.175$ against $0.196$ on 4-frame/$\times4$).

\subsection{Measurement noise}
\label{app:noise}
The networks are trained with $\sigma=10^{-3}$ and remain robust to ten times more noise at test time. Evaluated at
$\sigma=10^{-2}$, the model without a final step loses $0.5$\,dB on 4-frame/$\times4$ and only $0.03$\,dB on
8-frame/$\times8$. It also has the best LPIPS of all the variants in \cref{tab:loss}, in both settings. The learned
step behaves differently. Its step sizes on the data term were tuned for $\sigma=10^{-3}$, so it fits the noisy
measurement too closely, reintroduces the noise (\cref{fig:seeds}, bottom) and loses its perceptual advantage.

\subsection{Spatial prior}
DLoRAL~\cite{sun2025dloral} is a one-step video super-resolution model built on an image diffusion model. Off the
shelf, it is $1.1$\,dB below its input on 4-frame/$\times4$. We finetune it in the same way as SeedVR2, on
$512\times512$ crops (its native size). Relative to its input, it then gains $0.4$\,dB on 4-frame/$\times4$ but loses
$0.4$ and $0.2$\,dB on 8-frame/$\times8$ and 4-frame/$\times8$. Its temporal warping error is $7$ to $20$ times that of
SeedVR2, from $1.49$ against $0.22\cdot10^{-3}$ on 4-frame/$\times4$ to a factor of $20$ on 4-frame/$\times8$.

\subsection{V1 acceleration as a temporal prior}
\label{app:v1}

H\'enaff \etal~\cite{henaff2019perceptual} show that natural videos have smaller trajectory
curvature in perceptual space than in pixel space. Rahimi and Tekalp~\cite{rahimi2025improving} penalise
the acceleration of V1 embeddings for video restoration. We test the same regulariser \(R(v)\) in two
ways: as the sole temporal prior, optimised in the frozen Wan2.1 VAE latent~\cite{wan2025}, and added to
the pixel-space forward--backward model~\eqref{eq:fb}. These variants are not reported in
\cref{tab:temporal,tab:ablation}.

\paragraph{Wan-latent optimisation.}
\label{app:v1wan}
Since direct optimization of $R(v)$ over pixels tends to produce visible artifacts, the unknown is instead taken to be the latent $z$ of the frozen Wan encoder and decoder $E$ and $D$.
The decoded video at the measurement
resolution is
\begin{equation}
  v(z)=\mathrm{crop}\big((D(z)+1)/2\big)\in[0,1].
  \label{eq:v1wanv}
\end{equation}
The autoencoder requires $4n+1$ frames: we repeat the last frame before encoding and crop after decoding to retain
$T=24$ frames in training and $T=80$ at test. We solve
\begin{equation}
  \hat z=\argmin_z\ \tfrac12\big\|A_t\big(v(z)\big)-y\big\|^2+\lambda\,R\big(v(z)\big),
  \ \ \lambda=4.9\cdot10^{4},
  \label{eq:v1wan}
\end{equation}
where $A_t$ averages consecutive frames (4 on 4-frame/$\times4$ and 4-frame/$\times8$, 8 on 8-frame/$\times8$). The frozen V1 embedding $\phi$ of
H\'enaff \etal~\cite{henaff2019perceptual} applies retinal divisive normalisation and a steerable pyramid to each
frame. For frames indexed from $0$ to $T-1$, its acceleration penalty is
\begin{equation}
  R(v)=\frac{1}{T-2}\sum_{t=2}^{T-1}\big\|\phi(v_t)-2\phi(v_{t-1})+\phi(v_{t-2})\big\|^2.
  \label{eq:v1wanR}
\end{equation}
It favours small curvature and nearly uniform spacing in the embedding. We initialise $z$ with $E$ applied to the
RAFT motion-compensated interpolation of \cref{app:impl}, then take 50 Adam steps at learning rate
$3\cdot10^{-2}$. Spatial upsampling follows the temporal solve.

\paragraph{Forward--backward model with V1 acceleration.}
\label{app:v1fb}
We also add the V1 acceleration~\eqref{eq:v1wanR} to the forward--backward model~\eqref{eq:fb}, directly on the pixel
video at the measurement resolution. This tests the penalty alongside the flow constraints, without the Wan VAE.
The temporal energy becomes
\begin{equation}
  \hat v=\argmin_v\ \tfrac12\big\|A_t(v)-y\big\|^2+\mathcal{R}_{\mathrm{fb}}(v)+\lambda\,R(v),
  \ \  \lambda=10,
  \label{eq:v1fb}
\end{equation}
where $A_t$ is the temporal averaging operator of~\eqref{eq:v1wan} and $\mathcal{R}_{\mathrm{fb}}$ contains the
brightness-constancy, flow-smoothness, centred acceleration and cycle-consistency terms of~\eqref{eq:fb}, without
an occlusion mask. The V1 penalty enters only the video update. Each of two proximal
steps ($\gamma=2000$) re-estimates the forward and backward RAFT flows, then runs four alternations of 40 L-BFGS
iterations on the video and 40 on the two flows. Spatial upsampling follows the Wan-latent case.

\paragraph{Temporal super-resolution.}
On the 14 Adobe240 clips of \cref{tab:temporal} ($640\times360$, open shutter), the Wan-latent solve reaches
$34.30$\,dB (LPIPS $.030$) at $K=2$, $30.93$\,dB ($.073$, $350$\,s) at $K=4$ and $26.59$\,dB ($.175$) at $K=8$,
against $40.35$ / $.013$, $34.71$ / $.039$ / $24$\,s and $29.45$ / $.115$ for the forward--backward model.
Adding V1 to the forward--backward model (\cref{tab:fbablation}) raises PSNR slightly at $K=4$ and $K=8$ but
increases the time at $K=4$ from $24$ to $92$\,s.

\paragraph{Spatio-temporal pipeline.}
Each solve replaces the forward--backward model in both training and testing. We follow \cref{tab:recipe}, with
four GPUs and one 24-frame window per GPU instead of two windows per iteration, for 5400 iterations at the same
learning rate $10^{-4}$. Testing uses the 14 clips of \cref{tab:main}, 80 frames at $1280\times768$ with
$\sigma=10^{-3}$, and the network alone. The low-resolution output is upsampled with the data-consistent
step~\eqref{eq:up} ($\gamma=200$) and used to condition SeedVR2-3B.

\begin{table*}[t]
  \centering
  \caption{\textbf{V1 acceleration in the spatio-temporal pipeline}, same clips and protocol as
  \cref{tab:ablation}. The two V1 solves are not reported in that table. LR: PSNR of the upsampled,
  data-consistent temporal solution; the remaining metrics evaluate the finetuned output.}
  \label{tab:v1ablation}
  \small
  \setlength{\tabcolsep}{3pt}
  \resizebox{\linewidth}{!}{%
  \begin{tabular}{@{}lcccccccccccc@{}}
    \toprule
    LR solve & \multicolumn{4}{c}{4-frame/$\times4$} & \multicolumn{4}{c}{8-frame/$\times8$} & \multicolumn{4}{c}{4-frame/$\times8$} \\
    \cmidrule(lr){2-5}\cmidrule(lr){6-9}\cmidrule(lr){10-13}
     & LR$\uparrow$ & PSNR$\uparrow$ & LPIPS$\downarrow$ & FVMD$\downarrow$ & LR$\uparrow$ & PSNR$\uparrow$ & LPIPS$\downarrow$ & FVMD$\downarrow$ & LR$\uparrow$ & PSNR$\uparrow$ & LPIPS$\downarrow$ & FVMD$\downarrow$ \\
    \midrule
    fwd-bwd model (ours) & \textbf{27.56} & \textbf{29.39} & \textbf{.174} & \textbf{81} & \textbf{23.20} & 24.99 & \textbf{.266} & \textbf{111} & \textbf{23.81} & \textbf{26.14} & \textbf{.242} & \textbf{80} \\
    Wan-latent V1 accel. & 26.72 & 27.95 & .196 & 154 & 22.27 & 23.31 & .322 & 271 & 23.19 & 24.71 & .282 & 207 \\
    fwd-bwd model + V1 accel. & \textbf{27.56} & 29.35 & \textbf{.174} & 139 & \textbf{23.20} & \textbf{25.02} & .267 & 195 & \textbf{23.81} & 26.13 & .244 & 138 \\
    \bottomrule
  \end{tabular}}
\end{table*}

On 4-frame/$\times4$, 8-frame/$\times8$ and 4-frame/$\times8$, the Wan-latent upsampled solve is
$0.84$, $0.93$ and $0.62$\,dB below the forward--backward model, and the finetuned output $1.44$, $1.68$ and
$1.43$\,dB below (\cref{tab:v1ablation}): finetuning widens the gap. Adding V1 to the forward--backward model
leaves the upsampled PSNR unchanged to two decimal places and changes the finetuned output by $-0.04$, $+0.03$
and $-0.01$\,dB, while FVMD increases from $81$, $111$ and $80$ to $139$, $195$ and $138$. This supports using
the forward--backward solve without V1, as in \cref{tab:ablation}.

\subsection{Baselines}
\label{app:baselines}
Every method receives the same measurements, with the same noise, and is evaluated on the same 80 frames.

\paragraph{LVTINO.} We run the video consistency model of LVTINO~\cite{spagnoletti2025lvtino}, Wan2.1-1.3B~\cite{wan2025}
distilled by CausVid~\cite{yin2025causvid}, with its likelihood steps and its schedules, but without its image prior.
For the 4-frame/$\times4$ setting it starts from the measurement and alternates five denoising steps with a proximal step on a quadratic
data term and a temporal total variation; for the 8-frame/$\times8$ setting it starts from VIDUE and uses three steps with a 3D total
variation, as in its code. The 4-frame/$\times8$ setting, which it does not cover, uses the configuration of the 8-frame/$\times8$ setting, the one for a
spatial factor of 8. Wan's autoencoder takes $4k+1$ frames: the last frame is repeated and the output cut back.
\emph{LVTINO + our flow step} replaces each likelihood step by the proximal operator of the forward flow
model~\eqref{eq:joint}, with RAFT flows estimated on the current estimate, and reports the video after the last step.

\paragraph{AVIS.} AVIS~\cite{kwon2026avis} restores a video with Self Forcing~\cite{huang2025selfforcing}, an
autoregressive distillation of Wan2.1-1.3B: it encodes a measurement-consistent estimate (the bilinearly upsampled
measurement refined by conjugate gradient), re-noises it to an intermediate time, and denoises blocks of three latent
frames in two steps, each followed by a proximal data-consistency step on the decoded block. We use the released code
and weights with three changes. Its operator, a sliding temporal average that keeps every frame, is replaced by ours,
and the upsampled measurement is repeated over the frames of each exposure. The data-consistency step is applied to
every block, as in the paper (the released variant, AVIS Flash, applies it to the first block only); an exposure that
spans two blocks enters the data term of the later one, with the frames of the earlier block fixed. Its attention
window and cache, set for $480\times832$, are enlarged so that the whole $1280\times768$ video stays in context.
AVIS Flash is as accurate in our settings %
and four times faster ($27$ against $106$\,s): the
measurement-consistent initialisation, re-noised to a small time, already fixes the result.

\paragraph{VIDUE.} The released VIDUE model~\cite{shang2023vidue}, trained on GoPro for a temporal factor of 8,
receives four consecutive observations and returns the eight frames of the interval of the second one. Averaging $K<8$
frames is averaging 8 frames at $8/K$ times the frame rate, so for $K=2,4$ we average its outputs in groups of $8/K$.
Its code mirrors the observations at the ends of the video, which reverses the order of the frames in the last two
intervals ($3$--$4$\,dB lost on them); we compute these two intervals with VIDUE on the time-reversed video instead,
in which, since the video ends with an exposure, each observation is again the average of the first $m$ frames of its
interval. In VIDUE + SeedVR2 (\cref{tab:main}) and in the VIDUE row of
\cref{tab:ablation}, VIDUE replaces the temporal solve on the low-resolution grid; the upsampling is unchanged.

\paragraph{DAVSR.}
\label{app:davsr}
DAVSR~\cite{cao2022davsr} is released for the average of 5 frames followed by a MATLAB-style bicubic $\times4$
downsampling. Averaging 4 frames at a frame rate $r$ is the same exposure as averaging 5 frames at the rate $5r/4$, so
the measurement of the 4-frame/$\times4$ setting is a valid input for the released model at its native factor: we run it with factor 5
and resample its 5 output frames per exposure to the 4 frames of the 4-frame/$\times4$ setting with Super SloMo~\cite{jiang2018superslomo},
and we align the pixel-centre convention of its downsampling with that of our operator. Without these two adaptations, its
output is misaligned in time and space. Its spatial factor is fixed to 4, so the 8-frame/$\times8$ and 4-frame/$\times8$ settings are outside its scope. We
also compare in its own setting, the average of 5 frames with bicubic $\times4$, for which \ours is not trained.
On the 14 clips, DAVSR reaches $27.78$\,dB (SSIM $0.894$, LPIPS $0.214$) in its own setting, and $28.16$\,dB
(SSIM $0.896$, LPIPS $0.211$) on the 4-frame/$\times4$ setting with the adaptations above; \ours, finetuned on the 4-frame/$\times4$, 8-frame/$\times8$ and 4-frame/$\times8$ settings, reaches
$28.95$\,dB (SSIM $0.884$, LPIPS $0.180$) in the setting of DAVSR, $1.2$\,dB above it, and $29.39$\,dB (SSIM $0.890$,
LPIPS $0.174$) on the 4-frame/$\times4$ setting.

\paragraph{OSDEnhancer.} We run the released one-step model~\cite{wei2026osdenhancer} on the same noisy averaged
observations at the prescribed spatial and temporal factors. We use 17-frame output chunks with a one-frame overlap.
We place the native samples at the exposure centres, linearly resample to the 80 target frames with endpoint
replication, and correct the spatial sampling grid by one pixel at $\times4$ and three pixels at $\times8$.
The authors use Adobe240 in training with temporal interval sampling. Overlap with the 14 test clips is unknown.

\section{Qualitative results}
\label{app:qual}

\begin{figure*}[t]
  \centering
  \includegraphics[width=\linewidth]{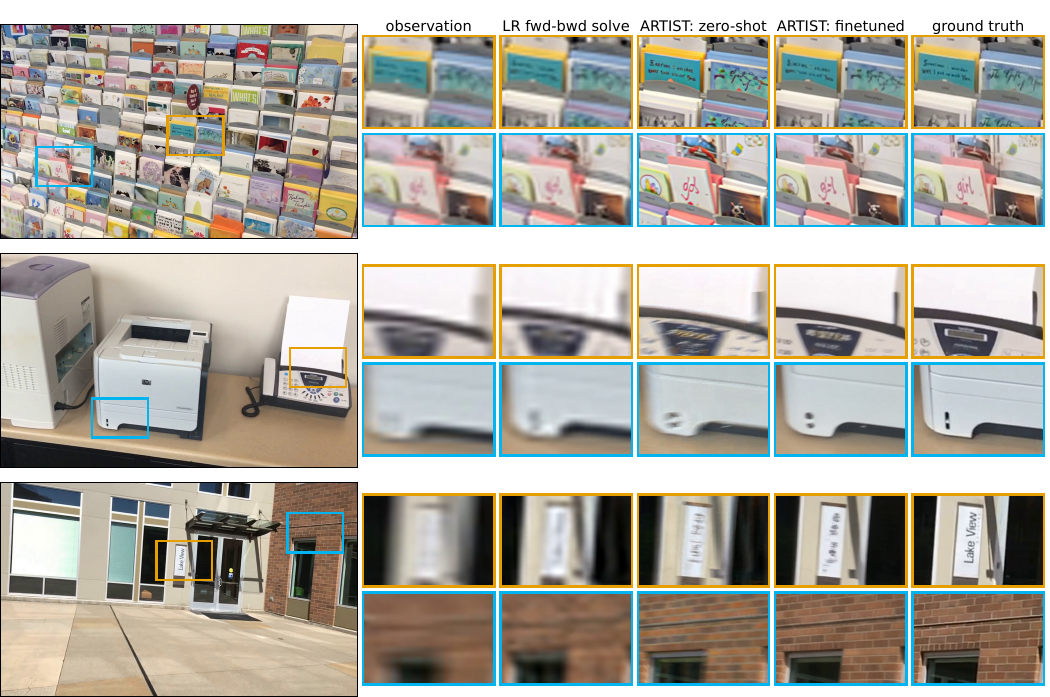}
  \caption{\textbf{Adobe240 test clips}, one output frame per setting (top to bottom: 4-frame/$\times4$, 8-frame/$\times8$, 4-frame/$\times8$), with two magnified
  regions: the observation (bicubic), the LR fwd-bwd solve (bicubic and data-consistent), \ours zero-shot (the released
  SeedVR2 on it), \ours finetuned and the ground truth.}
  \label{fig:qual_adobe}
\end{figure*}

\begin{figure*}[p]
  \centering
  \includegraphics[height=0.92\textheight]{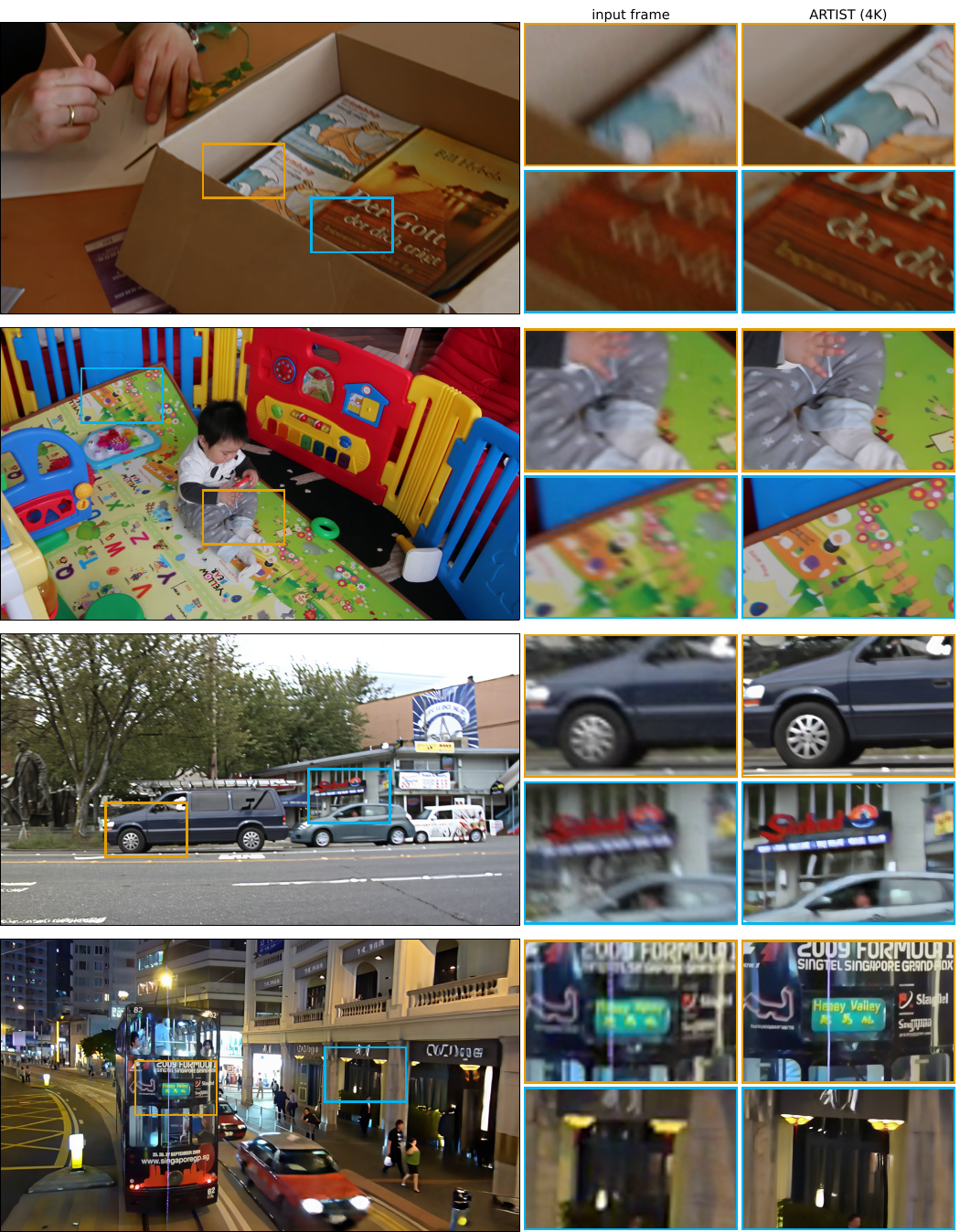}
  \caption{\textbf{Real videos}, the 4-frame/$\times8$ setting ($480\times270\to3840\times2160$, four times the frame rate): an output frame of
  \ours and, for two magnified regions, the input frame, upsampled bicubically for visualisation, and the output. The first three videos
  are from the deblurring dataset of Su \etal~\cite{su2017deep}, the last from VideoLQ~\cite{chan2022videolq}.}
  \label{fig:qual_real}
\end{figure*}

\Cref{fig:qual_adobe} shows frames of the Adobe240 test clips for the three settings, and
\cref{fig:qual_real} real videos. \ours zero-shot is sharp but invents letters and patterns; the
finetuned \ours invents less and stays closer to the ground truth, but at $\times8$ it still renders text too small to
be resolved as letter-like strokes (the fax display and the sign). On real videos
the result is sharper than the input frame, whose motion blur we model; \cref{app:shutter} compares the
open shutter of the 4-frame/$\times8$ setting with the exposure estimated for each video.

\section{Exposure of real videos}
\label{app:shutter}

\paragraph{Estimate.} Under a constant velocity $v$ (pixels per frame period), an exposure $\alpha$ blurs every point along a segment $\alpha v$, while consecutive frames are displaced by $v$. Korcak and Matas~\cite{korcak2024shutter} estimate $\alpha$ as the length ratio of the two vectors; we follow their procedure with two changes: \\
\emph{(i)} The blur is the per-pixel kernel of the network of Carbajal~\etal~\cite{carbajal2023blind}, applied to the frame linearised by the power
$2.2$. %
We approximate this kernel by a 2D Gaussian kernel, whose covariance matrix has eigenvalues $\lambda_1 \geq \lambda_2 \geq 0$. We interpret the principal axis (with variance $\lambda_1$ and eigenvector $e_1$) as the motion blur + isotropic blur, and the minor axis (with variance $\lambda_2$) as isotropic blur only (such as defocus and diffraction). Thus the measured variance of the motion blur is $\lambda:=\lambda_1-\lambda_2$.
For a uniform motion blur kernel with length $\ell$, the variance is $\ell^2/12$, so we estimate $\ell = \sqrt{12\lambda}$ and the estimated motion blur vector is $b:=\ell e_1$. \\
\emph{(ii)} The displacement $d=\frac12(f_{t\to t+1}-f_{t\to t-1})$, is centred on the frame and computed using both forward and backward flows with RAFT~\cite{teed2020raft}.\\

The rest of the blur estimation procedure follows like in \cite{korcak2024shutter}:
A pixel is valid if $|b|>1$, $|d|>1$, $|b|\le|d|$ and the two directions differ by at most $5^\circ$.
In every frame, the $D\times D$ patch with the most valid pixels gives the ratio $|\bar b|/|\bar d|$ of the norms of the means of $b$ and $d$ over its valid pixels, with $D=30$ for a width of $1280$ pixels, scaled with the width; the raw estimate $\hat r$ is the median of the ratios over the frames (the $19$ interior frames of the first $21$ frames of the processed segment).

\paragraph{Calibration.} \citet{korcak2024shutter} validate the ratio for exposures up to $0.36$. We observe two of the Adobe240 test clips ($240$ frames per second) at $30$ frames per second with exposures $2/8$, $4/8$ and $8/8$ (\cref{tab:shutter_calib}). At $1280\times720$ the ratio is accurate for short exposures but underestimates long ones ($0.76$--$0.85$ for the open shutter); we map $\hat r$ to $\hat\alpha$ by the piecewise-linear interpolation through $(0,\,0)$, $(0.255,\,1/4)$, $(0.415,\,1/2)$ and $(0.805,\,1)$ (the last three are the averages of the two clips), constant above. At $480\times270$, the clip with a displacement of $5.3$ pixels per frame gives the same ratios, but the one with $2.6$ pixels per frame does not: blurs of one or two pixels are not resolved. We therefore estimate on the input frames, and
only for videos whose median displacement there is at least $5$ pixels per frame.

\begin{table}[t]
  \centering
  \caption{\textbf{Calibration of the exposure estimate}: raw ratio $\hat r$ on two Adobe240 test clips observed with
  a known exposure $\alpha$ (median displacement between frames in pixels).}
  \label{tab:shutter_calib}
  \small
  \begin{tabular}{@{}llcccc@{}}
\toprule
 & & displacement & \multicolumn{3}{c}{ratio $\hat r$ for $\alpha=$} \\
\cmidrule(l){4-6}
 & resolution & (px/frame) & $2/8$ & $4/8$ & $8/8$ \\
\midrule
clip 1 & $1280\times720$ & 14.2 & 0.26 & 0.42 & 0.85 \\
 & $480\times270$ & 5.3 & 0.24 & 0.43 & 0.81 \\
\addlinespace
clip 2 & $1280\times720$ & 6.8 & 0.25 & 0.41 & 0.76 \\
 & $480\times270$ & 2.6 & 0.62 & 0.76 & 0.86 \\
\midrule
\multicolumn{3}{@{}l}{calibration} & $0.255$ & $0.415$ & $0.805$ \\
\bottomrule
\end{tabular}

\end{table}

\begin{figure*}[t]
  \centering
  \includegraphics[width=\linewidth]{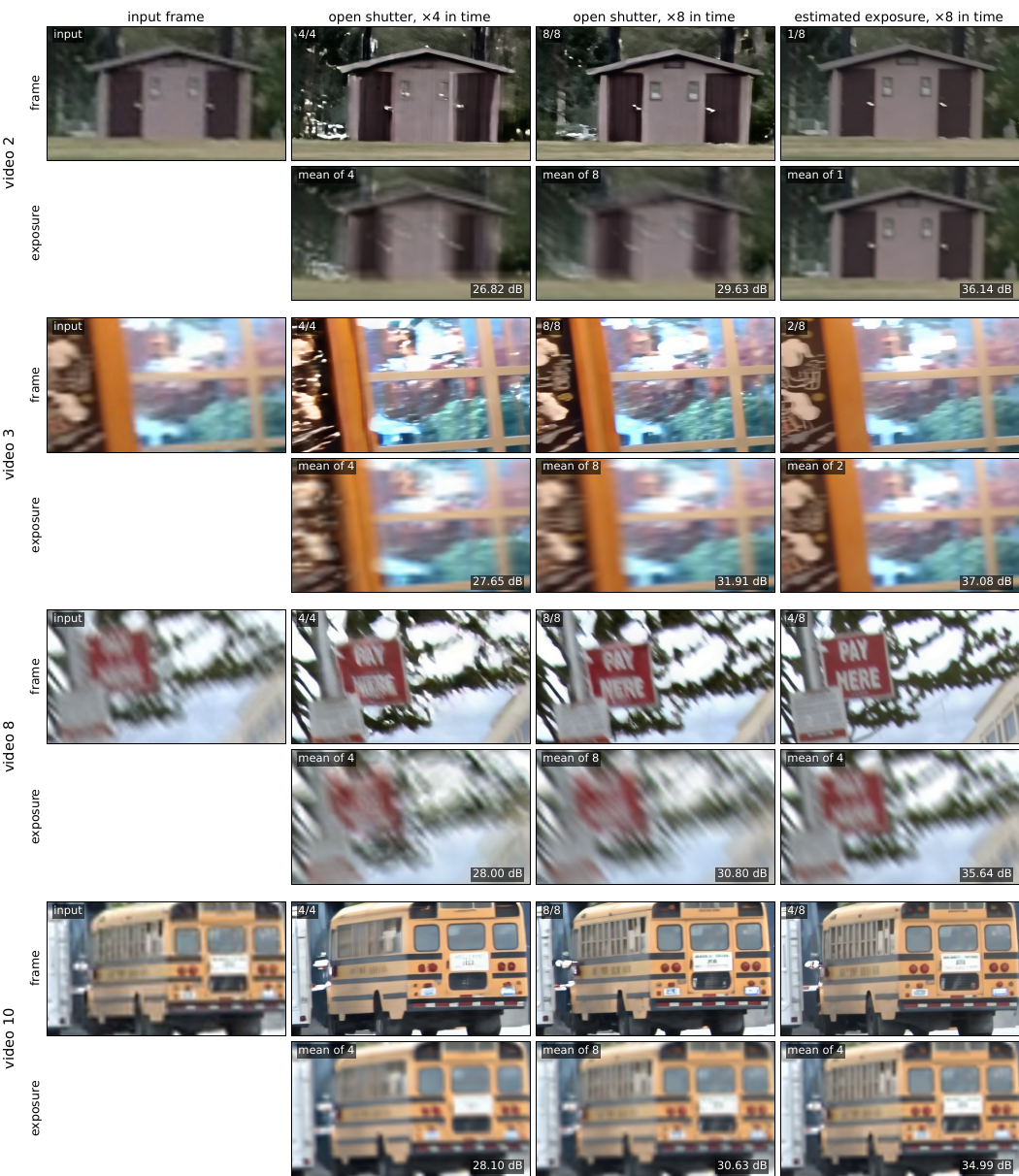}
  \caption{\textbf{Exposure of real videos} (numbered as in \cref{tab:shutter_real}): the same input restored with the
  open shutter at four and eight frames per exposure (the 4-frame/$\times8$ and 8-frame/$\times8$ settings) and with the estimated exposure $m/8$. For
  each video, top: the first output frame of an exposure, with the input frame (bicubic); bottom: the mean of the
  output over the $m$ frames of the exposure, downsampled to the input resolution (shown bicubic), which the model
  predicts to be the input frame, with the PSNR of the whole video against the input frames (as in
  \cref{tab:shutter_real}). A too long exposure stretches the short blur of
  the camera over the frame period: its means are smeared or doubled, with a lower PSNR, and its frames show
  doubled letters (video 8) and windows (video 10), streaks (video 3) or ghosts (video 2), which the estimated exposure
  avoids. Four of the 19 videos of \cref{tab:shutter_real}.}
  \label{fig:shutter}
\end{figure*}

\paragraph{Checking an exposure without ground truth.} On a real video the sharp frames are unknown, so we cannot
measure whether an exposure gives a better restoration. We can measure whether it explains what the camera recorded:
for a model $m/n$, we average our 4K output over the $m$ first frames of every batch of $n$ frames, as the model says
the camera did, downsample the result to the size of the input ($480\times270$; bicubic, antialiased, on the pixel
grid of the input) and compute its PSNR against the input frames on the first $11$ observations. A wrong exposure
fails this test: to explain a short blur, a too long exposure must slow the motion down inside the exposure and catch
up at its ends, and its averaged frames come out smeared or doubled (\cref{fig:shutter}). The test is useful only if
being closer to the input also means being closer to the truth. We check this on a clip with known exposures: a test
clip observed at $1280\times720$ with the true exposures $1/2$ and $1$, restored from its $480\times270$ version with
the models $2/4$ and $4/4$ on its first $21$ observations. In both cases the right model wins on both counts. For the
true exposure $1/2$, the model $2/4$ is closer than the open shutter to the input frames ($36.45$ against
$28.96$\,dB) and to the ground truth at the output frame rate ($32.26$ against $18.28$\,dB); for the open shutter,
the model $4/4$ wins both ($37.30$ against $31.31$\,dB, and $31.45$ against $21.62$\,dB). The gap is larger against
the ground truth, because the wrong model also places the output frames at the wrong instants.

\begin{table}[!t]
  \centering
  \caption{\textbf{Exposure of real videos} with a displacement of at least $5$ pixels per frame, sorted by estimated
  exposure: median displacement (pixels per frame, at the resolution of the input frames), raw ratio $\hat r$,
  calibrated exposure $\hat\alpha$ and its rounding to quarters and eighths, and the PSNR between the input frames
  and the output of \ours averaged over the exposures of its model and downsampled to the input resolution, for the open shutter at four and eight frames per exposure
  (the 4-frame/$\times8$ and 8-frame/$\times8$ settings) and the estimated exposures ($=$: the open shutter). $^\dagger$\,VideoLQ, the others from Su
  \etal~\cite{su2017deep}.}
  \label{tab:shutter_real}
  \setlength{\tabcolsep}{2.5pt}
  \resizebox{\linewidth}{!}{\begin{tabular}{@{}rccccc|cccc@{}}
\toprule
 & displ. & & & \multicolumn{2}{c|}{exposure} & \multicolumn{4}{c}{PSNR to the input frame (dB)} \\
\cmidrule(lr){5-6}\cmidrule(l){7-10}
video & (px) & $\hat r$ & $\hat\alpha$ & $/4$ & $/8$ & $4/4$ & $8/8$ & est.\ $/4$ & est.\ $/8$ \\
\midrule
1$^\dagger$ & 10 & 0.16 & 0.16 & 1/4 & 1/8 & 25.70 & 28.97 & 35.75 & \textbf{36.06} \\
2 & 30 & 0.17 & 0.16 & 1/4 & 1/8 & 26.82 & 29.63 & 35.68 & \textbf{36.14} \\
3 & 27 & 0.29 & 0.31 & 1/4 & 2/8 & 27.65 & 31.91 & 36.62 & \textbf{37.08} \\
4 & 17 & 0.33 & 0.37 & 1/4 & 3/8 & 32.25 & 34.24 & 34.67 & \textbf{36.46} \\
5 & 18 & 0.34 & 0.38 & 2/4 & 3/8 & 28.44 & 30.87 & \textbf{34.24} & 34.03 \\
6$^\dagger$ & 6 & 0.34 & 0.39 & 2/4 & 3/8 & 25.78 & 28.81 & 30.71 & \textbf{31.67} \\
7 & 15 & 0.38 & 0.45 & 2/4 & 4/8 & 29.72 & 32.02 & 35.37 & \textbf{35.81} \\
8 & 15 & 0.39 & 0.45 & 2/4 & 4/8 & 28.00 & 30.80 & 34.90 & \textbf{35.64} \\
9 & 14 & 0.41 & 0.49 & 2/4 & 4/8 & 28.99 & 31.16 & 33.01 & \textbf{34.21} \\
10 & 19 & 0.42 & 0.50 & 2/4 & 4/8 & 28.10 & 30.63 & \textbf{35.07} & 34.99 \\
11 & 12 & 0.43 & 0.51 & 2/4 & 4/8 & 31.95 & 33.83 & 36.46 & \textbf{37.46} \\
12 & 18 & 0.54 & 0.65 & 3/4 & 5/8 & 37.85 & 38.50 & 39.04 & \textbf{39.43} \\
13 & 9 & 0.54 & 0.66 & 3/4 & 5/8 & 37.86 & 39.28 & 38.54 & \textbf{39.94} \\
14 & 7 & 0.55 & 0.67 & 3/4 & 5/8 & \textbf{37.00} & 36.72 & 36.80 & 36.26 \\
15 & 14 & 0.60 & 0.74 & 3/4 & 6/8 & 38.53 & 39.53 & 38.51 & \textbf{39.61} \\
16 & 8 & 0.67 & 0.83 & 3/4 & 7/8 & 33.20 & 34.04 & 33.03 & \textbf{34.46} \\
17 & 16 & 0.72 & 0.89 & 4/4 & 7/8 & 37.85 & 38.71 & $=$ & \textbf{39.22} \\
18 & 9 & 0.72 & 0.89 & 4/4 & 7/8 & 38.61 & 39.01 & $=$ & \textbf{39.06} \\
19 & 7 & 0.89 & 1.00 & 4/4 & 8/8 & 37.32 & \textbf{39.27} & $=$ & $=$ \\
\bottomrule
\end{tabular}
}
\end{table}

\paragraph{Real videos.} Of our 28 real videos, 19 (17 from Su \etal, 2 from VideoLQ) have a median displacement of
at least $5$ pixels per frame, enough to estimate their exposure (\cref{tab:shutter_real}); the other nine, with
less motion, are restored under the 4-frame/$\times8$ assumption. On these 19 videos the exposure matters. The
4-frame/$\times8$ setting used in \cref{fig:real,fig:qual_real} assumes an open shutter; with the estimated exposure
instead, the output reproduces the input frames better by up to $10.4$\,dB, and worse on one video only (video 14,
by $0.7$\,dB). \Cref{sec:real} reports the same comparison against the camera frames at their own resolution (up
to $10.0$\,dB better, $0.5$\,dB worse on video 14): at both resolutions the estimated exposure wins on 18 of the
19 videos and loses on the same one. The gain comes from short exposures: at $n=8$, the estimated exposure beats the open shutter on all
11 videos estimated at most $4/8$, by $2.2$ to $7.1$\,dB, while above $4/8$ the two models are within $1$\,dB,
as their exposures are close. A too long exposure distorts the motion as well as the frames: to explain a short
blur, it slows the motion down inside the exposure and catches up at its ends. With RAFT between consecutive output
frames, the largest of the mean steps at the eight positions in the frame period is $1.8$ times the smallest with
the open shutter and $1.2$ times with the estimated exposure (medians over the 11 videos estimated at most $4/8$;
smaller with the estimate on all 11). \Cref{fig:shutter} shows four of the videos: the open shutter leaves doubled
letters, doubled windows, streaks and ghosts, which the estimated exposure avoids.

\paragraph{Quarters or eighths.} Rounded to quarters, a short exposure becomes a single instant ($1/4$, no blur
inside the exposure), which can fail to explain a blurred frame (video 4, $1.8$\,dB below the estimate in eighths).
Eighths avoid this, and the finer grid also renders long blurs in smaller steps: even with the open shutter, $n=8$
reproduces the input frames better than $n=4$ on 18 of the 19 videos.

\paragraph{What the test does not measure.} The test measures consistency with the input, not sharpness. On video
3, parts of the output stay softer with the estimated exposure than with the open shutter, because the input frames
also have a blur that the motion does not cause (defocus or low light): the open shutter removes it as if it were
motion blur, which is sharper but further from the input frames. We also tried a self-supervised alternative, which
predicts every other observation from the others with our temporal model for each candidate exposure. It agrees with
the estimate rounded to quarters on 8 of the 19 videos, but prefers the open shutter on 10 of the other 11, because
blurred predictions are safe; we do not use it.

\end{document}